\ifdefined\XeTeXversion\else
\pdfoutput=1
\fi
\documentclass[10pt]{article}
\usepackage{arxiv_neurips}

\usepackage{xurl}
\usepackage{amsmath,amssymb,amsthm,mathtools}
\usepackage{booktabs}
\usepackage{graphicx}
\usepackage{xcolor}
\usepackage{enumitem}
\usepackage{algorithm}
\usepackage{algorithmic}
\usepackage{placeins}
\usepackage{flafter}
\usepackage{array}
\usepackage{etoolbox}
\usepackage{listings}
\usepackage{aliascnt}
\usepackage[many]{tcolorbox}
\usepackage[colorlinks=true,linkcolor=linkblue,citecolor=linkblue,urlcolor=linkblue,pdftitle={Steering Embeddings, Tilting Tokens: Reinforcement Learning for Continuous Diffusion Language Models},pdfauthor={Zhaoyu Zhu, Chumeng Liang, Hangke Sui, Jiaxuan You, Ge Liu}]{hyperref}
\usepackage[capitalize,noabbrev]{cleveref}
\AtBeginDocument{}

\definecolor{linkblue}{HTML}{1E4477}
\definecolor{thmbar}{HTML}{2B4C7E}
\definecolor{thmbg}{HTML}{F6F8FA}
\definecolor{promptbg}{HTML}{F7F8FA}
\definecolor{promptborder}{HTML}{C6CDD4}
\definecolor{failbg}{HTML}{FCF6F6}
\definecolor{failborder}{HTML}{D8B4BA}
\definecolor{passbg}{HTML}{F2F8F5}
\definecolor{passborder}{HTML}{74A892}
\definecolor{passgreen}{HTML}{1F6F50}
\definecolor{failred}{HTML}{A62639}

\theoremstyle{plain}
\newtheorem{proposition}{Proposition}
\newtheorem{corollary}{Corollary}

\newtheoremstyle{appplain}
  {14pt plus 3pt minus 2pt}
  {8pt plus 2pt minus 2pt}
  {\itshape}
  {}
  {\bfseries}
  {.}
  {.5em}
  {}
\theoremstyle{appplain}
\newtheorem{applemma}{Lemma}[section]
\newaliascnt{appprop}{applemma}
\newtheorem{appprop}[appprop]{Proposition}
\aliascntresetthe{appprop}
\newaliascnt{appthm}{applemma}
\newtheorem{appthm}[appthm]{Theorem}
\aliascntresetthe{appthm}

\crefname{corollary}{Corollary}{Corollaries}
\Crefname{corollary}{Corollary}{Corollaries}
\crefname{applemma}{Lemma}{Lemmas}
\Crefname{applemma}{Lemma}{Lemmas}
\crefname{appprop}{Proposition}{Propositions}
\Crefname{appprop}{Proposition}{Propositions}
\crefname{appthm}{Theorem}{Theorems}
\Crefname{appthm}{Theorem}{Theorems}

\BeforeBeginEnvironment{proof}{\par\addvspace{4pt plus 2pt minus 1pt}}
\AfterEndEnvironment{proof}{\par\addvspace{12pt plus 3pt minus 2pt}}
\ifdefined\AddToHook
  \AddToHook{env/appprop/begin}{\crefalias{applemma}{appprop}}
  \AddToHook{env/appthm/begin}{\crefalias{applemma}{appthm}}
\fi

\tcolorboxenvironment{theorem}{
  enhanced,
  frame hidden,
  borderline west={2.2pt}{0pt}{thmbar},
  colback=thmbg,
  boxsep=2pt,
  left=10pt, right=9pt, top=6pt, bottom=6pt,
  before skip=9pt plus 2pt,
  after skip=9pt plus 2pt,
}
\tcolorboxenvironment{appthm}{
  enhanced,
  frame hidden,
  borderline west={2.2pt}{0pt}{thmbar},
  colback=thmbg,
  boxsep=2pt,
  left=10pt, right=9pt, top=6pt, bottom=6pt,
  before skip=9pt plus 2pt,
  after skip=9pt plus 2pt,
}
\tcolorboxenvironment{proposition}{
  enhanced,
  frame hidden,
  borderline west={2.2pt}{0pt}{thmbar},
  colback=thmbg,
  boxsep=2pt,
  left=10pt, right=9pt, top=6pt, bottom=6pt,
  before skip=9pt plus 2pt,
  after skip=9pt plus 2pt,
}
\tcolorboxenvironment{corollary}{
  enhanced,
  frame hidden,
  borderline west={2.2pt}{0pt}{thmbar},
  colback=thmbg,
  boxsep=2pt,
  left=10pt, right=9pt, top=6pt, bottom=6pt,
  before skip=9pt plus 2pt,
  after skip=9pt plus 2pt,
}

\newtcolorbox{promptbox}{
  enhanced,
  colback=promptbg,
  colframe=promptborder,
  boxrule=0.5pt,
  arc=1.5pt,
  left=6.5pt, right=6.5pt, top=2.5pt, bottom=2.5pt,
  before skip=0pt,
  after skip=0pt,
}
\newtcolorbox{failbox}{
  enhanced,
  colback=failbg,
  colframe=failborder,
  boxrule=0.5pt,
  arc=1.5pt,
  left=6.5pt, right=6.5pt, top=2.5pt, bottom=2.5pt,
  before skip=0pt,
  after skip=0pt,
}
\newtcolorbox{passbox}{
  enhanced,
  colback=passbg,
  colframe=passborder,
  boxrule=0.5pt,
  arc=1.5pt,
  left=6.5pt, right=6.5pt, top=2.5pt, bottom=2.5pt,
  before skip=0pt,
  after skip=0pt,
}

\newcommand{\R}{\mathbb{R}}
\newcommand{\E}{\mathbb{E}}
\newcommand{\Var}{\operatorname{Var}}
\newcommand{\Cov}{\operatorname{Cov}}
\newcommand{\KL}{\mathrm{KL}}
\newcommand{\softmax}{\operatorname{softmax}}
\newcommand{\diag}{\operatorname{diag}}
\newcommand{\clip}{\operatorname{clip}}
\newcommand{\artanh}{\operatorname{artanh}}
\newcommand{\arsinh}{\operatorname{arsinh}}
\newcommand{\SNR}{\mathrm{SNR}}
\newcommand{\thold}{\theta_{\mathrm{old}}}
\newcommand{\lold}{\ell_{\mathrm{old}}}
\newcommand{\fold}{f_{\mathrm{old}}}
\newcommand{\pio}{\pi_0}
\newcommand{\dl}{\delta\ell}
\newcommand{\dm}{\delta m}
\newcommand{\Ktok}{D_{\mathrm{tok}}}
\newcommand{\Kpath}{\mathcal{K}_{\mathrm{path}}}
\newcommand{\cKtok}{\mathcal{K}_{\mathrm{tok}}}
\newcommand{\hull}{\operatorname{conv}(E)}
\newcommand{\smin}{s_{\min}}
\newcommand{\smax}{s_{\max}}

\title{Steering Embeddings, Tilting Tokens:\\
Reinforcement Learning for\\
Continuous Diffusion Language Models}

\author{%
  \textbf{Zhaoyu Zhu}\thanks{Equal contribution.}\hspace{1.4em}%
  \textbf{Chumeng Liang}\footnotemark[1]\hspace{1.4em}%
  \textbf{Hangke Sui}\hspace{1.4em}%
  \textbf{Jiaxuan You}\hspace{1.4em}%
  \textbf{Ge Liu} \\[0.45em]
  UIUC \\[0.2em]
  {\small\texttt{\{zhaoyuz4, chumengl, hangkes2, jiaxuan, geliu\}@illinois.edu}}
}

\begin{document}
\maketitle

\begin{abstract}
Continuous diffusion language models (CDLMs) now rival discrete diffusion and have scaled to billions of parameters, yet reinforcement learning (RL) post-training remains largely unexplored. We introduce \emph{reward-weighted denoising for CDLMs}, a forward-process RL method that trains the denoiser directly on freshly corrupted rollouts weighted by group-relative rewards. It works with any sampler and requires only completed responses, avoiding critics, stored trajectories, backpropagation through sampling, and intractable sequence likelihoods. Because many CDLMs decode text from token probabilities while driving denoising with their mean embedding, the same reward can train either output: token logits via cross-entropy or mean embeddings via squared error. We show that both weighted losses share the same optimal denoising field under nonnegative weights while inducing distinct local geometries. Squared error can attenuate logit gradients when competing tokens have nearby embeddings, whereas cross-entropy gradients depend only on token probabilities. We further derive \emph{Logit NFT} and \emph{Embedding NFT} by extending DiffusionNFT to both outputs. On Sigma-3B, all four objectives raise GSM8K accuracy from 84.1\% to 90--91\% and HumanEval pass@1 from 55.7\% to 69--74\%. At 8 guided steps per block, they surpass the 64-step base model on GSM8K, KodCode, HumanEval, and HumanEval+. Under default normalization, training token logits outperforms training mean embeddings on code transfer and in few-step unguided sampling. Equidistant targets and self-normalization each largely close the code-transfer gap.
\end{abstract}

\section{Introduction}
\label{sec:intro}

\begin{figure}[t]
  \centering
  \includegraphics[width=0.91\textwidth]{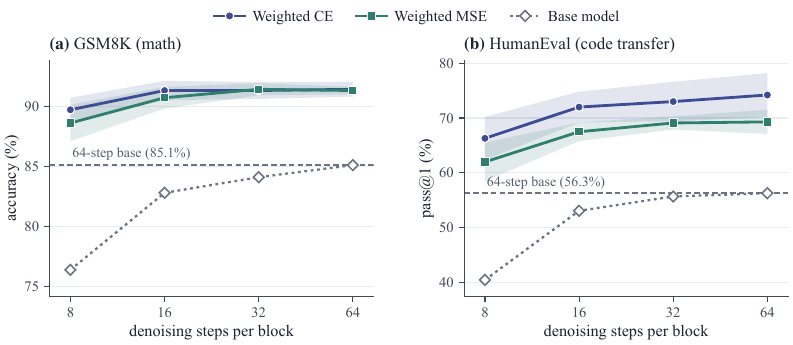}
  \caption{\textbf{Forward-process RL improves math and code reasoning on Sigma-3B.} (a)~GSM8K accuracy after training on GSM8K. (b)~HumanEval pass@1 after training on KodCode. We evaluate at 8--64 guided steps per block (mean $\pm$ s.d., three seeds). Weighted cross-entropy (CE) trains token logits and weighted mean squared error (MSE) trains mean embeddings (32-step rollouts). At 8 steps, both exceed the 64-step base model (dashed). They nearly tie on GSM8K at 32 and 64 steps, while Weighted CE leads on HumanEval.}
  \label{fig:teaser}
\end{figure}

Continuous diffusion language models (CDLMs) denoise continuous token representations \citep{li2022diffusionlm,dieleman2022cdcd,gulrajani2023plaid}, bringing classifier-free guidance, higher-order samplers, and few-step distillation from image diffusion to language. Having long trailed discrete diffusion, CDLMs now rival it \citep{chen2026langflow,yang2026replaid,lee2026fmlm,hu2026elf} and reach 3B--8B scale in Sigma, Lafa, and FLUNG \citep{yang2026sigma,chavan2026lafa,abdessaied2026flung}. While reinforcement learning (RL) with verifiable rewards has improved math and code reasoning in autoregressive \citep{guo2025deepseekr1,liu2025prorl} and masked diffusion models \citep{zhao2025d1,gong2026diffucoder,tang2026wd1}, RL for CDLMs remains largely unexplored \citep{tang2026survey}. Only a few recent and concurrent works attempt it \citep{han2026cfrl,cheng2026cedr,abdessaied2026flung}, and Sigma leaves it to future work \citep{yang2026sigma}. We take up this problem and show that RL delivers large reasoning gains on Sigma-3B, even at few denoising steps (\Cref{fig:teaser}).

Standard policy-gradient methods do not carry over directly. A verifier can check the final answer to a math problem or run unit tests on a program. In an autoregressive model, we reinforce a high-scoring response by raising the log probabilities of its tokens, while in a CDLM, computing the probability of that same response requires integrating over all denoising trajectories that produce it.

\par\smallskip\noindent\parbox{\linewidth}{\centering\emph{How can we improve math and code reasoning in CDLMs\\
with RL when sequence likelihoods are intractable?}}\par\smallskip

\begin{figure}[t]
  \centering
  \includegraphics[width=0.71\textwidth]{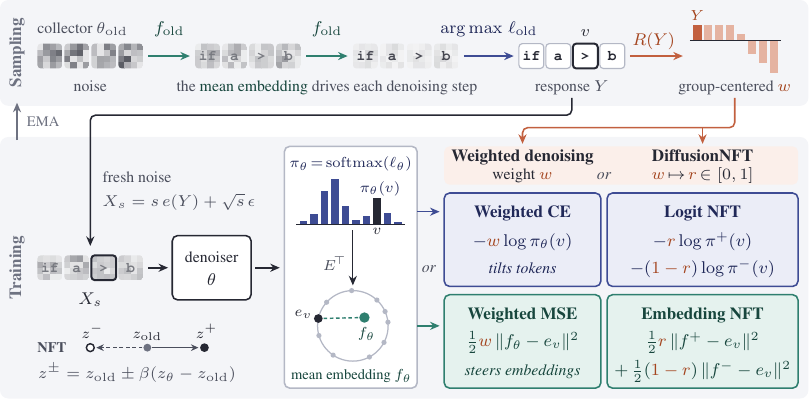}
  \caption{\textbf{Sampling uses both outputs, and the reward can train either.} Top: the collector $\thold$, an exponential moving average (EMA) of $\theta$, denoises each block using predicted mean embeddings and decodes tokens from the final logits. Verifier rewards $R(Y)$ are centered within each group to form weights $w$. Bottom: each scored response is corrupted with fresh noise. The four objectives combine two outputs (rows) with two training rules (columns). Reward-weighted denoising scales either loss by $w$. Logit NFT and Embedding NFT (\Cref{sec:method}) map $w$ to $r \in [0, 1]$ and evaluate two predictions $z^\pm$ reflected about the collector's output $z_{\mathrm{old}}$ on $X_s$. Here $v$ is the target token with embedding $e_v$, and $\pi^\pm = \softmax(\ell^\pm)$.}
  \label{fig:overview}
\end{figure}

We introduce \emph{reward-weighted denoising for CDLMs}, a forward-process RL method that reduces policy optimization to weighted denoising on the model's own responses (\Cref{fig:overview}). For each prompt, we sample a group of responses, score them, and discard the trajectories. We then corrupt each response with fresh noise and weight its denoising loss by its reward relative to the group mean, reinforcing above-average responses and penalizing below-average ones. In the same framework, we also extend DiffusionNFT \citep{zheng2026diffusionnft} to CDLMs. Both training rules work with any sampler without sequence likelihoods, critics, or backpropagation through sampling, and train all blocks in parallel from a single terminal reward using each block's clean prefix and target.

Both rules specify how rewards enter the update yet leave the denoising loss open. Many CDLMs \citep{dieleman2022cdcd,gulrajani2023plaid,chen2026langflow,yang2026replaid}, including Sigma \citep{yang2026sigma}, predict token logits, producing two coupled outputs: token probabilities for decoding text and their mean embedding, which drives every denoising step. This discrete--continuous coupling has no direct counterpart in autoregressive language models or image diffusion.

\par\smallskip\noindent\parbox{\linewidth}{\centering\emph{Should the reward tilt token probabilities or steer mean embeddings,\\
and when does this choice matter?}}\par\smallskip

Under nonnegative weights, the optimal denoising field is the same whether we train token logits with cross-entropy or mean embeddings with squared error (\Cref{sec:method}). Consider two tokens competing at fixed probabilities. For either sign of the weight, the squared-error logit gradient before response normalization scales with their squared embedding distance, whereas the cross-entropy gradient is independent of that distance. Swapping \texttt{==} and \texttt{!=} reverses a comparison, yet their squared distance in Sigma-3B is only $0.06$ versus about $2$ for a random pair, sharply weakening the squared-error push between them.

Pairing the two training rules with both outputs gives four objectives on Sigma-3B: Weighted CE, Weighted MSE, \emph{Logit NFT}, and \emph{Embedding NFT} (\Cref{tab:sigma_main}). Every objective improves math and code reasoning and beats supervised fine-tuning on GSM8K. At 32 guided steps, both outputs nearly tie on GSM8K, while on code transfer switching the rule moves the average score by under 0.2 points whereas token logits lead mean embeddings by 2.5 points under default normalization (\Cref{sec:sigma_rules,sec:geometry}). Equidistant one-hot targets (Simplex MSE) and self-normalization each largely close this gap (\Cref{sec:sigma_targets}). At 8 unguided steps, the code gap widens and token logits lead on GSM8K mainly by finishing more responses within the length limit (\Cref{sec:noguide}).

\noindent\textbf{Our contributions are as follows.}\par\nopagebreak\vspace{-2pt}
\begin{itemize}[leftmargin=1.5em,itemsep=2pt,topsep=2pt,beginpenalty=10000]
  \item \textbf{Forward-process RL for CDLMs.} We develop reward-weighted denoising on token logits or mean embeddings and derive Logit NFT and Embedding NFT. Our algorithms train all blocks in parallel from a single terminal reward and apply to any sampler without sequence likelihoods, critics, or backpropagation through sampling. To our knowledge, we present the first controlled comparison of token-space and embedding-space RL for CDLMs.

  \item \textbf{Equivalence at the optimum, divergence in local geometry.} We prove that under nonnegative weights, cross-entropy recovers the token posterior of the tilted response distribution and squared error recovers the corresponding mean embedding, yielding the same optimal denoising field (\Cref{prop:shared_target,prop:blockwise}). For signed weights, we relate their logit gradients exactly and show how nearby embeddings attenuate squared-error updates (\Cref{prop:grad_softmax}). Across both training rules, the output sets the local update metric: Fisher--Rao on the token simplex or Euclidean in embedding space (\Cref{sec:denoiser}). We also derive the exact population optima of both NFT objectives (\Cref{app:weighted_nft,app:lnft_exact}).

  \item \textbf{Stronger math and code reasoning on a billion-parameter CDLM.} On Sigma-3B, RL post-training improves all six benchmarks at 32 guided steps, raising GSM8K accuracy by about 7 points and HumanEval pass@1 by up to 18 points. At 8 guided steps, post-trained models surpass the 64-step base model on GSM8K, KodCode, HumanEval, and HumanEval+. On code transfer, token-logit RL beats supervised fine-tuning and default squared-error RL. Equidistant one-hot targets and self-normalization each largely close the transfer gap, while cross-entropy retains an advantage on GSM8K at 8 unguided steps.
\end{itemize}

\section{Background and Problem Setup}
\label{sec:background}

\subsection{Continuous Diffusion Language Models}
\label{sec:cdlm_bg}

We study CDLMs whose denoiser predicts token probabilities and drives generation through their mean embedding, as in CDCD \citep{dieleman2022cdcd}, Plaid \citep{gulrajani2023plaid}, LangFlow \citep{chen2026langflow}, RePlaid \citep{yang2026replaid}, and Sigma \citep{yang2026sigma}.

\paragraph{Embeddings and forward corruption.}
Let $E \in \R^{V \times d}$ be a token embedding table with rows $e_v \in \R^d$ ($d \ll V$). In Sigma-3B, $V = 131{,}072$, $d = 16$, and $\|e_v\|_2 = 1$ (unit sphere). We keep $E$ frozen. Blockwise CDLMs such as Sigma model a response $Y = (Y^{(1)}, \dots, Y^{(N)})$ in contiguous blocks ($N = 1$ for full-sequence models), conditioning each block $Y^{(k)}$ on the prompt and clean prefix $Y^{(<k)}$. For an $n$-token block, we drop $k$ and write $e(Y) \in \R^{n \times d}$ for its stacked clean embeddings.

Variance-preserving diffusion corrupts $e(Y)$ with noise $\epsilon \sim \mathcal{N}(0, I)$ via $Z_t = \alpha_t\, e(Y) + \sigma_t\, \epsilon$ ($\alpha_t^2 + \sigma_t^2 = 1$, $t \in [0, 1]$). For $\alpha_t, \sigma_t > 0$, the signal-to-noise ratio (SNR) $s = \SNR(t) = \alpha_t^2 / \sigma_t^2$ decreases with $t$. Rescaling to $X_s = (\alpha_t / \sigma_t^2) Z_t$ yields the canonical SNR channel used throughout our analysis,
\begin{equation}
  X_s = s\, e(Y) + \sqrt{s}\, \epsilon, \qquad \epsilon \sim \mathcal{N}(0, I), \qquad 0 < s < \infty.
  \label{eq:snr_noise}
\end{equation}
As $t$ decreases, $\log s$ increases, and $-\log s = \log(\sigma_t^2 / \alpha_t^2)$ is the log noise-to-signal ratio in LangFlow and Sigma \citep{chen2026langflow,yang2026sigma}.

\paragraph{Categorical reparameterization and reverse generation.}
Given the prompt, clean prefix, noisy block $X_s$, and SNR $s$, a denoiser with parameters $\theta$ outputs token logits $\ell_\theta \in \R^V$ at each position, inducing probabilities $\pi_\theta$ and mean embedding $f_\theta$,
\begin{equation*}
  \pi_\theta = \softmax(\ell_\theta) \in \Delta^{V-1},
  \qquad
  f_\theta = E^\top \pi_\theta = \sum_{v=1}^V \pi_\theta(v)\, e_v \in \R^d.
\end{equation*}
To generate a block, reverse sampling starts from $Z_1 \sim \mathcal{N}(0, I)$ and steps from $t$ to $t' < t$ using $f_\theta$, stacked over the $n$ positions, as the predicted clean embedding, either ancestrally (DDPM) or deterministically via DDIM \citep{song2021ddim}, whose update is
\begin{equation*}
  Z_{t'} = \alpha_{t'} f_\theta + \sigma_{t'} \hat{\epsilon}_\theta,
  \qquad
  \hat{\epsilon}_\theta = \frac{Z_t - \alpha_t f_\theta}{\sigma_t}.
\end{equation*}
Every intermediate denoising step depends on the denoiser only through $f_\theta$. At the end of the block, discrete tokens are decoded by $\arg\max_v \ell_\theta(v)$ and appended to the clean prefix. In practice, CDLMs such as Sigma combine conditional and unconditional mean-embedding predictions via classifier-free guidance \citep{ho2022cfg}, rescale the implied score by $1/\tau_s$ (\emph{score sharpening}, \citealp{dieleman2022cdcd,yang2026sigma}), and optionally feed the previous step's clean-embedding estimate as an auxiliary input (\emph{self-conditioning}, \citealp{chen2023analog}), as detailed in \Cref{app:sigma_train}.

\paragraph{Denoising losses.}
A logit-parameterized denoiser can be trained in two spaces: token probabilities with cross-entropy, or mean embeddings with squared error. Existing CDLMs use either or both (\Cref{sec:related}). For a noisy input (prompt, clean prefix, $X_s$, $s$) and target $v$, the per-position losses are
\begin{equation}
  L_{\mathrm{tok}}(\ell, v) = -\log \softmax(\ell)_v,
  \qquad
  L_{\mathrm{emb}}(f, v) = \frac{1}{2}\|f - e_v\|^2.
  \label{eq:losses}
\end{equation}
Here $L_{\mathrm{tok}}$ depends only on the probability assigned to $v$, whereas $L_{\mathrm{emb}}$ depends on the full distribution through its mean embedding $f = E^\top \pi$. Shifting probability among tokens other than $v$ leaves $L_{\mathrm{tok}}$ unchanged but can change $L_{\mathrm{emb}}$.

\subsection{Problem Setup}
\label{sec:rl_bg}

Fix a prompt and a collector $\thold$ held fixed for one policy update. Running the blockwise sampling procedure of \Cref{sec:cdlm_bg} with $\thold$ induces a distribution $q$ over completed responses $Y$, and a verifier assigns each response a reward $R(Y) \in [0, 1]$. For $\lambda > 0$, maximizing the KL-regularized expected reward over response distributions $\nu$ gives the unique optimum
\begin{equation*}
  q_\lambda = \arg\max_{\nu}\!\left\{\E_{\nu}[R(Y)] - \frac{1}{\lambda}\,\KL(\nu \| q)\right\},
  \qquad
  q_\lambda(y) = \frac{q(y)e^{\lambda R(y)}}{Z_\lambda},
\end{equation*}
where $Z_\lambda = \E_q[e^{\lambda R(Y)}]$.

In autoregressive models, GRPO \citep{shao2024deepseekmath} forms policy ratios from next-token probabilities given a clean prefix. A CDLM's token distribution $\pi_\theta$ also conditions on a noisy block, and evaluating the likelihood of a completed response requires marginalizing over all denoising trajectories that produce it.

The reverse updates in \Cref{sec:cdlm_bg} use the denoiser's prediction of the clean embedding at each position. To target $q_\lambda$, we therefore seek the corresponding posterior mean under $q_\lambda$. For $Y \sim q_\lambda$ corrupted via \eqref{eq:snr_noise}, given a noisy input $S$ (prompt, clean prefix, noisy block $X_s$, and SNR $s$) and a fixed position $i$, the target token posterior and its mean embedding are
\begin{equation*}
  \pi_\lambda(v \mid S) = q_\lambda(Y_i = v \mid S),
  \qquad
  f_\lambda(S) = \E_{q_\lambda}[e_{Y_i} \mid S] = E^\top \pi_\lambda(\cdot \mid S).
\end{equation*}
Our task is to learn $f_\lambda$ from scored responses drawn from $q$. We ask how the denoising update depends on whether we fit $\pi_\lambda$ or its mean $f_\lambda$ directly.

\section{Reward-Weighted Denoising}
\label{sec:method}

Forward-process post-training avoids sequence likelihoods and rollout backpropagation by separating collection from optimization. The collector $\thold$ samples responses with any black-box sampler, the verifier scores them, trajectories are discarded, and each block is corrupted with fresh noise from \eqref{eq:snr_noise} while keeping its prefix clean, allowing all blocks to train in parallel. Write $(z_\theta, L)$ for either $(\ell_\theta, L_{\mathrm{tok}})$ or $(f_\theta, L_{\mathrm{emb}})$ from \eqref{eq:losses}, and $z_{\mathrm{old}} \in \{\lold, \fold\}$ for the collector's corresponding output. We incorporate the reward into $L$ in two ways (\Cref{fig:overview}). In \emph{reward-weighted denoising}, we multiply $L$ at every position in $Y$ by a response weight $w(Y)$. We also extend DiffusionNFT \citep{zheng2026diffusionnft} from velocity prediction to both outputs. It maps each reward to a bounded score $r(Y) \in [0, 1]$ and evaluates $L$ on two predictions reflected around the collector output, $z^\pm = z_{\mathrm{old}} \pm \beta(z_\theta - z_{\mathrm{old}})$ ($\beta > 0$). The two objectives are
\begin{equation*}
  \mathcal{L}_w(\theta) = \E\!\big[w(Y)\,L(z_\theta, Y_i)\big],
  \qquad
  \mathcal{L}_{\mathrm{NFT}}(\theta) = \E\!\Big[r(Y)\,L(z^+, Y_i) + \big(1 - r(Y)\big)\,L(z^-, Y_i)\Big],
\end{equation*}
averaged over completed responses $Y \sim q$, fresh block corruptions from \eqref{eq:snr_noise}, and block positions $i$, with $z_\theta$ and $z_{\mathrm{old}}$ evaluated at position $i$ of the same corrupted input. Pairing $(\ell, L_{\mathrm{tok}})$ yields \emph{Weighted CE} and \emph{Logit NFT} (applying $\softmax$ after forming $\ell^\pm$), while pairing $(f, L_{\mathrm{emb}})$ yields \emph{Weighted MSE} and \emph{Embedding NFT}.

\subsection{Shared Optimal Field and Local Geometry}
\label{sec:denoiser}

Under nonnegative weights, weighted cross-entropy and weighted squared error induce the same optimal denoising field, yet differ in their update metric and logit gradients. At an exact reference, weighted denoising and NFT agree to first order up to scale within each output space. To see this, fix a noisy input $S$ (with noisy block $x$ and SNR $s$) and a position $i$, and consider a bounded response weight $r(Y) \ge 0$ under $q$ (restricting to $r \in [0, 1]$ whenever the $1 - r$ NFT branch appears). Let $\pio(v) = q(Y_i = v \mid S)$ be the token posterior under the collector's rollouts, with mean $m = E^\top \pio$, and define
\begin{align}
  p &= \E_q[r \mid S], &
  \rho(v) &= \E_q[r \mid S, Y_i = v], \nonumber \\
  a(v) &= \pio(v)\big(\rho(v) - p\big), &
  C &= E^\top a = \Cov_q(r, e_{Y_i} \mid S).
  \label{eq:credits}
\end{align}
We set $\pio(v)\rho(v) = 0$ where $\pio(v) = 0$. With a binary verifier and $r = R$, $p$ is the success probability at $S$ and $\rho(v)$ is the conditional success probability given $Y_i = v$. Cross-entropy assigns token $v$ credit $a(v) = \Cov_q(r, \mathbf{1}\{Y_i = v\} \mid S)$, while squared error aggregates these credits into the conditional covariance $C = E^\top a$, which under \eqref{eq:snr_noise} equals the spatial gradient $\nabla_{x_i} p$ (\Cref{lem:app_loss_dec}).

Because forward corruption \eqref{eq:snr_noise} depends only on $Y$ and not on the reward, tilting the response law to $q_r(y) \propto r(y)q(y)$ leaves the forward channel unchanged and yields $q_r(y \mid S) = r(y)q(y \mid S)/p$ by Bayes' rule whenever $p > 0$. Each $r$-weighted conditional risk under $q$ is therefore $p$ times the unweighted risk under $q_r$, allowing the denoiser of $q_r$ to be fit directly on collector rollouts (\Cref{lem:app_loss_dec,prop:app_weighted_nft}).

\begin{proposition}[Shared optimal denoising field]
\label{prop:shared_target}
Fix a noisy input $S$ and position $i$ with token posterior $\pio(v) = q(Y_i = v \mid S)$ and mean $m = E^\top \pio$, and let $r(Y) \ge 0$ be a bounded response weight with $p = \E_q[r \mid S] > 0$. Minimizing $\E_q[-r(Y)\log \pi(Y_i) \mid S]$ over $\pi \in \Delta^{V-1}$ and $\E_q[\tfrac{1}{2}\,r(Y)\|f - e_{Y_i}\|^2 \mid S]$ over $f \in \hull$ uniquely recovers the token posterior $q_r(Y_i = \cdot \mid S)$ and posterior mean $\E_{q_r}[e_{Y_i} \mid S]$ of $q_r(y) \propto r(y)q(y)$,
\begin{equation}
  \pi^\star(v) = \frac{\pio(v)\rho(v)}{p} = \pio(v) + \frac{a(v)}{p},
  \qquad
  f^\star = E^\top \pi^\star = m + \frac{C}{p},
  \label{eq:opt_w}
\end{equation}
with $C/p = \nabla_{x_i} \log p$ under \eqref{eq:snr_noise}. Both weighted objectives therefore induce the same optimal denoising field $f^\star$.
\end{proposition}

Here $q$ can be the response distribution of any sampler, guided or not, and the collector's own predictions need not equal $\pio$. Taking $r = \exp(\lambda R)$ ($\lambda > 0$) in \Cref{prop:shared_target} recovers the target posterior $\pi_\lambda$ and denoising field $f_\lambda$ of $q_\lambda$ in \Cref{sec:rl_bg} (\Cref{prop:app_weighted_nft}). Since $d \ll V$, the map $\pi \mapsto E^\top \pi$ is many-to-one, so squared error need not identify $\pi^\star$. Both optima give the same mean $f^\star$ and hence the same intermediate unguided denoising updates for a fixed prefix (\Cref{sec:cdlm_bg}). The same equivalence extends directly to blockwise sequences.

\begin{corollary}[Blockwise sequences]
\label{prop:blockwise}
For an $N$-block response $Y = (Y^{(1)}, \dots, Y^{(N)})$ and a bounded terminal weight $r(Y) \ge 0$ with $\E_q[r] > 0$ and $q_r \propto r\,q$, corrupt each block $k$ independently via \eqref{eq:snr_noise}. For any block-causal denoiser $z = (z^{(1)}, \dots, z^{(N)})$ predicting block $k$ from $(Y^{(<k)}, X_{s_k}^{(k)}, s_k)$ and either loss $L \in \{L_{\mathrm{tok}}, L_{\mathrm{emb}}\}$ (summed over block positions),
\begin{equation*}
  \E_q\!\left[r(Y)\sum_{k=1}^N L\big(z^{(k)}, Y^{(k)}\big)\right]
  = \E_q[r]\;\E_{q_r}\!\left[\sum_{k=1}^N L\big(z^{(k)}, Y^{(k)}\big)\right].
\end{equation*}
At each block input in the support of the tilted training distribution, the pointwise optima in \Cref{prop:shared_target} induce the same denoising field for $q_r(Y^{(k)} \mid Y^{(<k)})$ (\Cref{app:blockwise}).
\end{corollary}

For blockwise CDLMs such as Sigma, training therefore requires only the final response weight $r(Y)$. Weighting every block by $r(Y)$ shifts the response law from $q$ to $q_r$ while leaving the independent forward noise unchanged, and averaging $r(Y)$ over future blocks automatically supplies each block's continuation value without per-block rewards or a cross-block critic. With distinct embeddings and the optimal field for each block, the ideal stochastic sampler's output law converges to $q_r$ as the SNR range expands to $(0, \infty)$ (\Cref{prop:app_path_chain}). On a finite SNR interval with fixed reference initialization and readout, the integrated reward-weighted squared-error reduction ($r = R$) relative to the exact reference field lower-bounds the ideal sampler's gain in expected reward (\Cref{thm:guarantee}, checked numerically in \Cref{app:controlled}).

\paragraph{Excess risks, training rules, and local metrics.}
The two losses share an optimal denoising field under nonnegative weights, yet measure deviations from it differently. At fixed $S$, the excess conditional risk over the optimum in \Cref{prop:shared_target} is $p\,\KL(\pi^\star \| \pi)$ under cross-entropy and $\frac{p}{2}\|E^\top(\pi - \pi^\star)\|^2$ under squared error, so cross-entropy fits the tilted token posterior and squared error its mean.

For this comparison, restrict logits to the support of $\pio$ and take an exact collector ($\softmax(\lold) = \pio$, $\fold = m$). Write $\dl = \ell_\theta - \lold$, $\dm = f_\theta - m$, and $\Ktok(\dl) = \KL(\pio \| \softmax(\lold + \dl))$, and let $\Delta$ denote the conditional loss at the collector minus the loss after the update. With signed weight $w = r - b$ (constant baseline $b$), \Cref{lem:app_loss_dec} gives
\begin{align}
  \Delta_{\mathrm{CE}} &= \langle a, \dl \rangle - (p - b)\,\Ktok(\dl), \nonumber \\
  \Delta_{\mathrm{MSE}} &= \langle C, \dm \rangle - \frac{p - b}{2}\|\dm\|^2,
  \label{eq:dec_w}
\end{align}
and, for Logit NFT (LN) and Embedding NFT (EN) with $0 \le r \le 1$ and $\beta > 0$,
\begin{align}
  \frac{\Delta_{\mathrm{LN}}}{2\beta} &= \langle a, \dl \rangle - \frac{p \Ktok(\beta\,\dl) + (1 - p) \Ktok(-\beta\,\dl)}{2\beta}, \nonumber \\
  \frac{\Delta_{\mathrm{EN}}}{2\beta} &= \langle C, \dm \rangle - \frac{\beta}{4}\|\dm\|^2.
  \label{eq:dec_nft}
\end{align}
At the exact reference, the linear terms in \eqref{eq:dec_w} and \eqref{eq:dec_nft} agree within each output space after scaling the NFT loss decreases by $1/(2\beta)$. To second order, the training rule sets the curvature coefficient, $p - b$ for weighted denoising and $\beta/2$ for NFT, while the trained output sets the metric. \Cref{app:weighted_nft,app:lnft_exact} derive the population NFT targets. With $\xi = \pi_\theta - \pio$, logit objectives pair the Fisher--Rao gradient $a$ of $\E_\pi[\rho]$ at $\pio$ with half the squared Fisher--Rao length of the update, while embedding objectives pair its image $C = E^\top a$ with half the squared Euclidean length (\Cref{app:detached}):
\begin{equation*}
  \Ktok(\dl) = \frac{1}{2}\sum_v \frac{\xi(v)^2}{\pio(v)} + O(\|\xi\|^3),
  \qquad
  \frac{1}{2}\|\dm\|^2 = \frac{1}{2}\|E^\top \xi\|^2.
\end{equation*}
Moreover, token distances directly set the size of $C$. When two tokens $u$ and $v$ carry opposite nonzero credits $a(u) = -a(v)$ and all others carry zero, $\|C\|/\|a\| = \|e_u - e_v\|/\sqrt{2}$, so nearby embeddings move the denoising field less. In this sense, cross-entropy tilts tokens and squared error steers embeddings.

The same geometric split appears directly in the per-token gradients of \eqref{eq:losses} with respect to logits $\ell$ (with $\pi = \softmax(\ell)$), which differ through the softmax Jacobian $F = \diag(\pi) - \pi \pi^\top$. Writing $\pi_{\max} = \max_u \pi(u)$ and $M_E = \frac{1}{2}\max_{v, v'} \|e_v - e_{v'}\|$ for the embedding half-diameter ($M_E \le 1$ on Sigma-3B's unit sphere), the two logit gradients obey the following relation (\Cref{app:grad_softmax}).

\begin{proposition}[Embedding gradient through the softmax]
\label{prop:grad_softmax}
For logits $\ell$ with $\pi = \softmax(\ell)$, mean $f = E^\top \pi$, and clean token $v$,
\begin{equation}
  \nabla_\ell L_{\mathrm{emb}}(f, v) = F E E^\top \nabla_\ell L_{\mathrm{tok}}(\ell, v).
  \label{eq:grad_rel}
\end{equation}
When $\pi$ puts all its mass on $v$ and one other token $u$, this becomes
\begin{equation}
  \nabla_\ell L_{\mathrm{emb}}(f, v) = \pi(u)\,\pi(v)\,\|e_u - e_v\|^2\,\nabla_\ell L_{\mathrm{tok}}(\ell, v).
  \label{eq:two_token}
\end{equation}
For any number of competing tokens (with $\pi(v) < 1$), the gradients on the clean token's own logit satisfy
\begin{equation*}
  \frac{\partial L_{\mathrm{emb}}(f, v)}{\partial \ell(v)}
  = \pi(v)\big(1 - \pi(v)\big)\,\|e_v - \bar{e}_{-v}\|^2\,
  \frac{\partial L_{\mathrm{tok}}(\ell, v)}{\partial \ell(v)},
  \qquad
  \bar{e}_{-v} = \sum_{u \ne v} \frac{\pi(u)}{1 - \pi(v)}\, e_u,
\end{equation*}
and the full gradients satisfy
\begin{equation}
  \|\nabla_\ell L_{\mathrm{emb}}(f, v)\|
  \le \min\!\Big\{\sqrt{2}\,\E_{u \sim \pi}\|e_u - e_v\|^2,\; 4 M_E^2 (1 - \pi_{\max})\Big\}\,
  \|\nabla_\ell L_{\mathrm{tok}}(\ell, v)\|.
  \label{eq:grad_bound}
\end{equation}
\end{proposition}

Averaging \eqref{eq:grad_rel} over reward-weighted responses at the exact posterior yields conditional logit gradients $-a$ under cross-entropy versus $-F E C$ under squared error (with $F$ evaluated at $\pio$). At the level of individual tokens, \eqref{eq:grad_rel} shows that a squared-error step changes the logit of token $u$ in proportion to $\pi(u)\langle e_u - f,\, e_v - f \rangle$ (\Cref{app:grad_softmax}). For a positive weight, cross-entropy raises $v$ alone, whereas squared error also raises plausible tokens on $v$'s side of the mean. For the losses in \eqref{eq:losses}, the negative partial derivative with respect to $\ell(v)$ approaches $1$ under cross-entropy and vanishes under squared error as $\pi(v) \to 0$. When only two tokens compete, \eqref{eq:two_token} shows that both losses push the logits in the same direction, while squared error scales the push by $\pi(u)\pi(v)\|e_u - e_v\|^2$. Squared error thus treats tokens with nearby embeddings as almost the same token: they share credit, and confusing them is cheap. Cross-entropy prices a confusion by its probability alone.

This distance attenuation persists even when $f$ uniquely determines the token probabilities. On a two-token support with distinct embeddings, the gradient in \eqref{eq:two_token} can still be arbitrarily small at fixed confidence as $\|e_u - e_v\| \to 0$. For any number of competing tokens, \eqref{eq:grad_bound} bounds the gradient-norm ratio by the average squared distance from $e_v$ to the predicted tokens and by $1 - \pi_{\max}$, each up to a constant. As in \eqref{eq:dec_w}--\eqref{eq:dec_nft}, cross-entropy uses the Fisher--Rao metric $F$ on logits, whereas squared error pulls back the Euclidean metric to $F E E^\top F$ (\Cref{app:detached}). Because the per-token identities in \Cref{prop:grad_softmax} apply to any prediction irrespective of the collector's accuracy, we probe this distance scaling directly on Sigma-3B in \Cref{sec:geometry} and evaluate two modifications to the squared-error objective.

\subsection{Practical Post-Training Algorithm}
\label{sec:posttrain}

\Cref{alg:rwd} adapts the block-parallel forward-process objectives of \Cref{sec:denoiser} to online post-training of blockwise CDLMs, adding three practical components: group centering, per-response detached normalization, and single-step exponential moving average (EMA) updates (writing $\bar{L}(z, Y)$ for the normalized per-response denoising loss defined below).

\begin{algorithm}[t]
\caption{Reward-Weighted Denoising for CDLM Post-Training}
\label{alg:rwd}
\begin{algorithmic}[1]
  \STATE {\bfseries Require:} Base CDLM $\theta_{\mathrm{base}}$, prompts, reward $R$, group size $G$, rounds $K$, loss $L$ from \eqref{eq:losses}, clip $w_{\max}$, NFT strength $\beta$, EMA schedule $\{\mu_k\}$, anchor weight $\lambda_{\mathrm{anc}}$.
  \STATE {\bfseries Initialize:} $\theta \leftarrow \theta_{\mathrm{base}}$, $\thold \leftarrow \theta_{\mathrm{base}}$.
  \FOR{round $k = 1, \dots, K$}
    \STATE Sample prompts; draw $G$ responses per prompt with $\thold$ and score with $R$. \hfill \textit{// Rollout}
    \STATE Compute $\sigma_R$ across the round, discard constant-score groups, and compute $w, r$ by \eqref{eq:adv}.
    \FOR{each retained response $Y$}
      \STATE Draw fresh block corruptions via \eqref{eq:snr_noise}, keeping prefixes clean. \hfill \textit{// Corruption \& loss}
      \STATE Predict output $z_\theta \in \{\ell_\theta, f_\theta\}$ at corrupted positions.
      \IF{using weighted denoising}
        \STATE $\hat{\mathcal{L}}(Y) \leftarrow w\,\bar{L}(z_\theta, Y)$
      \ELSE
        \STATE Evaluate $z_{\mathrm{old}}$ on the same inputs and set $z^\pm \leftarrow z_{\mathrm{old}} \pm \beta(z_\theta - z_{\mathrm{old}})$.
        \STATE $\hat{\mathcal{L}}(Y) \leftarrow w_{\max}\big[r\,\bar{L}(z^+, Y) + (1 - r)\,\bar{L}(z^-, Y)\big]$
      \ENDIF
    \ENDFOR
    \STATE If retained responses exist, average $\hat{\mathcal{L}}(Y)$, add the anchor, and take one step on $\theta$. \hfill \textit{// Update}
    \STATE $\thold \leftarrow \mu_k \thold + (1 - \mu_k)\theta$
  \ENDFOR
  \STATE {\bfseries return} $\theta$
\end{algorithmic}
\end{algorithm}

\paragraph{Group-centered weights.}
In each round, the collector $\thold$, an EMA of $\theta$, samples a group of $G$ responses per prompt. Let $U_j$ be the per-response denoising gradient (raw or detached-normalized) on response $j$, with reward $R_j$ and group mean reward $\bar{R}$. On this group, the nonnegative weights $e^{\lambda R}$ that define the tilted target $q_\lambda \propto q e^{\lambda R}$ (\Cref{prop:shared_target}) give the average gradient
\begin{equation}
  g(\lambda) = \frac{\sum_{j=1}^G e^{\lambda R_j} U_j}{\sum_{j'=1}^G e^{\lambda R_{j'}}} = g(0) + \lambda\, g'(0) + O(\lambda^2),
  \qquad
  g'(0) = \frac{1}{G}\sum_{j=1}^G (R_j - \bar{R})\, U_j.
  \label{eq:group_tilt}
\end{equation}
The first term in \eqref{eq:group_tilt}, $g(0) = \frac{1}{G}\sum_j U_j$, is plain denoising on the model's own rollouts. Weighting by the rewards themselves gives $\frac{1}{G}\sum_j R_j U_j = g'(0) + \bar{R}\, g(0)$, so adding a constant $c$ to every reward shifts this gradient by $c\, g(0)$ while leaving $g'(0)$ unchanged. In our setting, rollouts use guidance and score sharpening while training updates the unguided denoiser. At a fixed noisy input $S$, the expected negative gradients of \eqref{eq:losses} at $\thold$ with respect to $\ell$ and $f$ are $\pio - \softmax(\lold)$ and $m - \fold$, pulling the model toward its own guided rollouts regardless of reward.

Group centering removes $\bar{R}\, g(0)$ and keeps $g'(0)$, the first-order change in the denoising gradient under exponential tilting. Below-average responses then receive negative weight. Removing the negative-policy loss from DiffusionNFT likewise causes reward collapse \citep{zheng2026diffusionnft}, and DMPO subtracts a baseline to stabilize small-batch training in masked diffusion \citep{zhu2026dmpo}.

The identity \eqref{eq:group_tilt} holds for both token and embedding losses, partial test rewards, and detached normalization. For binary rewards, $g'(0)$ is proportional to $g(\lambda) - g(0)$ at every $\lambda > 0$. For independent responses from any sampler, $g'(0)$ has mean ${(1 - 1/G)\Cov(R_1, U_1)}$ per prompt. Like the credits in \eqref{eq:credits}, it keeps the part of the gradient that covaries with reward. The tilt itself is the Fisher--Rao gradient flow of expected reward, $\partial_\lambda \log q_\lambda = R - \E_{q_\lambda} R$, and $R_j - \bar{R}$ is its initial rate with $\E_q R$ replaced by the group mean (\Cref{app:detached}). Exact exponential tilts compose as $(q_\lambda)_\mu = q_{\lambda+\mu}$, so successive tilts depend only on the sum of their strengths.

In practice, we compute the standard deviation $\sigma_R$ of all rewards in the round, drop constant-score groups (where $R_j - \bar{R} \equiv 0$), divide $R - \bar{R}$ by $\sigma_R$, clip at $w_{\max} > 0$, and rescale $w$ to $r \in [0, 1]$ for the NFT objectives,
\begin{equation}
  w = \clip\!\left(\frac{R - \bar{R}}{\sigma_R}, -w_{\max}, w_{\max}\right),
  \qquad
  r = \frac{1}{2} + \frac{w}{2 w_{\max}}.
  \label{eq:adv}
\end{equation}
All blocks of a response share both weights. Equivalently, $w = 2 w_{\max}(r - 1/2)$, matching the baseline-subtracted form $w \propto r - b$ of \Cref{sec:denoiser} with $b = 1/2$. When clipping is inactive, the weighted data gradient on each retained prompt group equals $g'(0)/\sigma_R$. At $\theta = \thold$, the NFT data gradient in \Cref{alg:rwd} is exactly $\beta$ times the weighted gradient under matched detached branch normalization (\Cref{app:detached}).

\paragraph{Block-parallel corruption, normalization, and anchoring.}
Guided by \Cref{prop:blockwise}, we hold each block's prefix clean, sample an SNR independently for each block (\Cref{app:sigma_train}), corrupt each block via \eqref{eq:snr_noise}, and evaluate all corrupted blocks in one parallel block-causal pass, independent of the steps used to generate the text. For training stability, $\bar{L}(z, Y)$ in \Cref{alg:rwd} divides each response's token-averaged loss by a detached denominator. We use the mean cross-entropy for token logits and, following \citet{zheng2026diffusionnft}, the token average of $\frac{1}{2}\|f - e_v\|_1$ for mean embeddings. The NFT objectives normalize $z^\pm$ separately (\Cref{app:detached}). While this detached branch normalization preserves first-order agreement between weighted denoising and the NFT objectives at the reference, the choice of detached divisor interacts directly with the embedding-distance scaling of \Cref{prop:grad_softmax}, which we examine in \Cref{sec:geometry}.

To limit drift from the base denoiser, all runs add a weak anchor \mbox{$\frac{\lambda_{\mathrm{anc}}}{d}\|f_\theta - f_{\mathrm{base}}\|^2$} (averaged over the $d$ embedding dimensions) on the same corrupted draw (\Cref{app:sigma_train}).

\paragraph{Single-step updates.}
Centered weights keep the first-order change of the gradient toward $q_\lambda$ rather than fitting $q_\lambda$ itself, which suits single-step updates. Taking one optimizer step per round and immediately updating $\thold$ by EMA keeps $\theta$ close to the collector (\Cref{app:sigma_train}). At the collector parameters, weighted denoising and the NFT objectives have proportional data gradients under matched normalization (\Cref{app:detached}). Together with the small EMA lag, this local agreement is consistent with the overlapping learning curves in \Cref{sec:sigma_rules}.

\section{Experiments: Post-Training Sigma-3B on Math and Code}
\label{sec:sigma}

We now ask how much forward-process post-training improves reasoning in a 3B-parameter language model, and which output the reward should train. We post-train the spherically regularized Sigma-3B checkpoint \citep{yang2026sigma} separately on math and code using \Cref{alg:rwd}. All online runs share the same base weights, sampler, rollout budget, and evaluation protocol while collecting their own responses.

\paragraph{Setup and controls.}
Sigma-3B generates text in 32-token blocks. We train rank-128 LoRA adapters \citep{hu2022lora} with AdamW \citep{loshchilov2019adamw} while freezing all pretrained parameters and the embedding table $E$. On GSM8K, the reward is $1$ if the last number in the response is correct and $0$ otherwise \citep{cobbe2021gsm8k}. On KodCode, it is the fraction of unit tests passed \citep{xu2025kodcode}. Each of 200 online rounds samples $G = 8$ responses for each of 64 prompts via 32-step guided DDIM \citep{song2021ddim,ho2022cfg}, while forward-process updates evaluate the unguided conditional denoiser on fresh block corruptions (with $\beta = 1$ for NFT). Unless stated otherwise, evaluation also uses 32-step guided DDIM.

We evaluate the round-200 adapter EMA (decay $0.9$, \Cref{app:sigma_train}) on GSM8K test accuracy, the fraction of tests passed on held-out KodCode, and pass@1 on four code-transfer benchmarks: HumanEval/HumanEval+ \citep{chen2021humaneval,liu2023evalplus} and MBPP/MBPP+ \citep{austin2021mbpp,liu2023evalplus}. We call their mean the transfer average. On GSM8K, HumanEval/HumanEval+, and MBPP, our 32-step base scores match \citet{yang2026sigma} within 1.5 points (\Cref{app:sigma_seeds,tab:app_steps}). With the same LoRA configuration, 200-round update schedule, and seeds, we compare against supervised fine-tuning (SFT) on reference solutions and an uncentered positive-weight control. Full dataset splits, hyperparameters, runtime, and evaluation details are given in \Cref{app:sigma_train,app:sigma_seeds}.

\begin{table}[t]
\caption{\textbf{Sigma-3B math and code scores at round 200 with 32 guided steps per block (\%).} Trained rows report mean and sample standard deviation over three training seeds (four evaluations each), and the base model averages ten evaluations. KodCode uses 500 held-out problems, transfer scores are pass@1 (last column: their mean), and bold marks the highest displayed mean in each column (including ties after rounding).}
\label{tab:sigma_main}
\centering
\footnotesize
\medmuskip=1.8mu
\setlength{\tabcolsep}{2.8pt}
\begin{tabular}{@{}lccccccc@{}}
\toprule
 & GSM8K & KodCode & \multicolumn{5}{c}{Code transfer} \\
\cmidrule(lr){2-2}\cmidrule(lr){3-3}\cmidrule(l){4-8}
Method & Accuracy & Tests passed & HumanEval & HumanEval+ & MBPP & MBPP+ & Average \\
\midrule
Base model & 84.1 & 65.4 & 55.7 & 52.6 & 54.4 & 60.1 & 55.72 \\
\midrule
\multicolumn{8}{@{}l}{\emph{Supervised fine-tuning}} \\
SFT (CE)      & $82.4 \pm 0.4$ & $87.6 \pm 0.4$ & $69.9 \pm 0.6$ & $66.0 \pm 0.7$ & $57.0 \pm 0.3$ & $64.2 \pm 0.2$ & $64.26 \pm 0.33$ \\
SFT (MSE)     & $82.2 \pm 0.3$ & $88.6 \pm 0.4$ & $70.2 \pm 0.6$ & $66.8 \pm 0.6$ & $56.9 \pm 0.7$ & $64.1 \pm 0.5$ & $64.49 \pm 0.27$ \\
\midrule
\multicolumn{8}{@{}l}{\emph{Forward-process RL: token logits (cross-entropy)}} \\
Weighted CE   & $91.3 \pm 0.7$ & $\mathbf{90.5} \pm 0.8$ & $73.0 \pm 3.6$ & $\mathbf{68.4} \pm 4.4$ & $\mathbf{58.6} \pm 0.2$ & $\mathbf{64.7} \pm 0.7$ & $66.15 \pm 2.03$ \\
Logit NFT     & $91.2 \pm 0.5$ & $89.7 \pm 0.1$ & $\mathbf{73.7} \pm 1.4$ & $68.2 \pm 1.6$ & $\mathbf{58.6} \pm 0.5$ & $64.6 \pm 0.7$ & $\mathbf{66.29} \pm 0.86$ \\
\midrule
\multicolumn{8}{@{}l}{\emph{Forward-process RL: mean embeddings (squared error)}} \\
Weighted MSE  & $\mathbf{91.4} \pm 0.5$ & $88.3 \pm 0.9$ & $69.1 \pm 1.2$ & $64.4 \pm 1.3$ & $57.4 \pm 0.7$ & $63.8 \pm 0.2$ & $63.68 \pm 0.63$ \\
Embedding NFT & $90.3 \pm 1.4$ & $88.5 \pm 0.7$ & $70.1 \pm 0.3$ & $65.2 \pm 1.0$ & $56.7 \pm 1.3$ & $63.2 \pm 0.6$ & $63.81 \pm 0.18$ \\
\bottomrule
\end{tabular}
\end{table}

\subsection{Reasoning Gains over the Base Model}
\label{sec:sigma_gains}

Forward-process post-training improves Sigma-3B across all six benchmarks under all four RL objectives (\Cref{tab:sigma_main}), outperforming the base model in every individual run (\Cref{tab:app_gsm8k_seeds,tab:app_code_seeds}). On the two training tasks, RL raises GSM8K accuracy from 84.1\% to 90.3--91.4\% and held-out KodCode test pass fraction from 65.4\% to 88.3--90.5\%. Training on KodCode alone also lifts all four code-transfer benchmarks, including a 13--18 point gain on HumanEval and consistent gains on HumanEval+, MBPP, and MBPP+ (\Cref{tab:sigma_main}).

\begin{figure}[b]
  \centering
  \includegraphics[width=0.95\textwidth]{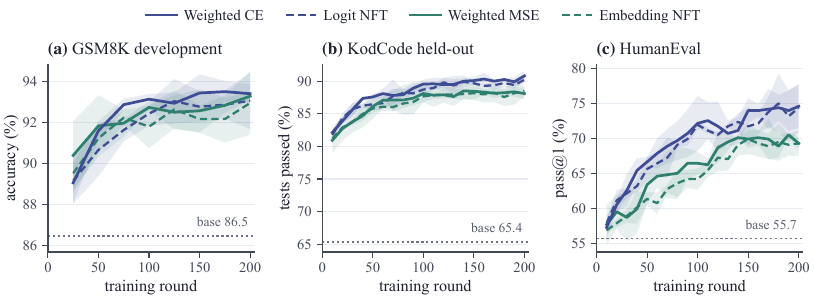}
  \caption{\textbf{Token logits lead on code, and weighted denoising tracks Logit and Embedding NFT.} We measure (a)~last-number accuracy on the GSM8K development set every 25 rounds and (b)~the fraction of tests passed on held-out KodCode and (c)~HumanEval pass@1 every 10 rounds for the four objectives in \Cref{alg:rwd}. Lines show means across three training runs and bands show one standard deviation. Code curves use one sampling seed per training run (\Cref{tab:sigma_main} averages four). Dashed lines denote NFT and dotted lines mark the base model.}
  \label{fig:curves}
\end{figure}

On GSM8K, development accuracy rises quickly over the first 100 rounds and then levels off (\Cref{fig:curves}a). Held-out KodCode pass rates rise rapidly early in training, with three of the four objectives climbing further between rounds 100 and 200 (\Cref{fig:curves}b), while HumanEval and HumanEval+ pass@1 keep improving beyond round 100 (\Cref{fig:curves}c, \Cref{fig:more_curves}c). \Cref{app:qual} shows prompts and model outputs for GSM8K, HumanEval, and KodCode.

\subsection{Comparison with SFT and Uncentered Weights}
\label{sec:sigma_baselines}

\paragraph{Online RL versus off-policy imitation (SFT).}
Online RL improves both math and code reasoning, whereas off-policy imitation of reference solutions improves only code (\Cref{tab:sigma_main}). Both SFT variants fall below the base model on GSM8K (82.2--82.4\% versus 84.1\%) and trail all four RL objectives by 8--9 points. On code, token-logit RL exceeds both SFT variants on all five benchmarks, and squared-error RL does so with the one-hot targets of \Cref{sec:sigma_targets} (\Cref{tab:mse_ablation}).

\paragraph{Group centering versus positive weights.}
Group centering gives below-average responses negative weight. In our uncentered control, we replace $w$ on mixed-reward groups with $w_{\max} r = (w + w_{\max})/2$ ($r \in [0, 1]$ from \eqref{eq:adv}). This preserves response ordering, halves the centered data gradient, and adds back $(w_{\max}/2)\,g(0)$ from \eqref{eq:group_tilt}.

On both GSM8K and KodCode, every centered run outperforms every uncentered run under the same loss (\Cref{tab:app_gsm8k_seeds,tab:app_code_seeds,tab:app_uncentered_seeds}). Without centering, GSM8K accuracy falls from 91.3\% to 21.6\% under cross-entropy and from 91.4\% to 41.6\% under squared error, with every run dropping at least 17 points below the base model. On code, one uncentered CE run collapses outright and the remaining two trail the Weighted CE mean by over 10 points on KodCode and HumanEval, while uncentered MSE trails Weighted MSE by about 4 points on both.

At $\beta = 1$, this uncentered loss equals the NFT objective without its $1 - r$ branch. As analyzed in \Cref{sec:posttrain}, the positive offset injects plain denoising on the model's own guided rollouts regardless of reward.

\begin{figure}[t]
  \centering
  \includegraphics[width=0.96\textwidth]{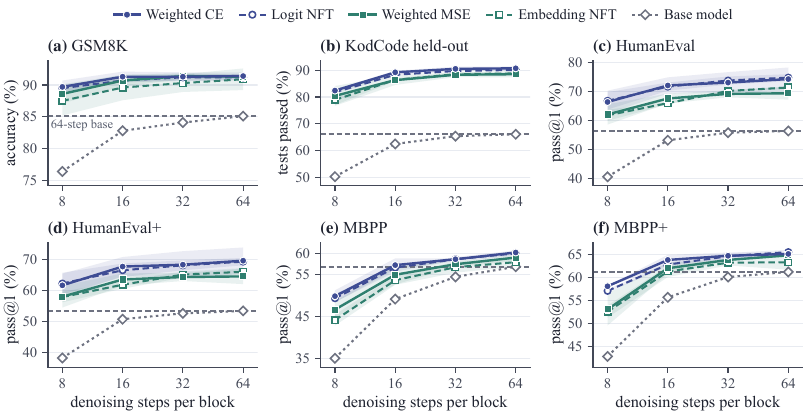}
  \caption{\textbf{RL helps most at few denoising steps.} Round-200 adapters of the four objectives in \Cref{alg:rwd}, trained with 32 steps per block and evaluated at 8, 16, 32, and 64 steps (with the step-matched score temperatures of \citealp{yang2026sigma}, \Cref{app:sigma_steps}) on (a)~GSM8K, (b)~held-out KodCode, and (c--f)~the four code-transfer benchmarks (\Cref{tab:app_steps} lists all scores). Lines show means across three training seeds, bands show one standard deviation, and horizontal dashed lines mark the 64-step base score, which all RL objectives surpass at 8 steps on GSM8K, KodCode, HumanEval, and HumanEval+.}
  \label{fig:steps}
\end{figure}

\subsection{Generalization Across Denoising Steps}
\label{sec:sigma_steps}

We evaluate round-200 adapters trained with 32-step guided rollouts at 8, 16, 32, and 64 guided steps per block without retraining. All four RL objectives in \Cref{alg:rwd} beat the base model on all six benchmarks at every matched step count, with the largest margins at 8 steps (\Cref{fig:steps,tab:app_steps}). Because forward-process updates train across the continuous SNR spectrum rather than on a fixed rollout chain, they decouple training from the test-time step budget.

At just 8 guided steps per block ($4\times$ fewer than during training), all four outperform the 64-step base model on GSM8K, KodCode, HumanEval, and HumanEval+. Cutting steps from 64 to 8 also hurts them much less than the base model (\Cref{tab:app_steps}). Even without guidance at 8 steps, Weighted CE and Weighted MSE still outperform the 8-step guided base model on all six benchmarks (\Cref{sec:noguide,tab:app_noguide}).

\subsection{Training Rule and Trained Output}
\label{sec:sigma_rules}

At 32 guided steps under the default normalizers of \Cref{alg:rwd}, switching between weighted denoising and NFT changes the code-transfer average by less than 0.2 points for either output, whereas switching the trained output moves it by 2.5 points under either rule (\Cref{tab:sigma_main}). On GSM8K, the two outputs are nearly tied.

Within each output space, weighted denoising and NFT produce overlapping learning curves and finish within 1.1 points of each other on all six benchmarks (\Cref{fig:curves,tab:sigma_main}). This agrees with \Cref{sec:denoiser,sec:posttrain}. Under group centering, matched normalizers, and $\beta = 1$, both rules share the same first-order data gradient at the collector parameters (\Cref{app:detached}), and immediate collector EMA updates (decay at most $0.2$) hold $\|\theta - \thold\|$ within a quarter of the largest step norm (\Cref{app:sigma_train}). The weighted loss also requires no collector prediction $z_{\mathrm{old}}$.

On code, token logits lead on all five benchmarks at every guided step count (\Cref{tab:app_steps}) and score higher in 28 of the 30 comparisons matched by rule, seed, and benchmark at 32 steps (\Cref{tab:app_code_seeds}). Three additional runs each of Weighted CE and Weighted MSE yield the same order on all five benchmark means with a 3.6-point transfer gap (\Cref{tab:app_second_runs}), so Weighted CE leads on the transfer average in all six paired runs.

This output gap also determines whether RL beats SFT on code transfer. Token-logit RL outperforms both SFT baselines, while squared-error RL trails them slightly under default normalization before surpassing both with either modification in \Cref{sec:sigma_targets}. Under SFT, cross-entropy and squared error stay within about one point of each other on every code benchmark. Unlike prior comparisons with trainable embeddings \citep{yang2026replaid,chen2026langflow,chavan2026lafa}, both losses here act on the same frozen embedding table $E$ and use the same final $\arg\max$ decoding over token logits. Removing guidance at 8 steps widens Weighted CE's lead over Weighted MSE to 9.7 points on code transfer and 4.7 points on GSM8K (\Cref{sec:noguide}).

\section{Embedding Geometry, Normalization, and Unguided Sampling}
\label{sec:geometry}

\Cref{sec:sigma_rules} showed that at 32 guided steps and under default normalization, cross-entropy and squared error nearly tie on GSM8K yet differ by 2.5 points on average across the four code-transfer benchmarks. We now test the geometric predictions of \Cref{prop:grad_softmax} directly on Sigma-3B (\Cref{sec:geo_probe}), evaluate modifications to the squared-error objective alongside SNR block weighting (\Cref{sec:sigma_targets}), and examine why the two outputs diverge more at few steps without guidance (\Cref{sec:noguide}).

\subsection{Nearby Tokens and Pointwise Gradient Probes}
\label{sec:geo_probe}

\begin{figure}[t]
  \centering
  \includegraphics[width=0.92\textwidth]{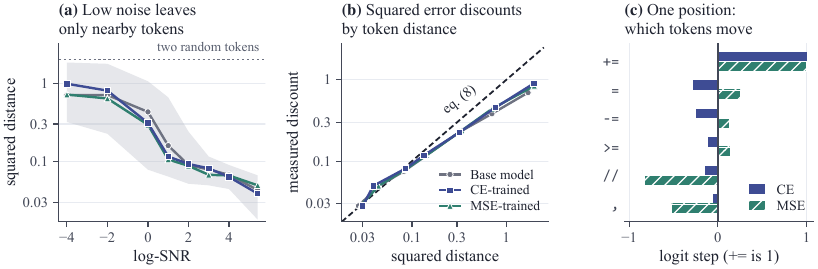}
  \caption{\textbf{Pointwise gradient geometry on Sigma-3B (KodCode).} (a)~Median squared distance between the two leading tokens at undecided positions ($\pi_{\max} < 90\%$). The band is the interquartile range of the base model, and CE-trained and MSE-trained are the round-100 weighted adapters. (b)~Measured discount against the same distance: median of $\|\nabla_\ell L_{\mathrm{emb}}\| / \|\nabla_\ell L_{\mathrm{tok}}\|$ divided per position by $\pi_{\max}(1 - \pi_{\max})$ for $50\% \le \pi_{\max} < 90\%$ (lower means weaker squared-error push, dashed line from \eqref{eq:two_token}). (c)~Logit steps of the two losses at one position of the base model ($\log s = 0$) whose written token is \texttt{+=}, each scaled to raise \texttt{+=} by 1.}
  \label{fig:price}
\end{figure}

By \Cref{prop:grad_softmax}, the two losses diverge most when competing tokens have nearby embeddings. Although Sigma spreads its table over the unit sphere (random squared distance $\approx 2$, \citealp{yang2026sigma}), tokens in use remain crowded. In KodCode responses, 91\% of tokens have another token in use within squared distance $0.1$, compared with 90\% on GSM8K. Close pairs include \texttt{0}/\texttt{1} and \texttt{max}/\texttt{min}, as well as the semantically opposite operators \texttt{==} and \texttt{!=} (\Cref{fig:evidence}a). Under \eqref{eq:snr_noise}, given $Y_i = v$ and $e_u \ne e_v$, the probability that position $i$'s rescaled observation $X_{s, i}/s$ lies closer to $e_u$ than to $e_v$ is $\Phi(-\sqrt{s}\|e_u - e_v\|/2)$, where $\Phi$ is the standard normal CDF. At a fixed pairwise error rate, separating \texttt{==} from \texttt{!=} (squared distance $0.06$) therefore requires about $33\times$ the SNR of a pair at squared distance $2$, while at fixed two-token probabilities the MSE-to-CE logit-gradient ratio in \eqref{eq:two_token} is smaller by the same factor.

Confusing near neighbors is far more costly on code than on math. Replacing one token of a correct response with its nearest token in use breaks a KodCode program in 81\% of cases, whereas it changes a GSM8K verdict in only 2\% because the verifier checks only the final number. Letting Weighted CE regenerate all subsequent blocks after one random-position swap still fails in 81\% of KodCode cases versus 9\% on GSM8K (\Cref{app:sigma_probe}).

These near neighbors dominate low-noise decisions. On KodCode, the fraction of positions where the base model is undecided ($\pi_{\max} < 90\%$) falls from 85\% at $\log s = -4$ to 5\% at $\log s = 4$ (\Cref{app:sigma_probe}). Over the same range, the median squared distance between the top two candidates at undecided positions drops tenfold (\Cref{fig:price}a). The share of undecided positions where the runner-up is one of the leading token's ten nearest neighbors out of 131,072 tokens rises from 59\% at $\log s = 2$ to 86\% at $\log s = 4$ (\Cref{fig:evidence}b). What remains undecided at low noise is therefore mostly a choice between close neighbors, where squared error applies its weakest logit push.

To test \Cref{prop:grad_softmax}, we measure unnormalized per-position gradients at fixed noise levels (\Cref{app:sigma_probe}). Across the base model and the round-10 and round-100 adapters, both losses induce nearly collinear mean-embedding shifts (size-weighted cosine 0.96--1.00, \Cref{fig:evidence}d), moving the local denoising field in essentially the same direction. They diverge in how they assign credit across tokens. Where a completion writes \texttt{+=}, cross-entropy raises only \texttt{+=}, while squared error also raises nearby \texttt{=} and \texttt{-=} (\Cref{fig:price}c).

Squared error also weakens as competing embeddings approach each other, even at fixed confidence (\Cref{fig:price}b, \Cref{fig:evidence}c). At low-noise undecided positions ($\log s \ge 2$), the two-token law \eqref{eq:two_token} predicts the measured gradient ratio within a factor of two in 84--95\% of cases across the five checkpoints, with no fitted constant.

\subsection{Modifying the Squared-Error Objective}
\label{sec:sigma_targets}

Motivated by the distance scaling in \Cref{prop:grad_softmax}, we test two modifications to the squared-error objective alongside SNR block weighting on KodCode. For a response of $M$ tokens $v_1, \dots, v_M$, predictions $\pi_i$ and $f_i = E^\top \pi_i$, and weight $w$, the three squared-error objectives share
\begin{equation}
  \frac{w}{\operatorname{sg}(D)} \cdot \frac{1}{M}\sum_{i=1}^M \frac{1}{2}\|z_i - t_i\|^2,
  \label{eq:sq_norm}
\end{equation}
where $\operatorname{sg}$ stops the gradient and $D$ is one scalar divisor per response (reweighting responses relative to each other without altering relative token weights inside a response):
\begin{itemize}[leftmargin=1.5em,parsep=0pt,itemsep=3pt,topsep=2pt]
  \item \emph{Weighted MSE} sets $z_i = f_i$ and $t_i = e_{v_i}$ with $D = L_1 := \frac{1}{M}\sum_{i=1}^M \frac{1}{2}\|z_i - t_i\|_1$ (any shared dimension factor in the numerator and denominator cancels).
  \item \emph{Simplex MSE} moves the squared-error loss onto the token simplex with one-hot targets, setting $z_i = \pi_i$ and $t_i = \mathbf{1}_{v_i}$ with $D = L_1$ on these vectors (keeping $E$ for sampling, self-conditioning, and the anchor). Replacing $E$ by the identity preserves the tilted posterior $\pi^\star$ in \Cref{prop:shared_target} and makes distinct tokens equidistant ($\|\mathbf{1}_u - \mathbf{1}_v\|^2 = 2$) in \Cref{prop:grad_softmax}.
  \item \emph{Self-normalized MSE} keeps $E$ intact and replaces $D$ with the response's own squared error $D = \mathrm{MSE} := \frac{1}{M}\sum_{i=1}^M \frac{1}{2}\|z_i - t_i\|^2$, mirroring Weighted CE's self-normalization.
\end{itemize}
\begin{table}[t]
\caption{\textbf{Ablation of embedding distance, detached divisors, and SNR weighting on Sigma-3B.} Simplex MSE uses equidistant one-hot targets on the token simplex, Self-normalized MSE cancels the response-level distance scale, Confidence-normalized MSE divides each token's loss by the detached $\max(1 - \pi_{\max}, 10^{-3})$, and $\times s$ multiplies each block's loss by its SNR $s_k$ (\emph{Path-matched MSE} combines $s_k$ weighting with the MSE divisor). For SNR-weighted rows, $s_k$ weights both numerator and detached divisor before averaging over tokens. Round-200 code scores (\%) follow \Cref{tab:sigma_main} across three seeds (four evaluations each, with per-seed scores in \Cref{tab:app_code_seeds,tab:app_conf_seeds} and a plot in \Cref{fig:distance_bars}). Bold marks the highest displayed mean per column.}
\label{tab:mse_ablation}
\centering
\scriptsize
\medmuskip=1.8mu
\renewcommand{\arraystretch}{0.95}
\setlength{\tabcolsep}{2.2pt}
\begin{tabular}{@{}lcc@{\hspace{5pt}}c@{\hspace{5pt}}ccccc@{}}
\toprule
 & Prediction / & Detached & KodCode & \multicolumn{5}{c}{Code transfer} \\
\cmidrule(lr){4-4}\cmidrule(l){5-9}
Objective & weight & divisor $D$ & Tests passed & HumanEval & HumanEval+ & MBPP & MBPP+ & Average \\
\midrule
Base model                & --         & --               & $65.4$ & $55.7$ & $52.6$ & $54.4$ & $60.1$ & $55.72$ \\
\midrule
Weighted MSE              & $f,\,1$    & $L_1$            & $88.3 \pm 0.9$ & $69.1 \pm 1.2$ & $64.4 \pm 1.3$ & $57.4 \pm 0.7$ & $63.8 \pm 0.2$ & $63.68 \pm 0.63$ \\
Weighted MSE $\times s$   & $f,\,s$    & $s\,L_1$         & $88.3 \pm 0.8$ & $70.0 \pm 2.5$ & $64.8 \pm 2.1$ & $57.1 \pm 0.8$ & $63.2 \pm 0.9$ & $63.78 \pm 1.14$ \\
Simplex MSE               & $\pi,\,1$  & $L_1$            & $88.9 \pm 0.1$ & $\mathbf{73.0} \pm 0.9$ & $68.4 \pm 0.5$ & $58.3 \pm 0.5$ & $\mathbf{65.2} \pm 0.6$ & $\mathbf{66.21} \pm 0.14$ \\
Self-normalized MSE       & $f,\,1$    & $\mathrm{MSE}$   & $89.3 \pm 0.6$ & $72.5 \pm 2.1$ & $\mathbf{68.6} \pm 2.4$ & $58.7 \pm 0.3$ & $64.0 \pm 0.2$ & $65.95 \pm 1.18$ \\
Path-matched MSE          & $f,\,s$    & $s\,\mathrm{MSE}$ & $89.0 \pm 1.1$ & $72.2 \pm 1.5$ & $68.0 \pm 1.3$ & $58.7 \pm 0.9$ & $63.8 \pm 0.2$ & $65.69 \pm 0.82$ \\
Confidence-normalized MSE & $f,\,1$    & $L_1$            & $89.4 \pm 0.4$ & $72.7 \pm 1.6$ & $67.3 \pm 1.9$ & $\mathbf{58.9} \pm 0.3$ & $63.7 \pm 0.8$ & $65.64 \pm 1.05$ \\
\midrule
Weighted CE               & $\ell,\,1$ & $\mathrm{CE}$    & $\mathbf{90.5} \pm 0.8$ & $\mathbf{73.0} \pm 3.6$ & $68.4 \pm 4.4$ & $58.6 \pm 0.2$ & $64.7 \pm 0.7$ & $66.15 \pm 2.03$ \\
\bottomrule
\end{tabular}
\end{table}

Sampling, rewards, group weights, noise levels, and optimizer match Weighted MSE (\Cref{app:sigma_train}). At fixed probabilities, scaling all active embedding differences by $c > 0$ scales squared error by $c^2$ and $L_1$ by $c$, leaving one factor of $c$ uncanceled under $D = L_1$ (\Cref{app:grad_softmax,tab:grad_divisor}). For example, a response deciding between pairs at squared distance $0.06$ (such as \texttt{==}/\texttt{!=}) retains only $\sqrt{0.06 / 2} \approx 17\%$ of the gradient scale for pairs at squared distance $2$ with the same probabilities, up to the $L_1$/$L_2$ direction factor. Simplex MSE makes all distinct token pairs equidistant while keeping $\pi(u)\pi(v)$, and $D = \mathrm{MSE}$ cancels both powers of $c$.

\begin{figure}[t]
  \centering
  \includegraphics[width=0.94\textwidth]{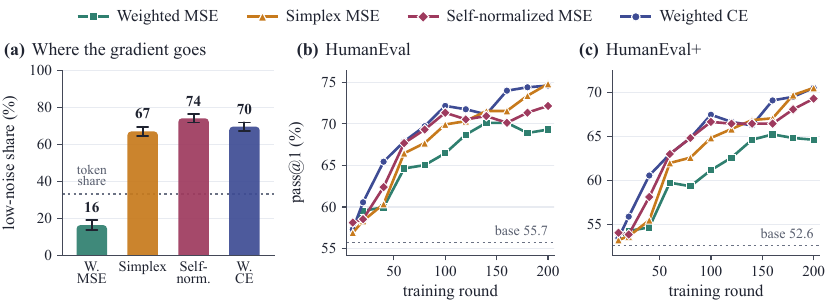}
  \caption{\textbf{Simplex and Self-normalized MSE restore low-noise gradients and improve code transfer.} (a)~Share of the squared logit-gradient norm, after division by $D$, from blocks with $\log s \ge 2$ on the base model (920 responses from four KodCode rollout batches, bootstrap standard errors). The dotted line marks the 33\% token share. (b,\,c)~HumanEval and HumanEval+ pass@1 during training over three seeds (one evaluation per seed, dotted lines mark the base model).}
  \label{fig:distance_curves}
\end{figure}

Both modifications largely close the 2.5-point code-transfer gap (\Cref{tab:mse_ablation}) and track Weighted CE across 8--64 guided steps (\Cref{tab:app_steps}). Simplex MSE and Self-normalized MSE reach 66.21\% and 65.95\% on the transfer average (versus 66.15\% for Weighted CE) and beat both SFT baselines, with every run of either variant beating every Weighted MSE run (\Cref{tab:app_code_seeds}). Since Simplex MSE retains the squared-error form and Self-normalized MSE retains the mean-embedding targets, neither squared error nor mean-embedding prediction alone causes the gap.

From round 60 onward, both variants remain at or above Weighted MSE on HumanEval and HumanEval+ (\Cref{fig:distance_curves}b,\,c). On held-out KodCode, both variants fall between Weighted MSE and Weighted CE in the main runs. On GSM8K, Simplex MSE and Self-normalized MSE average 90.8\% and 90.9\%, respectively, at 32 guided steps (\Cref{tab:app_gsm8k_seeds}). In the additional runs, Self-normalized MSE likewise closes most of the transfer gap (\Cref{tab:app_second_runs}).

\paragraph{Low-noise gradient share and SNR weighting.}
Low-noise blocks (${\log s \ge 2}$) contain one third of sampled tokens and are where nearby tokens are resolved. On the base model, they contribute only 16\% of the divided squared logit-gradient norm under Weighted MSE, compared with roughly 70\% under Weighted CE and both modifications (\Cref{fig:distance_curves}a).

Single-step LoRA parameter gradients show the same gap: the low-noise share is 2\% under Weighted MSE, versus 28\% under Weighted CE and 33--34\% under Simplex and Self-normalized MSE (\Cref{tab:app_lora_probe}). Randomly permuting the rows of $E$ inside the loss preserves the distribution of pairwise distances across the vocabulary but changes the distances between competing tokens, raising Weighted MSE's low-noise LoRA share from 2\% to 58\%. Keeping the original embeddings and replacing only the divisor with that of Simplex MSE leaves the share below 1\%. The low-noise gradient share thus depends on which tokens are neighbors in embedding space. After 100 rounds (seed 18), Weighted MSE still moves low-noise top-2 log-odds only 0.62--0.65 times as far as Weighted CE (\Cref{app:sigma_probe}).

The detached divisor accounts for much larger gains than SNR weighting (\Cref{tab:mse_ablation}). Under uniform $\log s$ sampling, multiplying each block by $s$ gives the $ds$ weighting that links squared error to log-likelihood and KL divergence in the unnormalized continuous limit (\Cref{thm:guarantee,prop:app_noise_measure}; \citealp{venkat2012pointwise}). With detached normalization, however, blockwise $s$ weighting adds only 0.1 points to Weighted MSE (\emph{Weighted MSE $\times s$}), whereas replacing $L_1$ by $\mathrm{MSE}$ adds 2.3 points without $s$ and 1.9 points with $s$ (\emph{Path-matched MSE}, \Cref{tab:mse_ablation}).

\noindent\begin{minipage}{\linewidth}
\paragraph{Confidence and gradient magnitude.}
Besides the squared distance, \eqref{eq:two_token} contains the confidence factor $\pi(u)\pi(v)$, which shrinks as the prediction becomes certain. To test per-token gradient magnitude in both directions under Weighted MSE's detached $L_1$ divisor, we compare two rescalings:
\[
\begin{aligned}
  \text{\emph{Confidence-normalized MSE}:} &\quad \frac{L_{\mathrm{emb}}(f, v)}{\operatorname{sg}(\max(1 - \pi_{\max}, 10^{-3}))}, \\
  \text{\emph{Gradient-matched CE}:} &\quad \operatorname{sg}\!\big(\pi(v)(1 - \pi(v))\|e_v - \bar{e}_{-v}\|^2\big)\, L_{\mathrm{tok}}(\ell, v).
\end{aligned}
\]
\end{minipage}\par
Confidence-normalized MSE keeps the embeddings intact and cancels the vanishing $1 - \pi_{\max}$ factor above $10^{-3}$. It reaches 65.64\% on the transfer average, recovering 1.96 of the 2.47 points separating Weighted MSE from Weighted CE (\Cref{tab:mse_ablation,tab:app_conf_seeds}), while raising the base-model single-step low-noise LoRA share from 2\% to 7\% (versus 28\% for Weighted CE, \Cref{tab:app_lora_probe}).

With Weighted CE's response divisor, both \emph{Confidence-discounted CE} and \emph{Confidence- and distance-discounted CE} lose less than one point on the transfer average (\Cref{app:sigma_train,tab:app_conf_seeds}). By contrast, Gradient-matched CE changes both the per-token multiplier and the divisor to give the target logit exactly its gradient under Weighted MSE, while keeping cross-entropy's direction on the remaining tokens. Its transfer average falls to 62.74\%, below the seed-matched Weighted MSE run for all three seeds (\Cref{tab:app_code_seeds,tab:app_conf_seeds}). Confidence normalization thus closes most of the transfer gap for Weighted MSE, while matching the target-logit gradient lowers Weighted CE below Weighted MSE.

\paragraph{Removing the divisor.}
The response divisor matters most for cross-entropy. With $D = 1$, Weighted MSE scores 64.12\% on code transfer (versus 63.68\%), whereas Weighted CE drops from 66.15\% to 46.66\%, nine points below the base model (\Cref{tab:sigma_main,tab:app_conf_seeds}). Under a negative weight, unnormalized cross-entropy keeps pushing $\ell(v)$ down in proportion to $1 - \pi(v)$ even as $\pi(v) \to 0$, unless the divisor $\mathrm{CE}$ damps it. Under squared error, the target-logit push $\pi(v)\|e_v - f\|^2$ fades by itself as $\pi(v) \to 0$ (\Cref{app:grad_softmax,tab:grad_divisor}).

\paragraph{Reversal without negative feedback.}
Under uncentered weights, every squared-error run beats every cross-entropy run across all five code benchmarks (\Cref{tab:app_uncentered_seeds}). This reversal is consistent with the same local geometry. Cross-entropy pushes harder between nearby tokens, which helps separate good completions from bad ones under negative weights, but without negative feedback pulls the model more strongly toward its own samples (\Cref{sec:posttrain}).

\begin{figure}[!t]
  \centering
  \includegraphics[width=0.80\textwidth]{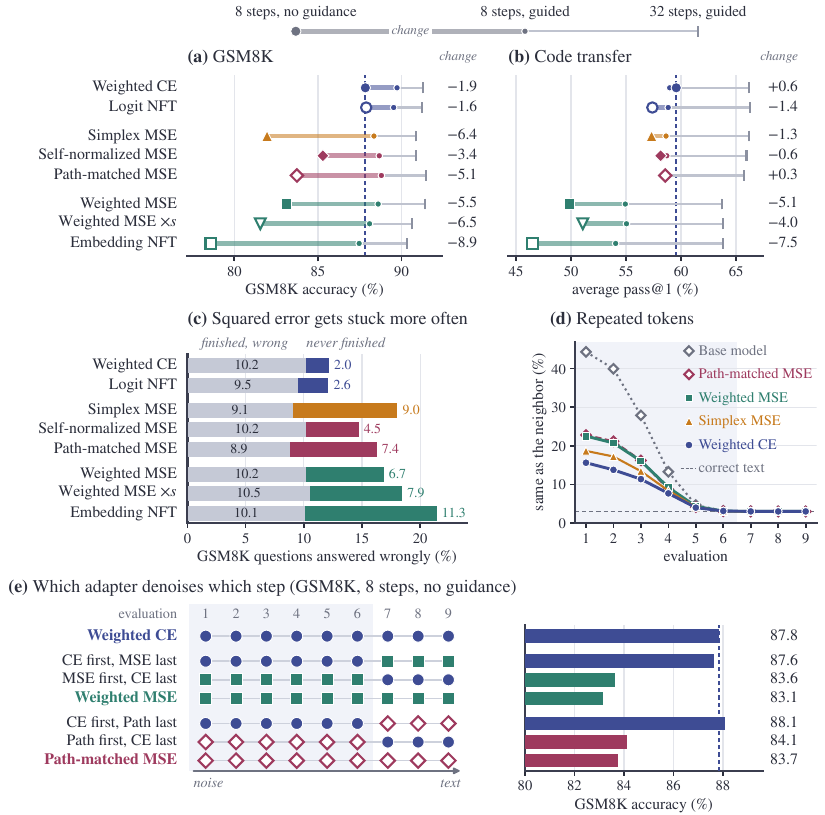}
  \caption{\textbf{Cross-entropy holds up best at few steps without guidance.} (a,\,b)~GSM8K accuracy and average code-transfer score at 32 guided steps (tick), 8 guided steps (dot), and 8 unguided steps (large marker). Right-hand numbers show the change from dropping guidance at 8 steps. (c)~GSM8K questions answered wrongly at 8 unguided steps: finished (gray) or cut off at 256 tokens (color). (d)~Share of neighboring positions with the same leading token at the nine evaluations of an 8-step block on noisy correct GSM8K responses. The dashed line is the share in the clean responses. (e)~8-step unguided GSM8K accuracy when one adapter handles evaluations 1--6 (shaded) and the other handles 7--9 (three seed-matched pairs per comparison). Dashed lines in (a), (b), and (e) mark Weighted CE without guidance.}
  \label{fig:noguide}
\end{figure}

\subsection{Few-Step Sampling Without Guidance}
\label{sec:noguide}

We collect training rollouts with classifier-free guidance (scale $3$) while updating the unguided denoiser. Evaluating the round-200 adapters at 8 unguided steps (scale $1$, halving evaluations per step) tests the trained denoiser directly and widens the split between the two outputs (\Cref{fig:noguide}a,\,b and \Cref{tab:app_noguide}). Weighted MSE loses 5.5 points on GSM8K and 5.1 on code transfer, whereas Weighted CE loses 1.9 on GSM8K and gains 0.6 on code transfer, leading by 4.7 and 9.7 points, respectively. These margins remain similar at score temperatures $0.4$ and $0.5$ (\Cref{app:sigma_steps}). At the default temperature, the gap between Logit NFT and Embedding NFT is even larger.

On code transfer, every modified squared-error objective in \Cref{tab:mse_ablation} except Weighted MSE $\times s$ again closes most of the gap (57.3--58.6\% versus 59.6\% for Weighted CE), while Confidence-discounted CE falls well behind (\Cref{tab:app_noguide}). On GSM8K, by contrast, none of Self-normalized, Path-matched, or Simplex MSE closes the gap on average. Restoring guidance at 8 steps narrows Weighted CE's GSM8K lead to 1.1 points, and raising the unguided budget to 32 steps narrows it to under 2 points at both tested temperatures (\Cref{tab:app_steps,app:sigma_steps}).

\paragraph{Unfinished responses.}
On 8-step unguided GSM8K, Weighted CE and Weighted MSE finish with a wrong answer equally often (10.2\%), but 2.0\% of Weighted CE responses versus 6.7\% of Weighted MSE responses run to the 256-token limit without finishing, typically repeating one token (\Cref{fig:noguide}c). Pairing responses by question and sampling seed within each training seed, we find that 3.2 of the 4.7 points come from pairs finished by only one model and 1.5 from pairs finished by both (\Cref{app:sigma_steps}).

Code benchmarks show the same cutoff pattern. Averaged over HumanEval, MBPP, and MBPP+, 5.5\% of programs never finish under Weighted CE, versus 19.6\% under Weighted MSE and 3.2--8.3\% for the four MSE variants that close most of the code-transfer gap (\Cref{app:sigma_steps}).

\paragraph{Early denoising steps.}
At the first denoiser evaluation of each block on noisy correct responses, both models predict the right token equally often, yet Weighted MSE more often predicts the same token at neighboring positions (22.5\% versus 15.6\% on GSM8K, \Cref{fig:noguide}d) and is less confident (mean leading-token probability 48\% versus 68\%). Both differences vanish by evaluation 7. Across the 24 GSM8K adapters in \Cref{tab:app_noguide}(a), both measures order the accuracy lost without guidance almost monotonically (Spearman $\rho = 0.93$ for repetition and $-0.93$ for confidence), with the same pattern across the 30 KodCode adapters (\Cref{app:sigma_steps}).

We use two interventions to examine when the gap emerges and how confidence contributes to it on 8-step unguided GSM8K (\Cref{app:sigma_steps}). Switching adapters within each nine-evaluation block (eight denoising steps plus final readout) localizes most of the gap to evaluations 1--6. Holding the other evaluations fixed, switching from Weighted MSE to Weighted CE raises GSM8K accuracy by 4.2--4.5 points in evaluations 1--6, versus 0.2--0.5 points in evaluations 7--9, with a similar pattern for Path-matched MSE (\Cref{fig:noguide}e).

To test the role of confidence, we rescale logits in evaluations 1--6 so each adapter keeps its own token ranking while taking the other adapter's leading-token probability. Weighted MSE accuracy rises from 83.1\% to 84.6\% and Weighted CE falls from 87.8\% to 85.7\%. In both directions, the shift comes mainly from changes in response completion (\Cref{app:sigma_steps}).

\section{Related Work}
\label{sec:related}

\paragraph{Reinforcement learning for diffusion models.}
Reverse-process methods, including DDPO \citep{black2024ddpo} and Flow-GRPO \citep{liu2025flowgrpo}, treat a stochastic sampler as a Markov decision process (MDP), while DRaFT backpropagates differentiable rewards through the sampling trajectory \citep{clark2024draft}. Forward-process methods instead discard the trajectory and train on completed samples, letting the reward change the weights or the target of the pretraining loss. In continuous diffusion, this loss is typically a squared error on velocities. It has been weighted by rewards \citep{fan2025orwcfm}, as in reward-weighted regression \citep{peters2007rwr}, or by signed advantages in AWM \citep{xue2026awm}. DiffusionNFT weights the losses of two reflected predictions \citep{zheng2026diffusionnft}, while RAM derives a reward-corrected regression target \citep{bergmeister2026ram}. RVM unifies AWM, DiffusionNFT, and RAM as weighted velocity matching \mbox{\citep{choi2026rvm}}. In discrete diffusion, the pretraining loss is typically a cross-entropy on tokens, and DMPO weights it to fit a reward-tilted distribution \citep{zhu2026dmpo}. DDPP learns to sample from a reward-tilted posterior \citep{rectorbrooks2025ddpp}, and DAM matches reward-tilted transition rates via discrete adjoints \citep{so2026dam}. SEPO derives policy gradients from concrete scores \citep{zekri2025sepo}, while d1, LLaDA 1.5, SPG, and wd1 rely on likelihood bounds or surrogates \citep{zhao2025d1,zhu2026llada15,wang2026spg,tang2026wd1}. A broader survey of RL for diffusion models across images, video, language, robotics, and science can be found in \citet{ma2026survey}.

The forward-process methods above typically vary the training rule while taking the prediction space as given. We add a second axis: which output the reward trains. Logit-parameterized CDLMs produce both token probabilities and mean embeddings, so the same reward-tilted target yields weighted cross-entropy on token logits or weighted squared error on mean embeddings. Both losses share the same optimal denoising field under nonnegative weights (\Cref{prop:shared_target}), while \Cref{prop:grad_softmax} relates their logit gradients exactly for weights of either sign. We also extend reflected-branch updates to both outputs as Logit NFT and Embedding NFT. Within each output space, weighted denoising and NFT yield proportional first-order signals at an exact reference denoiser. To second order, the training rule sets the curvature coefficient, while the output sets the metric: Fisher--Rao on the token simplex or Euclidean in embedding space (\Cref{sec:denoiser}). The population optimum of Embedding NFT is a projected linear shift (\Cref{app:weighted_nft}), extending the unconstrained result of \citet[Theorem~3.2]{zheng2026diffusionnft}. For Logit NFT, we derive an exact $\arsinh$ tilt on the simplex interior (\Cref{app:lnft_exact}).

\paragraph{Continuous diffusion language models.}
Diffusion-LM denoised learned word embeddings with squared error \citep{li2022diffusionlm}, whereas CDCD predicted token probabilities with cross-entropy and denoised with their mean embedding \citep{dieleman2022cdcd}. Plaid trained this construction with low-dimensional embeddings under a likelihood bound whose diffusion term is a squared error \citep{gulrajani2023plaid}. Several recent CDLMs now match or surpass discrete diffusion. FMLM uses one-hot embeddings \citep{lee2026fmlm}, LangFlow learns its embeddings jointly with the denoiser \citep{chen2026langflow}, ELF takes them from a frozen pretrained encoder and decodes only at the last step \citep{hu2026elf}, and Lafa combines token cross-entropy and embedding squared error \citep{chavan2026lafa}. RePlaid shows that the Plaid recipe scales competitively with discrete diffusion \citep{yang2026replaid}, and Sigma takes it to 3B and 8B parameters \citep{yang2026sigma}. \citet{tang2026survey} survey recent developments in CDLMs.

\paragraph{Reinforcement learning for CDLMs.}
RL post-training for CDLMs remains nascent. CFRL \citep{han2026cfrl} models the stochastic sampler of a task-fine-tuned ELF model as an MDP, and its pathwise variants backpropagate through a learned critic whose head is refit after each policy update. The authors evaluate CFRL on four synthetic reasoning tasks, leaving natural-language tasks untested, and add a separate self-training loop on unlabeled problems to transfer RL gains reliably to cheaper samplers. CEDR \citep{cheng2026cedr} applies DiffusionNFT in the continuous latent space of an ELF-based model and injects each problem's reference solution into every rollout group. In concurrent and independent work, \citet{abdessaied2026flung} post-train FLUNG with offline direct preference optimization (DPO) followed by GRPO updates on a cross-entropy likelihood proxy adapted from d1 \citep{zhao2025d1}. With one update per rollout batch, the gradient of FLUNG's policy-ratio term takes the same weighted cross-entropy form as the gradient of our Weighted CE objective. Both studies show clear reasoning gains from RL post-training.

None of these prior or concurrent works, however, directly compares token-space and embedding-space RL under the same training procedure. We study this choice through the geometry of the updates, contrasting the Fisher--Rao metric on the token probability simplex with the Euclidean metric in embedding space. We evaluate both outputs on Sigma-3B with the same base model, sampler, rollout budget, and evaluation protocol (\Cref{sec:sigma_rules}) and explain when and why local geometry and normalization matter (\Cref{sec:geometry}). Starting directly from the base checkpoint with verifier rewards alone, our approach avoids preliminary SFT or DPO stages, learned critics, reference solutions, and likelihood proxies, and its gains transfer to fewer denoising steps without further training (\Cref{sec:sigma_steps}).

\section{Conclusion and Future Work}
\label{sec:conclusion}

We developed a forward-process RL framework for continuous diffusion language models that trains all blocks in parallel from a single verifier reward per response, without computing sequence likelihoods. Pairing reward-weighted denoising and DiffusionNFT with either token logits or mean embeddings yields four objectives (Weighted CE, Weighted MSE, Logit NFT, and Embedding NFT) that consistently improve mathematical reasoning and code generation on Sigma-3B. At just 8 guided steps per block, all four post-trained models outperform the 64-step base model on GSM8K, KodCode, HumanEval, and HumanEval+.

Under nonnegative weights, cross-entropy and squared error recover the same optimal denoising field, yet induce distinct local geometries: Fisher--Rao on the token simplex versus Euclidean in embedding space. With squared error, confusing tokens with nearby embeddings can produce a weak training signal even when the substitution changes the meaning of a program. At 32 guided steps under default normalization, the choice of output matters more for code transfer than the training rule, with token logits leading under both rules. Self-normalization alone closes most of the gap between squared error and cross-entropy without changing the embedding targets. Equidistant one-hot targets have a similar effect. Both modifications remain effective on code transfer at 8 unguided steps, while cross-entropy retains an advantage on GSM8K.

We see two directions for future work. The first is to unfreeze the embedding table and train it jointly with the denoiser to investigate how reward feedback reshapes the embedding geometry. The second is to explore reward-guided distillation toward one-step denoising per block for efficient generation and reasoning.

\clearpage
{\footnotesize
\setlength{\bibsep}{1.2pt plus 0.3pt}
\bibliographystyle{abbrvnat}
\bibliography{references}

@article{guo2025deepseekr1,
  author  = {Guo, Daya and Yang, Dejian and Zhang, Haowei and Song, Junxiao and Wang, Peiyi and others},
  title   = {{DeepSeek-R1} incentivizes reasoning in {LLMs} through reinforcement learning},
  journal = {Nature},
  volume  = {645},
  number  = {8081},
  pages   = {633--638},
  year    = {2025},
  doi     = {10.1038/s41586-025-09422-z}
}

@inproceedings{liu2025prorl,
  author    = {Liu, Mingjie and Diao, Shizhe and Lu, Ximing and Hu, Jian and Dong, Xin and Choi, Yejin and Kautz, Jan and Dong, Yi},
  title     = {{ProRL}: Prolonged reinforcement learning expands reasoning boundaries in large language models},
  booktitle = {Advances in Neural Information Processing Systems},
  volume    = {38},
  pages     = {20475--20508},
  year      = {2025},
  doi       = {10.52202/085713-0608}
}

@inproceedings{li2022diffusionlm,
  author    = {Li, Xiang Lisa and Thickstun, John and Gulrajani, Ishaan and Liang, Percy and Hashimoto, Tatsunori B.},
  title     = {{Diffusion-LM} improves controllable text generation},
  booktitle = {Advances in Neural Information Processing Systems},
  volume    = {35},
  pages     = {4328--4343},
  year      = {2022}
}

@article{dieleman2022cdcd,
  author  = {Dieleman, Sander and Sartran, Laurent and Roshannai, Arman and Savinov, Nikolay and Ganin, Yaroslav and Richemond, Pierre H. and Doucet, Arnaud and Strudel, Robin and Dyer, Chris and Durkan, Conor and Hawthorne, Curtis and Leblond, R{\'e}mi and Grathwohl, Will and Adler, Jonas},
  title   = {Continuous diffusion for categorical data},
  journal = {arXiv preprint arXiv:2211.15089},
  year    = {2022}
}

@inproceedings{gulrajani2023plaid,
  author    = {Gulrajani, Ishaan and Hashimoto, Tatsunori B.},
  title     = {Likelihood-based diffusion language models},
  booktitle = {Advances in Neural Information Processing Systems},
  volume    = {36},
  pages     = {16693--16715},
  year      = {2023}
}

@inproceedings{chen2026langflow,
  author    = {Chen, Yuxin and Liang, Chumeng and Sui, Hangke and Guo, Ruihan and Cheng, Chaoran and You, Jiaxuan and Liu, Ge},
  title     = {{LangFlow}: Continuous diffusion rivals discrete in language modeling},
  booktitle = {Advances in Neural Information Processing Systems},
  year      = {2026}
}

@inproceedings{hu2026elf,
  author    = {Hu, Keya and Qiu, Linlu and Lu, Yiyang and Zhao, Hanhong and Li, Tianhong and Kim, Yoon and Andreas, Jacob and He, Kaiming},
  title     = {{ELF}: Embedded language flows},
  booktitle = {Advances in Neural Information Processing Systems},
  year      = {2026}
}

@inproceedings{lee2026fmlm,
  author    = {Lee, Chanhyuk and Yoo, Jaehoon and Agarwal, Manan and Shah, Sheel and Huang, Jerry and Raghunathan, Aditi and Hong, Seunghoon and Boffi, Nicholas M. and Kim, Jinwoo},
  title     = {Flow map language models: One-step language modeling via continuous denoising},
  booktitle = {Advances in Neural Information Processing Systems},
  year      = {2026}
}

@misc{tang2026survey,
  author       = {Tang, Sophia and Lee, Chanhyuk and Eijkelboom, Floor and Kim, Jinwoo},
  title        = {A survey on continuous diffusion and flow language models},
  howpublished = {Preprint, \href{https://continuous-lm.github.io/}{continuous-lm.github.io}},
  year         = {2026}
}

@inproceedings{yang2026replaid,
  author    = {Yang, Zhihan and Guo, Wei and Zhang, Shuibai and Sahoo, Subham Sekhar and Chen, Yongxin and Vahdat, Arash and Mardani, Morteza and Thickstun, John},
  title     = {Continuous diffusion scales competitively with discrete diffusion for language},
  booktitle = {Advances in Neural Information Processing Systems},
  year      = {2026}
}

@article{yang2026sigma,
  author  = {Yang, Zhihan and Guo, Wei and Lemercier, Jean-Marie and Welker, Simon and Kamani, Mohammad Mahdi and Fu, Yonggan and Norouzi, Sajad and Berner, Julius and Geffner, Tomas and Kreis, Karsten and Chen, Yongxin and Tao, Molei and Thickstun, John and Molchanov, Pavlo and Juki{\'c}, Ante and Vahdat, Arash and Mardani, Morteza},
  title   = {Large language continuous diffusion models},
  journal = {arXiv preprint arXiv:2610.02665},
  year    = {2026}
}

@inproceedings{zhao2025d1,
  author    = {Zhao, Siyan and Gupta, Devaansh and Zheng, Qinqing and Grover, Aditya},
  title     = {{d1}: Scaling reasoning in diffusion large language models via reinforcement learning},
  booktitle = {Advances in Neural Information Processing Systems},
  volume    = {38},
  pages     = {63142--63175},
  year      = {2025}
}

@inproceedings{tang2026wd1,
  author    = {Tang, Xiaohang and Dolga, Rares and Yoon, Sangwoong and Bogunovic, Ilija},
  title     = {{wd1}: Weighted policy optimization for reasoning in diffusion language models},
  booktitle = {International Conference on Learning Representations},
  year      = {2026}
}

@inproceedings{gong2026diffucoder,
  author    = {Gong, Shansan and Zhang, Ruixiang and Zheng, Huangjie and Gu, Jiatao and Jaitly, Navdeep and Kong, Lingpeng and Zhang, Yizhe},
  title     = {{DiffuCoder}: Understanding and improving masked diffusion models for code generation},
  booktitle = {International Conference on Learning Representations},
  year      = {2026}
}

@inproceedings{zhu2026llada15,
  author    = {Zhu, Fengqi and Wang, Rongzhen and Nie, Shen and Zhang, Xiaolu and Wu, Chunwei and Zhou, Jun and Lin, Yankai and Wen, Ji-Rong and Li, Chongxuan},
  title     = {{LLaDA} 1.5: Variance-reduced preference optimization for large language diffusion models},
  booktitle = {Proceedings of the 64th Annual Meeting of the Association for Computational Linguistics (Volume 1: Long Papers)},
  pages     = {11425--11460},
  year      = {2026}
}

@inproceedings{zhu2026dmpo,
  author    = {Zhu, Yuchen and Guo, Wei and Choi, Jaemoo and Molodyk, Petr and Yuan, Bo and Tao, Molei and Chen, Yongxin},
  title     = {Enhancing reasoning for diffusion {LLMs} via distribution matching policy optimization},
  booktitle = {Proceedings of the 43rd International Conference on Machine Learning},
  volume    = {306},
  pages     = {167021--167046},
  year      = {2026}
}

@article{ma2026survey,
  author  = {Ma, Zhiyuan and Wei, Jiabao and Wang, Tianyu and Wang, Hanqing and Pan, Jiadong and others},
  title   = {Reinforcement learning-driven diffusion models: Language, vision, and beyond},
  journal = {arXiv preprint arXiv:2610.21539},
  year    = {2026}
}

@inproceedings{bergmeister2026ram,
  author    = {Bergmeister, Andreas and Jegelka, Stefanie and N{\"u}sken, Nikolas and Domingo-Enrich, Carles and Pidstrigach, Jakiw},
  title     = {Reinforce adjoint matching: Scaling {RL} post-training of diffusion and flow-matching models},
  booktitle = {Advances in Neural Information Processing Systems},
  year      = {2026}
}

@article{chavan2026lafa,
  author  = {Chavan, Arnav and Lee, Chanhyuk and Bamba, Udbhav and Yoo, Jaehoon and Hong, Seunghoon and Raghunathan, Aditi and Kim, Jinwoo},
  title   = {Large flow language models},
  journal = {arXiv preprint arXiv:2610.28559},
  year    = {2026}
}

@inproceedings{rectorbrooks2025ddpp,
  author    = {Rector-Brooks, Jarrid and Hasan, Mohsin and Peng, Zhangzhi and Quinn, Zachary and Liu, Chenghao and Mittal, Sarthak and Dziri, Nouha and Bronstein, Michael and Bengio, Yoshua and Chatterjee, Pranam and Tong, Alexander and Bose, Avishek Joey},
  title     = {Steering masked discrete diffusion models via discrete denoising posterior prediction},
  booktitle = {International Conference on Learning Representations},
  year      = {2025}
}

@inproceedings{zekri2025sepo,
  author    = {Zekri, Oussama and Boull{\'e}, Nicolas},
  title     = {Fine-tuning discrete diffusion models with policy gradient methods},
  booktitle = {Advances in Neural Information Processing Systems},
  volume    = {38},
  pages     = {169695--169733},
  year      = {2025}
}

@article{cheng2026cedr,
  author  = {Cheng, Xiang},
  title   = {Reasoning with continuous latent diffusion},
  journal = {arXiv preprint arXiv:2609.35694},
  year    = {2026}
}

@article{han2026cfrl,
  author  = {Han, Xu and Hu, Jiajing and Liu, Li-Ping},
  title   = {Backpropagating verifier rewards through continuous flow language models},
  journal = {arXiv preprint arXiv:2610.19080},
  year    = {2026}
}

@article{abdessaied2026flung,
  author  = {Abdessaied, Adnen and Addanki, Ravichandra and Sauer, Axel and Podell, Dustin and Rombach, Robin},
  title   = {Towards training your language flow model from scratch},
  journal = {arXiv preprint arXiv:2612.06003},
  year    = {2026}
}

@inproceedings{zheng2026diffusionnft,
  author    = {Zheng, Kaiwen and Chen, Huayu and Ye, Haotian and Wang, Haoxiang and Zhang, Qinsheng and Jiang, Kai and Su, Hang and Ermon, Stefano and Zhu, Jun and Liu, Ming-Yu},
  title     = {{DiffusionNFT}: Online diffusion reinforcement with forward process},
  booktitle = {International Conference on Learning Representations},
  year      = {2026}
}

@inproceedings{fan2025orwcfm,
  author    = {Fan, Jiajun and Shen, Shuaike and Cheng, Chaoran and Chen, Yuxin and Liang, Chumeng and Liu, Ge},
  title     = {Online reward-weighted fine-tuning of flow matching with {Wasserstein} regularization},
  booktitle = {International Conference on Learning Representations},
  year      = {2025}
}

@inproceedings{xue2026awm,
  author    = {Xue, Shuchen and Ge, Chongjian and Zhang, Shilong and Li, Yichen and Ma, Zhi-Ming},
  title     = {Advantage weighted matching: Aligning {RL} with pretraining in diffusion models},
  booktitle = {Proceedings of the 43rd International Conference on Machine Learning},
  volume    = {306},
  pages     = {143146--143169},
  year      = {2026}
}

@inproceedings{clark2024draft,
  author    = {Clark, Kevin and Vicol, Paul and Swersky, Kevin and Fleet, David J.},
  title     = {Directly fine-tuning diffusion models on differentiable rewards},
  booktitle = {International Conference on Learning Representations},
  year      = {2024}
}

@inproceedings{black2024ddpo,
  author    = {Black, Kevin and Janner, Michael and Du, Yilun and Kostrikov, Ilya and Levine, Sergey},
  title     = {Training diffusion models with reinforcement learning},
  booktitle = {International Conference on Learning Representations},
  year      = {2024}
}

@inproceedings{liu2025flowgrpo,
  author    = {Liu, Jie and Liu, Gongye and Liang, Jiajun and Li, Yangguang and Liu, Jiaheng and Wang, Xintao and Wan, Pengfei and Zhang, Di and Ouyang, Wanli},
  title     = {{Flow-GRPO}: Training flow matching models via online {RL}},
  booktitle = {Advances in Neural Information Processing Systems},
  volume    = {38},
  pages     = {45650--45685},
  year      = {2025}
}

@book{karatzas1991brownian,
  author    = {Karatzas, Ioannis and Shreve, Steven E.},
  title     = {Brownian Motion and Stochastic Calculus},
  edition   = {2nd},
  publisher = {Springer},
  year      = {1991}
}

@article{montanari2023sampling,
  author  = {Montanari, Andrea},
  title   = {Sampling, diffusions, and stochastic localization},
  journal = {arXiv preprint arXiv:2305.10690},
  year    = {2023}
}

@inproceedings{song2021ddim,
  author    = {Song, Jiaming and Meng, Chenlin and Ermon, Stefano},
  title     = {Denoising diffusion implicit models},
  booktitle = {International Conference on Learning Representations},
  year      = {2021}
}

@inproceedings{chen2023analog,
  author    = {Chen, Ting and Zhang, Ruixiang and Hinton, Geoffrey},
  title     = {Analog bits: Generating discrete data using diffusion models with self-conditioning},
  booktitle = {International Conference on Learning Representations},
  year      = {2023}
}

@article{ho2022cfg,
  author  = {Ho, Jonathan and Salimans, Tim},
  title   = {Classifier-free diffusion guidance},
  journal = {arXiv preprint arXiv:2207.12598},
  year    = {2022}
}

@article{shao2024deepseekmath,
  author  = {Shao, Zhihong and Wang, Peiyi and Zhu, Qihao and Xu, Runxin and Song, Junxiao and Bi, Xiao and Zhang, Haowei and Zhang, Mingchuan and Li, Y. K. and Wu, Y. and Guo, Daya},
  title   = {{DeepSeekMath}: Pushing the limits of mathematical reasoning in open language models},
  journal = {arXiv preprint arXiv:2402.03300},
  year    = {2024}
}

@inproceedings{hu2022lora,
  author    = {Hu, Edward J. and Shen, Yelong and Wallis, Phillip and Allen-Zhu, Zeyuan and Li, Yuanzhi and Wang, Shean and Wang, Lu and Chen, Weizhu},
  title     = {{LoRA}: Low-rank adaptation of large language models},
  booktitle = {International Conference on Learning Representations},
  year      = {2022}
}

@inproceedings{loshchilov2019adamw,
  author    = {Loshchilov, Ilya and Hutter, Frank},
  title     = {Decoupled weight decay regularization},
  booktitle = {International Conference on Learning Representations},
  year      = {2019}
}

@article{cobbe2021gsm8k,
  author  = {Cobbe, Karl and Kosaraju, Vineet and Bavarian, Mohammad and Chen, Mark and Jun, Heewoo and Kaiser, Lukasz and Plappert, Matthias and Tworek, Jerry and Hilton, Jacob and Nakano, Reiichiro and Hesse, Christopher and Schulman, John},
  title   = {Training verifiers to solve math word problems},
  journal = {arXiv preprint arXiv:2110.14168},
  year    = {2021}
}

@inproceedings{xu2025kodcode,
  author    = {Xu, Zhangchen and Liu, Yang and Yin, Yueqin and Zhou, Mingyuan and Poovendran, Radha},
  title     = {{KodCode}: A diverse, challenging, and verifiable synthetic dataset for coding},
  booktitle = {Findings of the Association for Computational Linguistics: ACL 2025},
  pages     = {6980--7008},
  year      = {2025}
}

@article{chen2021humaneval,
  author  = {Chen, Mark and Tworek, Jerry and Jun, Heewoo and Yuan, Qiming and {de Oliveira Pinto}, Henrique Ponde and Kaplan, Jared and Edwards, Harri and Burda, Yuri and Joseph, Nicholas and Brockman, Greg and others},
  title   = {Evaluating large language models trained on code},
  journal = {arXiv preprint arXiv:2107.03374},
  year    = {2021}
}

@inproceedings{liu2023evalplus,
  author    = {Liu, Jiawei and Xia, Chunqiu Steven and Wang, Yuyao and Zhang, Lingming},
  title     = {Is your code generated by {ChatGPT} really correct? {R}igorous evaluation of large language models for code generation},
  booktitle = {Advances in Neural Information Processing Systems},
  volume    = {36},
  pages     = {21558--21572},
  year      = {2023}
}

@article{austin2021mbpp,
  author  = {Austin, Jacob and Odena, Augustus and Nye, Maxwell and Bosma, Maarten and Michalewski, Henryk and Dohan, David and Jiang, Ellen and Cai, Carrie and Terry, Michael and Le, Quoc and Sutton, Charles},
  title   = {Program synthesis with large language models},
  journal = {arXiv preprint arXiv:2108.07732},
  year    = {2021}
}

@inproceedings{wu2026dsl,
  author    = {Wu, Yunshu and Cheng, Jiayi and Yu, Longxuan and Thakuria, Partha and Brekelmans, Rob and Papalexakis, Evangelos E. and Ver Steeg, Greg},
  title     = {Unlocking continuous diffusion language models via discrete stochastic localization},
  booktitle = {Advances in Neural Information Processing Systems},
  year      = {2026}
}

@inproceedings{peters2007rwr,
  author    = {Peters, Jan and Schaal, Stefan},
  title     = {Reinforcement learning by reward-weighted regression for operational space control},
  booktitle = {Proceedings of the 24th International Conference on Machine Learning},
  pages     = {745--750},
  year      = {2007}
}

@article{verdu2010mismatched,
  author  = {Verd{\'u}, Sergio},
  title   = {Mismatched estimation and relative entropy},
  journal = {IEEE Transactions on Information Theory},
  volume  = {56},
  number  = {8},
  pages   = {3712--3720},
  year    = {2010}
}

@article{venkat2012pointwise,
  author  = {Venkat, Kartik and Weissman, Tsachy},
  title   = {Pointwise relations between information and estimation in {Gaussian} noise},
  journal = {IEEE Transactions on Information Theory},
  volume  = {58},
  number  = {10},
  pages   = {6264--6281},
  year    = {2012}
}

@article{choi2026rvm,
  author  = {Choi, Jaemoo and Guo, Wei and Zhu, Yuchen and Vahdat, Arash and Tao, Molei and Berner, Julius and Chen, Yongxin},
  title   = {Scaling reinforcement learning for diffusion models via velocity matching},
  journal = {arXiv preprint arXiv:2608.23664},
  year    = {2026}
}

@inproceedings{so2026dam,
  author    = {So, Oswin and Karrer, Brian and Fan, Chuchu and Chen, Ricky T. Q. and Liu, Guan-Horng},
  title     = {Discrete adjoint matching},
  booktitle = {International Conference on Learning Representations},
  year      = {2026}
}

@inproceedings{wang2026spg,
  author    = {Wang, Chenyu and Rashidinejad, Paria and Su, DiJia and Jiang, Song and Wang, Sid and Zhao, Siyan and Zhou, Cai and Shen, Shannon Zejiang and Chen, Feiyu and Jaakkola, Tommi and Tian, Yuandong and Liu, Bo},
  title     = {{SPG}: Sandwiched policy gradient for masked diffusion language models},
  booktitle = {International Conference on Learning Representations},
  year      = {2026}
}
}

\newpage
\appendix
\crefalias{section}{appendix}
\crefalias{subsection}{subappendix}

\section{Sigma-3B Training, Evaluation, and Per-Seed Results}
\label{app:sigma_setup}

\subsection{Training Protocol}
\label{app:sigma_train}

We run three training seeds (18, 19, and 20) per objective and task. We freeze all released Sigma-3B weights (including the 16-dimensional embeddings of 131,072 tokens) and train rank-128 LoRA adapters ($\alpha = 64$, 198M trainable parameters) on attention and MLP layers. Unless noted below, all runs use 200 rounds (64 prompts, 8 slots per prompt, two fresh block corruptions per update), AdamW, a base-model anchor ($\lambda_{\mathrm{anc}} = 10^{-4}$), and the same round-200 evaluation protocol (32 guided steps per block, score temperature $0.3$, four sampling seeds). We compute means, sample standard deviations, and score differences from per-seed scores recorded to at least two decimal places.

\paragraph{Tasks and generation limits.}
GSM8K uses 6,473 training and 1,000 development questions with eight-shot prompts and a 256-token generation cap. For KodCode, we use the first shard of \texttt{KodCode-V1-SFT-R1} (commit \texttt{26c8a11}), keeping single-function problems with valid unit tests, removing 320 with HumanEval function-name collisions, and holding out 500 by problem-ID hash, leaving 19,449 training problems. By KodCode's own contamination criterion (cosine similarity above $0.95$ to any HumanEval, MBPP, BigCodeBench, or LiveCodeBench question; \citealp{xu2025kodcode}), none of the 19,449 training problems is contaminated. KodCode, HumanEval/HumanEval+, and MBPP/MBPP+ all use a 512-token cap (with a five-second timeout on KodCode).

\paragraph{Sampler and self-conditioning.}
Rollouts use 32-step guided DDIM. During rollouts and evaluation, embedding-space classifier-free guidance \citep{ho2022cfg} combines the conditional mean embedding $f_c$ and an unconditional pass $f_u$ (using the same LoRA adapters while attending only within the noisy block, dropping the prompt and clean prefix), and score sharpening with temperature $\tau_s \in (0, 1]$ \citep{dieleman2022cdcd,yang2026sigma} rescales the score by $1/\tau_s$ (dividing the predicted noise from $\hat{f}$ by $\tau_s$) while leaving the step's logits untouched:
\begin{equation*}
  \hat{f} = f_u + 3(f_c - f_u),
  \qquad
  \hat{f}_{\tau_s} = \frac{Z_t}{\alpha_t} + \frac{\hat{f} - Z_t / \alpha_t}{\tau_s}.
\end{equation*}
We use $\tau_s = 0.5$ for rollouts and $\tau_s = 0.3$ for the default 32-step evaluation (\Cref{app:sigma_steps}).

Self-conditioning \citep{chen2023analog} supplies a clean-embedding estimate as an additional denoiser input. During sampling, each conditional step receives the previous step's raw conditional mean $f_c$ (before guidance and score temperature) while the unconditional branch receives zero. During forward-process training, we evaluate only the conditional pass and supply a detached estimate from the collector $\thold$ with probability $0.5$ (zero otherwise).

\paragraph{Group weighting and forward noise.}
We compute $w$ and $r$ by \eqref{eq:adv} with $w_{\max} = 5$, taking $\sigma_R$ to be the standard deviation across all 512 rewards in the round. For a GSM8K group with $k$ correct responses ($0 < k < 8$) and no clipping, the weighted denoising gradients $U_j$ sum to
\begin{equation*}
  \sum_{j=1}^8 w_j U_j = \frac{k(8 - k)}{8\sigma_R}\big(\bar{U}_{\mathrm{pass}} - \bar{U}_{\mathrm{fail}}\big),
\end{equation*}
where the bars denote averages over correct and incorrect responses in the group. At fixed $\sigma_R$, the coefficient is $16/7$ times as large for four correct responses as for one. For each block independently, we sample $\log s \sim \mathrm{Unif}[-4.855, 5.415]$ over Sigma-3B's pretrained log-SNR range. For each of the two corruption draws, each response's token-averaged loss is divided by its own detached denominator. These normalized losses are averaged over the two draws and retained responses, plus the base-model anchor $\frac{\lambda_{\mathrm{anc}}}{16}\|f_\theta - f_{\mathrm{base}}\|^2$ ($\lambda_{\mathrm{anc}} = 10^{-4}$). For NFT, we use $\beta = 1$ and scale the loss by $w_{\max} = 5$ so that its gradient at $\theta = \thold$ matches weighted denoising under the same normalizer, since $5\beta(2r - 1) = w$ at $\beta = 1$. Rounds without a mixed group take no step (11 of the 2,400 GSM8K rounds across the four objectives in \Cref{alg:rwd}, none on KodCode).

\paragraph{Optimizer and moving averages.}
AdamW uses learning rate $10^{-5}$, $(\beta_1, \beta_2) = (0.9, 0.999)$, weight decay $10^{-4}$, and gradient clipping at $1$. Both NFT branches share one forward and backward pass through the trainable model per corrupted block. After round $k$, the collector updates by
\begin{equation*}
  \thold \leftarrow \mu_k \thold + (1 - \mu_k)\theta,
  \qquad
  \mu_k = \min(0.001 k, 0.5),
\end{equation*}
while evaluation uses a separate adapter EMA with decay $0.9$. Since $\mu_k \le 0.2$ for $k \le 200$,
\begin{equation*}
  \|\theta_k - \theta_{\mathrm{old}, k}\| \le \frac{1}{4}\max_{1 \le j \le k}\|\theta_j - \theta_{j-1}\|
\end{equation*}
after every update. On a single RTX PRO 6000 GPU (96\,GB), each round takes roughly 200\,s for sampling plus 25\,s on GSM8K or 40--50\,s on KodCode for the update (about 12.5 hours on GSM8K and 13--14 hours on KodCode for 200 rounds, excluding evaluation).

\paragraph{SFT and uncentered controls.}
We train each control separately with cross-entropy and squared error, using the same detached normalizers as in weighted denoising. Both controls scale the data loss by $w_{\max} = 5$. SFT assigns unit weight to each reference solution before scaling and uses no rollouts. We format GSM8K solutions to end with ``The answer is $N$.'' and use the 19,445 of 19,449 KodCode training problems whose canonical function body passes all unit tests. To test positive-only weights, the uncentered control assigns weight $r$ ($r \in [0, 1]$ from \eqref{eq:adv}) to responses in mixed-reward groups, giving a total coefficient $w_{\max} r = (w + w_{\max})/2$ on the normalized loss at $z_\theta$ (\Cref{sec:sigma_baselines}).

\paragraph{Distance, divisor, and SNR-weighting ablations.}
The first four ablations (\Cref{tab:mse_ablation}, per-seed scores in \Cref{tab:app_code_seeds}) follow online Weighted MSE under the shared setup above:
\begin{itemize}[leftmargin=1.5em,itemsep=2pt,topsep=3pt]
  \item \emph{Simplex MSE} computes squared error on the token simplex against one-hot targets ($z_i = \pi_i$, $t_i = \mathbf{1}_{v_i}$), computes the detached $L_1$ divisor on these vectors, and keeps the mean embedding under $E$ for sampling, self-conditioning, and the anchor (three seeds on both tasks).
  \item \emph{Self-normalized MSE} keeps $E$ and replaces the $L_1$ divisor by the response's detached mean squared error (three seeds on both tasks).
  \item \emph{Weighted MSE $\times s$} and \emph{Path-matched MSE} run on both tasks (three seeds). For a token in block $k$, both weight the per-coordinate squared error $\|f_\theta - e_v\|^2 / d$ ($d = 16$) by its block SNR $s_k$ in the numerator. The detached divisor is the token average over the response of $s_k\|f_\theta - e_v\|_1 / d$ for \emph{Weighted MSE $\times s$} and of $s_k\|f_\theta - e_v\|^2 / d$ for \emph{Path-matched MSE}.
\end{itemize}

Six further KodCode ablations run with three seeds each (\Cref{tab:app_conf_seeds}, with \emph{Confidence-normalized MSE} also summarized in \Cref{tab:mse_ablation}). Four apply per-token detached rescaling:
\begin{itemize}[leftmargin=1.5em,itemsep=2pt,topsep=3pt]
  \item \emph{Confidence-normalized MSE} divides each token's squared error by $\operatorname{sg}(\max(1 - \pi_{\max}, 10^{-3}))$ while keeping $E$ and Weighted MSE's $L_1$ divisor, beating Weighted MSE at every seed on HumanEval, HumanEval+, and MBPP (65.64\% transfer average).
  \item \emph{Confidence-discounted CE} multiplies each token's cross-entropy by $\operatorname{sg}(1 - \pi_{\max})$ under Weighted CE's divisor (65.38\%).
  \item \emph{Confidence- and distance-discounted CE} multiplies each token's cross-entropy by $\operatorname{sg}\!\big((1 - \pi_{\max})\|e_u - e_v\|\big)$, where $u$ is the most probable token other than $v$, under Weighted CE's divisor (65.24\%).
  \item \emph{Gradient-matched CE} multiplies each token's cross-entropy by the detached factor of \Cref{prop:grad_softmax}, $\operatorname{sg}\!\big(\pi(v)(1 - \pi(v))\|e_v - \bar{e}_{-v}\|^2\big)$, and replaces Weighted CE's divisor with Weighted MSE's detached $L_1$ divisor (62.74\%).
\end{itemize}

The other two ablations set $D = 1$. Without its divisor, Weighted CE finishes only 65.5\% of its MBPP completions within the token limit (99.9\% with it), and the mean cross-entropy of its training responses rises from 1.31 over rounds 1--20 to 2.90 over rounds 181--200 (1.18 with it). With $D = 1$, Weighted MSE finishes 99.7\% of MBPP completions.

\subsection{Training Statistics}
\label{app:sigma_stats}

\begin{figure}[htbp]
  \centering
  \includegraphics[width=0.80\textwidth]{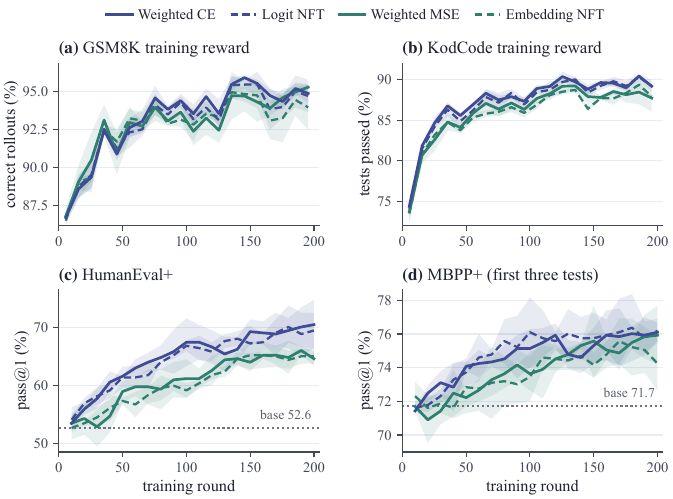}
  \caption{\textbf{Training rewards and additional evaluations.} Panels (a) and (b) average training rewards over 10-round windows on GSM8K and KodCode, respectively. Panels (c) and (d) show pass@1 every 10 rounds on HumanEval+ and on the first three assertions per MBPP+ problem. Curves and bands show means and one standard deviation across three training seeds. Dashed lines indicate NFT.}
  \label{fig:more_curves}
\end{figure}

Over 200 rounds, the mean training reward rises from about 87\% to 94--95\% on GSM8K and from about 74\% to 88--89\% on KodCode (\Cref{fig:more_curves}a,\,b). Between rounds 1--10 and 51--200, as more prompt groups are solved completely, the share of retained mixed-reward groups falls by at least half on GSM8K and by about 40\% on KodCode, with similar retention rates across all four objectives in \Cref{alg:rwd} (\Cref{tab:app_train_stats}).

\begin{table}[htbp]
\caption{\textbf{Retained mixed-reward groups during training (\%).} Share of the 64 prompt groups per round with at least two distinct rewards, averaged over the indicated rounds and three training seeds.}
\label{tab:app_train_stats}
\centering
\footnotesize
\setlength{\tabcolsep}{7pt}
\begin{tabular}{@{}llcc@{}}
\toprule
 & & \multicolumn{2}{c}{Groups kept (\%)} \\
\cmidrule(l){3-4}
Task & Objective & Rounds 1--10 & Rounds 51--200 \\
\midrule
GSM8K & Weighted CE   & 17.9 & 6.9 \\
      & Weighted MSE  & 17.6 & 8.4 \\
      & Logit NFT     & 17.1 & 7.8 \\
      & Embedding NFT & 18.1 & 8.9 \\
\midrule
KodCode & Weighted CE   & 44.4 & 25.1 \\
        & Weighted MSE  & 44.4 & 26.7 \\
        & Logit NFT     & 44.3 & 25.4 \\
        & Embedding NFT & 45.3 & 26.7 \\
\bottomrule
\end{tabular}
\end{table}

\subsection{Evaluation Protocol and Per-Seed Scores}
\label{app:sigma_seeds}

We report last-number accuracy on the 1,319 GSM8K test problems, zero-shot pass@1 on HumanEval and HumanEval+ (164 problems), and three-shot pass@1 on MBPP (500 problems) and MBPP+ (378 problems). Development accuracy on GSM8K (\Cref{fig:curves}a) is evaluated every 25 rounds with one sampling seed (three at round 200). Every 10 rounds on code, we evaluate held-out KodCode, HumanEval, HumanEval+, and the first three assertions per MBPP+ problem with one sampling seed to record learning curves (\Cref{fig:curves,fig:more_curves}). At round 200 we evaluate full MBPP and the full EvalPlus MBPP+ suite (120-second limit per problem). On MBPP+, our base checkpoint scores 71.7\% on the first three assertions per problem and 60.1\% on the full EvalPlus suite (\Cref{tab:app_code_seeds}). For comparison, \citet{yang2026sigma} report 71.3\% on MBPP+. \Cref{tab:app_gsm8k_seeds,tab:app_code_seeds,tab:app_conf_seeds,tab:app_uncentered_seeds} report the per-seed scores. \Cref{tab:app_second_runs} reports three additional KodCode runs for each of four objectives under the same hyperparameters and evaluation protocol. All other tables and figures use the main runs.

\begin{table}[htbp]
\caption{\textbf{Per-seed GSM8K test accuracy (\%) at round 200.} Each training seed averages four sampling seeds, scoring the final number in each response. The base model scores 84.13\% across ten sampling seeds.}
\label{tab:app_gsm8k_seeds}
\centering
\scriptsize
\setlength{\tabcolsep}{5.0pt}
\begin{tabular}[t]{@{}lcc@{}}
\toprule
Token-logit method & Seed & Accuracy \\
\midrule
Base model & -- & 84.13 \\
\midrule
SFT (CE) & 18 & 82.56 \\
         & 19 & 81.97 \\
         & 20 & 82.81 \\
         & mean $\pm$ s.d. & $82.45 \pm 0.43$ \\
\midrule
Weighted CE & 18 & 90.49 \\
            & 19 & 91.79 \\
            & 20 & 91.57 \\
            & mean $\pm$ s.d. & $91.28 \pm 0.70$ \\
\midrule
Logit NFT & 18 & 91.64 \\
          & 19 & 90.69 \\
          & 20 & 91.34 \\
          & mean $\pm$ s.d. & $91.22 \pm 0.49$ \\
\bottomrule
\end{tabular}%
\hspace{1.6em}%
\begin{tabular}[t]{@{}lcc@{}}
\toprule
Squared-error method & Seed & Accuracy \\
\midrule
SFT (MSE) & 18 & 82.54 \\
          & 19 & 81.88 \\
          & 20 & 82.26 \\
          & mean $\pm$ s.d. & $82.23 \pm 0.33$ \\
\midrule
Weighted MSE & 18 & 91.96 \\
             & 19 & 91.02 \\
             & 20 & 91.26 \\
             & mean $\pm$ s.d. & $91.41 \pm 0.49$ \\
\midrule
Embedding NFT & 18 & 90.81 \\
              & 19 & 88.76 \\
              & 20 & 91.38 \\
              & mean $\pm$ s.d. & $90.32 \pm 1.38$ \\
\midrule
Simplex MSE & 18 & 91.13 \\
            & 19 & 91.36 \\
            & 20 & 90.05 \\
            & mean $\pm$ s.d. & $90.85 \pm 0.70$ \\
\midrule
Self-normalized MSE & 18 & 90.96 \\
                    & 19 & 90.94 \\
                    & 20 & 90.71 \\
                    & mean $\pm$ s.d. & $90.87 \pm 0.14$ \\
\midrule
Weighted MSE $\times s$ & 18 & 90.64 \\
                        & 19 & 90.20 \\
                        & 20 & 90.96 \\
                        & mean $\pm$ s.d. & $90.60 \pm 0.38$ \\
\midrule
Path-matched MSE & 18 & 91.00 \\
                        & 19 & 91.13 \\
                        & 20 & 92.25 \\
                        & mean $\pm$ s.d. & $91.46 \pm 0.69$ \\
\bottomrule
\end{tabular}
\end{table}

\begin{table}[htbp]
\caption{\textbf{Per-seed code benchmark scores (\%) at round 200.} KodCode reports mean unit-test pass fraction on 500 held-out problems, and the remaining columns report pass@1. MBPP+ uses the full EvalPlus suite, while MBPP+ (3) uses the first three assertions per problem. A dash in this column denotes an unreported score.}
\label{tab:app_code_seeds}
\centering
\scriptsize
\medmuskip=1.8mu
\renewcommand{\arraystretch}{0.95}
\setlength{\tabcolsep}{2.4pt}
\begin{tabular}{@{}lccccccc@{}}
\toprule
Method & Seed & KodCode & HumanEval & HumanEval+ & MBPP & MBPP+ & MBPP+ (3) \\
\midrule
Base model & -- & 65.38 & 55.73 & 52.62 & 54.42 & 60.11 & 71.72 \\
\midrule
SFT (CE) & 18 & 87.49 & 69.21 & 65.40 & 56.70 & 64.22 & -- \\
         & 19 & 87.29 & 70.12 & 66.77 & 57.05 & 64.02 & -- \\
         & 20 & 88.00 & 70.27 & 65.70 & 57.25 & 64.42 & -- \\
         & mean $\pm$ s.d. & $87.59 \pm 0.37$ & $69.87 \pm 0.57$ & $65.96 \pm 0.72$ & $57.00 \pm 0.28$ & $64.22 \pm 0.20$ & -- \\
\midrule
Weighted CE & 18 & 90.33 & 69.21 & 64.63 & 58.35 & 64.22 & 76.19 \\
            & 19 & 89.70 & 73.32 & 67.38 & 58.55 & 65.48 & 77.05 \\
            & 20 & 91.37 & 76.37 & 73.17 & 58.75 & 64.35 & 76.46 \\
            & mean $\pm$ s.d. & $90.47 \pm 0.84$ & $72.97 \pm 3.59$ & $68.39 \pm 4.36$ & $58.55 \pm 0.20$ & $64.68 \pm 0.69$ & $76.57 \pm 0.44$ \\
\midrule
Logit NFT   & 18 & 89.62 & 72.26 & 67.07 & 59.15 & 64.55 & 76.65 \\
            & 19 & 89.75 & 75.15 & 70.12 & 58.45 & 65.41 & 76.72 \\
            & 20 & 89.61 & 73.63 & 67.53 & 58.20 & 63.96 & 76.06 \\
            & mean $\pm$ s.d. & $89.66 \pm 0.08$ & $73.68 \pm 1.45$ & $68.24 \pm 1.64$ & $58.60 \pm 0.49$ & $64.64 \pm 0.73$ & $76.48 \pm 0.36$ \\
\midrule
SFT (MSE) & 18 & 88.91 & 69.82 & 66.62 & 57.50 & 64.22 & -- \\
          & 19 & 88.22 & 70.88 & 67.53 & 57.05 & 63.49 & -- \\
          & 20 & 88.66 & 69.82 & 66.31 & 56.20 & 64.48 & -- \\
          & mean $\pm$ s.d. & $88.60 \pm 0.35$ & $70.17 \pm 0.61$ & $66.82 \pm 0.63$ & $56.92 \pm 0.66$ & $64.06 \pm 0.51$ & -- \\
\midrule
Weighted MSE & 18 & 88.92 & 69.66 & 65.55 & 56.65 & 63.69 & 76.32 \\
             & 19 & 87.31 & 67.68 & 62.96 & 57.50 & 63.76 & 76.79 \\
             & 20 & 88.81 & 69.82 & 64.79 & 58.10 & 64.02 & 76.92 \\
             & mean $\pm$ s.d. & $88.35 \pm 0.90$ & $69.05 \pm 1.19$ & $64.43 \pm 1.33$ & $57.42 \pm 0.73$ & $63.82 \pm 0.17$ & $76.68 \pm 0.32$ \\
\midrule
Embedding NFT & 18 & 88.01 & 70.27 & 64.94 & 56.65 & 63.23 & 76.06 \\
              & 19 & 88.21 & 69.82 & 64.48 & 58.05 & 63.69 & 75.93 \\
              & 20 & 89.22 & 70.27 & 66.31 & 55.50 & 62.57 & 73.28 \\
              & mean $\pm$ s.d. & $88.48 \pm 0.65$ & $70.12 \pm 0.26$ & $65.24 \pm 0.95$ & $56.73 \pm 1.28$ & $63.16 \pm 0.56$ & $75.09 \pm 1.57$ \\
\midrule
Simplex MSE & 18 & 88.74 & 71.95 & 67.99 & 58.75 & 65.81 & -- \\
            & 19 & 88.91 & 73.78 & 69.05 & 57.70 & 64.95 & -- \\
            & 20 & 89.03 & 73.17 & 68.29 & 58.30 & 64.75 & -- \\
            & mean $\pm$ s.d. & $88.89 \pm 0.14$ & $72.97 \pm 0.93$ & $68.45 \pm 0.55$ & $58.25 \pm 0.53$ & $65.17 \pm 0.56$ & -- \\
\midrule
Self-normalized MSE & 18 & 89.20 & 70.43 & 65.85 & 58.45 & 63.76 & -- \\
                    & 19 & 89.91 & 72.41 & 69.82 & 58.95 & 64.15 & -- \\
                    & 20 & 88.66 & 74.70 & 70.27 & 58.55 & 64.02 & -- \\
                    & mean $\pm$ s.d. & $89.26 \pm 0.62$ & $72.51 \pm 2.14$ & $68.65 \pm 2.43$ & $58.65 \pm 0.26$ & $63.98 \pm 0.20$ & -- \\
\midrule
Weighted MSE $\times s$ & 18 & 88.39 & 67.07 & 62.80 & 56.70 & 63.43 & -- \\
                        & 19 & 87.46 & 71.34 & 64.63 & 56.65 & 64.02 & -- \\
                        & 20 & 89.10 & 71.49 & 66.92 & 58.00 & 62.30 & -- \\
                        & mean $\pm$ s.d. & $88.32 \pm 0.82$ & $69.97 \pm 2.51$ & $64.78 \pm 2.06$ & $57.12 \pm 0.77$ & $63.25 \pm 0.87$ & -- \\
\midrule
Path-matched MSE & 18 & 87.85 & 70.88 & 67.07 & 57.65 & 63.82 & -- \\
                        & 19 & 89.02 & 71.95 & 67.53 & 59.35 & 64.02 & -- \\
                        & 20 & 90.09 & 73.78 & 69.51 & 59.00 & 63.69 & -- \\
                        & mean $\pm$ s.d. & $88.99 \pm 1.12$ & $72.20 \pm 1.47$ & $68.04 \pm 1.30$ & $58.67 \pm 0.90$ & $63.84 \pm 0.17$ & -- \\
\bottomrule
\end{tabular}
\end{table}

\begin{figure}[tbp]
  \centering
  \includegraphics[width=\textwidth]{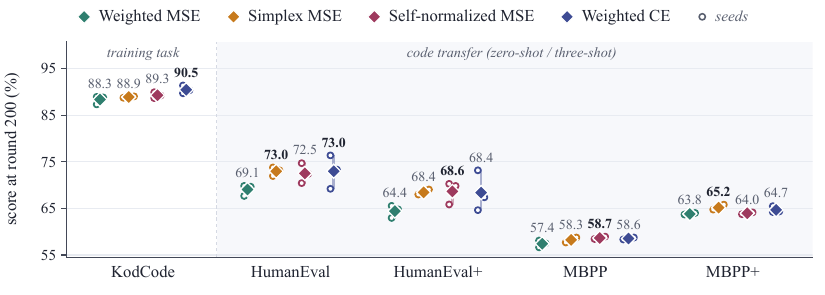}
  \caption{\textbf{Per-seed round-200 code scores across distance and divisor interventions.} Diamonds show means across three training seeds, circles mark individual seeds, and vertical stems span the seed range (matching \Cref{tab:mse_ablation,tab:app_code_seeds}). Both Simplex MSE and Self-normalized MSE largely close the transfer gap from Weighted MSE to Weighted CE.}
  \label{fig:distance_bars}
\end{figure}

\begin{table}[htbp]
\caption{\textbf{Per-seed code scores (\%) of six further ablations at round 200.} Columns and evaluation follow \Cref{tab:app_code_seeds}. Transfer averages the four pass@1 columns.}
\label{tab:app_conf_seeds}
\centering
\scriptsize
\medmuskip=1.2mu
\setlength{\tabcolsep}{1.5pt}
\begin{tabular}{@{}lccccccc@{}}
\toprule
Method & Seed & KodCode & HumanEval & HumanEval+ & MBPP & MBPP+ & Transfer \\
\midrule
Confidence-normalized MSE & 18 & 89.72 & 74.24 & 69.51 & 58.80 & 64.09 & 66.66 \\
                          & 19 & 89.56 & 72.71 & 66.62 & 59.20 & 64.29 & 65.70 \\
                          & 20 & 88.97 & 71.04 & 65.85 & 58.55 & 62.83 & 64.57 \\
                          & mean $\pm$ s.d. & $89.42 \pm 0.39$ & $72.66 \pm 1.60$ & $67.33 \pm 1.93$ & $58.85 \pm 0.33$ & $63.73 \pm 0.79$ & $65.64 \pm 1.05$ \\
\midrule
Confidence-discounted CE & 18 & 90.28 & 72.71 & 68.75 & 56.95 & 63.49 & 65.48 \\
                         & 19 & 88.31 & 73.93 & 68.45 & 58.90 & 64.15 & 66.36 \\
                         & 20 & 89.66 & 71.49 & 66.01 & 56.80 & 62.90 & 64.30 \\
                         & mean $\pm$ s.d. & $89.42 \pm 1.01$ & $72.71 \pm 1.22$ & $67.73 \pm 1.50$ & $57.55 \pm 1.17$ & $63.51 \pm 0.63$ & $65.38 \pm 1.03$ \\
\midrule
Confidence- and          & 18 & 89.94 & 71.65 & 66.16 & 56.00 & 62.76 & 64.14 \\
distance-discounted CE   & 19 & 89.48 & 73.17 & 68.75 & 58.35 & 63.89 & 66.04 \\
                         & 20 & 90.25 & 72.71 & 68.14 & 55.50 & 65.81 & 65.54 \\
                         & mean $\pm$ s.d. & $89.89 \pm 0.38$ & $72.51 \pm 0.78$ & $67.68 \pm 1.35$ & $56.62 \pm 1.52$ & $64.15 \pm 1.54$ & $65.24 \pm 0.98$ \\
\midrule
Gradient-matched CE      & 18 & 86.88 & 68.60 & 63.87 & 55.90 & 59.72 & 62.02 \\
                         & 19 & 87.47 & 67.84 & 64.18 & 56.35 & 62.76 & 62.78 \\
                         & 20 & 87.85 & 70.58 & 64.48 & 56.25 & 62.37 & 63.42 \\
                         & mean $\pm$ s.d. & $87.40 \pm 0.49$ & $69.00 \pm 1.42$ & $64.18 \pm 0.30$ & $56.17 \pm 0.24$ & $61.62 \pm 1.65$ & $62.74 \pm 0.70$ \\
\midrule
Weighted MSE, $D = 1$ & 18 & 88.19 & 71.34 & 66.62 & 56.50 & 63.82 & 64.57 \\
                      & 19 & 88.32 & 69.51 & 63.41 & 54.85 & 62.63 & 62.60 \\
                      & 20 & 88.03 & 73.63 & 68.14 & 55.60 & 63.36 & 65.18 \\
                      & mean $\pm$ s.d. & $88.18 \pm 0.15$ & $71.49 \pm 2.06$ & $66.06 \pm 2.41$ & $55.65 \pm 0.83$ & $63.27 \pm 0.60$ & $64.12 \pm 1.35$ \\
\midrule
Weighted CE, $D = 1$ & 18 & 72.07 & 47.26 & 44.51 & 31.85 & 40.15 & 40.94 \\
                     & 19 & 83.34 & 69.05 & 65.70 & 14.75 & 19.31 & 42.20 \\
                     & 20 & 85.11 & 69.51 & 65.55 & 41.15 & 51.12 & 56.83 \\
                     & mean $\pm$ s.d. & $80.17 \pm 7.07$ & $61.94 \pm 12.72$ & $58.59 \pm 12.19$ & $29.25 \pm 13.39$ & $36.86 \pm 16.16$ & $46.66 \pm 8.83$ \\
\bottomrule
\end{tabular}
\end{table}

\begin{table}[htbp]
\caption{\textbf{Additional KodCode runs (\%).} For each objective we report the mean and standard deviation over three additional runs under the protocol of \Cref{tab:app_code_seeds}. Transfer averages HumanEval, HumanEval+, MBPP, and MBPP+. The last column shows the same average for the main runs.}
\label{tab:app_second_runs}
\centering
\scriptsize
\medmuskip=1.8mu
\setlength{\tabcolsep}{3.6pt}
\begin{tabular}{@{}lccccccc@{}}
\toprule
Objective & KodCode & HumanEval & HumanEval+ & MBPP & MBPP+ & Transfer & Transfer (main) \\
\midrule
Weighted MSE        & $89.0 \pm 0.7$ & $69.5 \pm 2.0$ & $64.1 \pm 2.3$ & $56.5 \pm 1.0$ & $63.2 \pm 0.7$ & $63.3 \pm 0.8$ & $63.7 \pm 0.6$ \\
Self-normalized MSE & $88.3 \pm 0.9$ & $71.9 \pm 0.9$ & $67.2 \pm 1.2$ & $58.3 \pm 0.8$ & $64.1 \pm 0.6$ & $65.4 \pm 0.7$ & $65.9 \pm 1.2$ \\
Path-matched MSE    & $89.4 \pm 0.3$ & $73.6 \pm 1.1$ & $69.0 \pm 1.5$ & $58.8 \pm 1.1$ & $64.7 \pm 0.3$ & $66.5 \pm 0.6$ & $65.7 \pm 0.8$ \\
\midrule
Weighted CE         & $89.9 \pm 0.5$ & $74.4 \pm 1.6$ & $70.0 \pm 1.1$ & $58.9 \pm 0.7$ & $64.5 \pm 0.2$ & $66.9 \pm 0.8$ & $66.1 \pm 2.0$ \\
\bottomrule
\end{tabular}
\end{table}

\begin{table}[htbp]
\caption{\textbf{Per-seed scores (\%) for uncentered weights at round 200.} The control uses $w_{\max} r = (w + w_{\max})/2$. GSM8K reports last-number accuracy, KodCode reports the mean fraction of tests passed on 500 held-out problems, and transfer columns report pass@1 (full EvalPlus suite on MBPP+). Centered means from \Cref{tab:app_gsm8k_seeds,tab:app_code_seeds} are shown for reference.}
\label{tab:app_uncentered_seeds}
\centering
\scriptsize
\medmuskip=1.8mu
\setlength{\tabcolsep}{2.5pt}
\begin{tabular}{@{}lccccccc@{}}
\toprule
Method & Seed & GSM8K & KodCode & HumanEval & HumanEval+ & MBPP & MBPP+ \\
\midrule
Base model & -- & 84.13 & 65.38 & 55.73 & 52.62 & 54.42 & 60.11 \\
\midrule
Uncentered (CE) & 18 & 25.45 & 77.96 & 57.62 & 53.81 & 52.20 & 60.98 \\
                & 19 & 29.08 & 79.72 & 57.01 & 53.51 & 53.00 & 60.65 \\
                & 20 & 10.20 & 38.28 & 28.66 & 25.30 & 49.15 & 60.19 \\
                & mean $\pm$ s.d. & $21.58 \pm 10.02$ & $65.32 \pm 23.43$ & $47.76 \pm 16.55$ & $44.21 \pm 16.37$ & $51.45 \pm 2.03$ & $60.61 \pm 0.40$ \\
Weighted CE     & mean $\pm$ s.d. & $91.28 \pm 0.70$  & $90.47 \pm 0.84$  & $72.97 \pm 3.59$  & $68.39 \pm 4.36$  & $58.55 \pm 0.20$ & $64.68 \pm 0.69$ \\
\midrule
Uncentered (MSE) & 18 & 66.39 & 84.07 & 62.50 & 58.99 & 56.05 & 62.96 \\
                 & 19 &  2.46 & 83.73 & 67.53 & 62.96 & 55.30 & 63.96 \\
                 & 20 & 56.08 & 84.87 & 65.09 & 62.20 & 57.20 & 62.50 \\
                 & mean $\pm$ s.d. & $41.64 \pm 34.32$ & $84.22 \pm 0.59$ & $65.04 \pm 2.52$ & $61.38 \pm 2.11$ & $56.18 \pm 0.96$ & $63.14 \pm 0.75$ \\
Weighted MSE     & mean $\pm$ s.d. & $91.41 \pm 0.49$  & $88.35 \pm 0.90$ & $69.05 \pm 1.19$ & $64.43 \pm 1.33$ & $57.42 \pm 0.73$ & $63.82 \pm 0.17$ \\
\bottomrule
\end{tabular}
\end{table}

\FloatBarrier
\subsection{Pointwise and Adapter Gradient Probes}
\label{app:sigma_probe}

\paragraph{Pointwise protocol.}
We probe five checkpoints on KodCode: the base model and the round-10 and round-100 adapters from the first Weighted CE and Weighted MSE runs. For each model, we sample one rollout batch under the protocol of \Cref{app:sigma_train}, retain mixed-reward groups, and corrupt every response at each of eight fixed log-SNR levels ($-4, -2, 0, 1, 2, 3, 4,$ and $5.415$), using the same level for all blocks and no self-conditioning. At each response position and fixed noise level, we evaluate $\nabla_\ell L_{\mathrm{tok}} = \pi - \mathbf{1}_v$, $\nabla_\ell L_{\mathrm{emb}} = F E (f - e_v)$ from \eqref{eq:losses}, and the induced mean shifts $-E^\top F \nabla_\ell L$. These unnormalized pointwise quantities do not depend on a training noise-level schedule or scalar noise weight.

\begin{figure}[htbp]
  \centering
  \includegraphics[width=\textwidth]{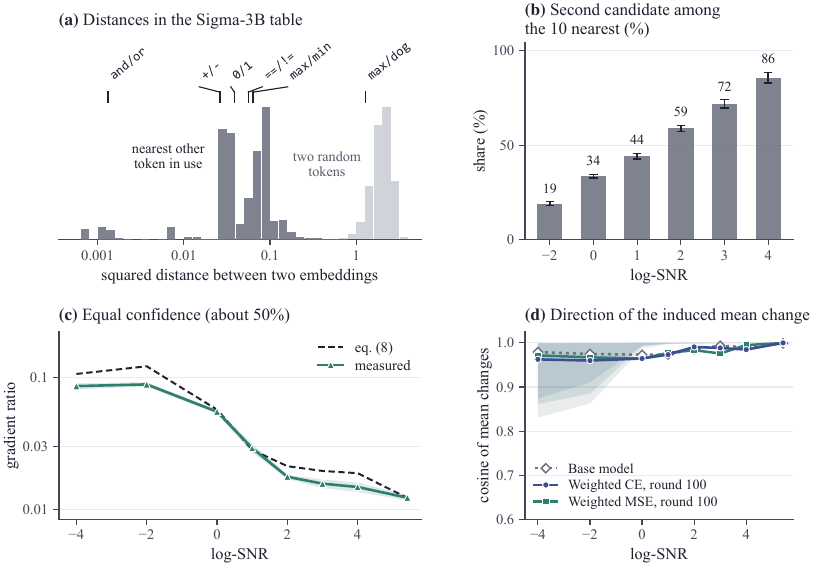}
  \caption{\textbf{Nearby tokens, equal-confidence scaling, and mean-shift alignment on Sigma-3B.} (a)~Squared distance from each token in 640 KodCode responses to the nearest other token in use, and between two random tokens (each histogram scaled to its maximum). Ticks mark example pairs (tokens with a leading space, except \texttt{0}/\texttt{1}). (b)~How often the second candidate is one of the 10 nearest neighbors of the first (base model, undecided positions). By chance this occurs in 0.008\% of cases. (c)~Gradient ratio $\|\nabla_\ell L_{\mathrm{emb}}\| / \|\nabla_\ell L_{\mathrm{tok}}\|$ where the leading token has 45--55\% probability (medians, base model). Error bars in (b) and (c) are bootstrap standard errors. (d)~Size-weighted cosine between the mean-embedding shifts induced by CE and MSE at each fixed log-SNR level for the base model and the two round-100 adapters, with interquartile bands over positions with $1 - \pi_{\max} \ge 10^{-5}$.}
  \label{fig:evidence}
\end{figure}

\paragraph{Nearby tokens in the Sigma-3B table.}
Two random rows of the released table have a median squared distance of 2.0. For Sigma-3B, substituting $\gamma_0 = -5.415$ into the repulsion radius of \citet[Appendix~C.1]{yang2026sigma} gives a squared distance of about $0.096$. Of all tokens, 27\% have a neighbor below this threshold. Across 640 KodCode responses, 91\% of tokens have another token that occurs in these responses (a token in use) within squared distance $0.1$ (90\% on GSM8K), and the median squared distance to the nearest one is $0.056$ (\Cref{fig:evidence}a).

We also replace each token of 200 correct KodCode programs and 2,533 correct GSM8K answers in turn with its nearest token in use. The response becomes incorrect in 81\% of 19,918 swaps on KodCode and 2\% of 247,622 swaps on GSM8K. When Weighted CE regenerates all subsequent blocks after one swap at a random position, the final response is still incorrect in 81\% of 830 KodCode cases and 9\% of 1,190 GSM8K cases (versus $< 1\%$ without a swap).

Undecided positions ($\pi_{\max} < 0.9$) make up 85\% of tokens at log-SNR~$-4$ and 5\% at log-SNR~4 on the base model. To identify the competing tokens there (\Cref{fig:evidence}b), we also evaluate the base model on 80 KodCode responses (up to 96 tokens each).

\paragraph{Test of \eqref{eq:two_token} and \eqref{eq:grad_bound}.}
\Cref{fig:price}b divides the measured ratio $\|\nabla_\ell L_{\mathrm{emb}}\| / \|\nabla_\ell L_{\mathrm{tok}}\|$ by $\pi_{\max}(1 - \pi_{\max})$ over undecided positions with $0.5 \le \pi_{\max} < 0.9$. At low noise (${\log s \ge 2}$), the second candidate holds most of the remaining probability (median 81--97\% across noise levels), so the two-token law \eqref{eq:two_token} provides a close approximation and the medians track the predicted line below squared distance $0.1$. At larger distances, probability spreads across more candidates and the medians fall below the line. Across all five checkpoints at ${\log s \ge 2}$, \eqref{eq:two_token} predicts the unscaled ratio within a factor of two at 84--95\% of undecided positions (\Cref{sec:geo_probe}). Holding confidence fixed at $\pi_{\max} \in [0.45, 0.55]$ confirms that confidence alone does not explain the decay. The base-model ratio still falls nearly sixfold from ${\log s = -4}$ to $4$ as competing tokens become closer (\Cref{fig:evidence}c), and every position remains below the general bound \eqref{eq:grad_bound}.

\paragraph{Shared credit and induced mean shifts.}
Averaged over undecided positions (weighted by the squared-error gradient norm), cross-entropy places 100\% of its positive logit increase on the written token by construction, whereas squared error places only 33--38\% on it at ${\log s \le -2}$ and 80--92\% at ${\log s \ge 2}$ across the five checkpoints. \Cref{fig:price}c illustrates one base-model position at log-SNR~0 where \texttt{+=} (22\%), \texttt{=} (21\%), and \texttt{-=} (19\%) share probability. Weighted by the product of the two mean-shift norms, the cosine between the mean-embedding shifts induced by CE and MSE lies in $[0.96, 1.00]$ at every noise level across all five checkpoints (\Cref{fig:evidence}d, since unweighted cosines are undefined where single-precision predictions saturate to one-hot). Negative cosines are rare and arise only when the target token carries very low probability, matching the regime in \Cref{app:grad_softmax} where the $-\|\pi\|^2(\bar{f}_2 - f)$ term dominates while still raising $\pi(v)$.

\begin{table}[htbp]
\caption{\textbf{Base-model LoRA adapter-gradient shares across log-SNR bands.} Jackknife standard errors are computed over four KodCode rollout batches. The noise-averaged share isolates the component invariant across independent noise draws on the same batch. Indented rows apply one change to Weighted MSE at a time.}
\label{tab:app_lora_probe}
\centering
\scriptsize
\setlength{\tabcolsep}{7pt}
\begin{tabular}{@{}lccc@{\hspace{14pt}}c@{}}
\toprule
 & \multicolumn{3}{c}{Single-step LoRA share (\%)} & Noise-averaged share (\%) \\
\cmidrule(lr){2-4}\cmidrule(lr){5-5}
Objective & $\log s < 0$ & $0 \le \log s < 2$ & $\log s \ge 2$ & $\log s \ge 2$ \\
\midrule
Sampled token share      & $47$        & $19$        & $33$        & -- \\
\midrule
Weighted CE              & $52 \pm 11$ & $20 \pm 7$  & $28 \pm 4$  & $35 \pm 7$ \\
Confidence-discounted CE & $76 \pm 7$  & $17 \pm 7$  & $7 \pm 2$   & $8 \pm 3$ \\
\midrule
Weighted MSE             & $79 \pm 11$ & $19 \pm 10$ & $2 \pm 1$   & $4 \pm 2$ \\
\quad simplex distances  & $18 \pm 6$  & $19 \pm 10$ & $63 \pm 9$  & $50 \pm 14$ \\
\quad rows of $E$ permuted & $18 \pm 7$  & $24 \pm 13$ & $58 \pm 8$  & $49 \pm 7$ \\
\quad simplex divisor    & $86 \pm 6$  & $14 \pm 5$  & $< 1$       & $2 \pm 1$ \\
Simplex MSE              & $46 \pm 15$ & $21 \pm 11$ & $33 \pm 7$  & $34 \pm 9$ \\
Self-normalized MSE      & $46 \pm 13$ & $20 \pm 7$  & $34 \pm 6$  & $43 \pm 8$ \\
Path-matched MSE         & $30 \pm 7$  & $24 \pm 4$  & $47 \pm 3$  & $63 \pm 7$ \\
Confidence-normalized MSE & $71 \pm 10$ & $23 \pm 8$  & $7 \pm 2$   & $15 \pm 6$ \\
\bottomrule
\end{tabular}
\end{table}

\paragraph{Adapter-gradient probe.}
To measure which noise levels drive parameter updates (\Cref{sec:sigma_targets,tab:app_lora_probe}), we probe the base model on four KodCode rollout batches (64 prompts per batch, 8 responses per prompt, 960 mixed-group responses in total). Noise sampling ($\log s \sim \mathrm{Unif}[-4.855, 5.415]$), group weights, whole-response detached normalizers, and self-conditioning follow the training loop exactly. Because the LoRA $B$ factors start at zero, only they receive a gradient ($1.02 \times 10^8$ parameters). Each step's gradient $u_b^{(a)}$ on batch $b$ averages two independent blockwise noise draws, with six independent steps ($a = 1, \dots, 6$) per batch. Splitting $u_b^{(a)} = \sum_j u_{b, j}^{(a)}$ by log-SNR band ($< 0$, $0$ to $2$, and $\ge 2$), we report
\begin{equation*}
  \text{single-step share}_j = \frac{\sum_{b, a}\langle u_{b, j}^{(a)}, u_b^{(a)} \rangle}{\sum_{b, a}\|u_b^{(a)}\|^2},
  \qquad
  \text{noise-averaged share}_j = \frac{\sum_{b,\, a \ne a'}\langle u_{b, j}^{(a)}, u_b^{(a')} \rangle}{\sum_{b,\, a \ne a'}\langle u_b^{(a)}, u_b^{(a')} \rangle},
\end{equation*}
with jackknife standard errors across the four batches and count sketches with $2^{22}$ buckets ($< 0.2\%$ relative norm error).
\begin{itemize}[leftmargin=1.5em,itemsep=2pt,topsep=3pt]
  \item \emph{Alignment and SNR weighting:} Within ${\log s < 0}$ across independent noise draws, Weighted CE and Weighted MSE align at cosine $0.95 \pm 0.03$, and rescaling the three MSE noise-band magnitudes to match Weighted CE raises their overall cosine from $0.87 \pm 0.02$ to $0.95$. Adding SNR block weighting alone (\emph{Weighted MSE $\times s$}) lifts the single-step low-noise LoRA share only to 6\%.
  \item \emph{Decomposing Simplex MSE (\Cref{tab:app_lora_probe}):} The indented rows of \Cref{tab:app_lora_probe} modify distances and the $L_1$ divisor one at a time on Weighted MSE. Replacing only embedding distances with simplex (one-hot) distances raises the single-step low-noise LoRA share from 2\% to 63\%, and permuting the rows of $E$ raises it to 58\% while preserving the vector set. Changing only to the simplex $L_1$ divisor leaves the share below 1\%, isolating token-to-token distances as the cause.
  \item \emph{Divided logit gradients and checkpoint consistency (\Cref{fig:distance_curves}a):} \Cref{fig:distance_curves}a uses a separate set of four KodCode rollout batches (920 mixed-group responses, with bootstrap standard errors across responses). Across all five checkpoints (base, round-10, and round-100 Weighted CE and Weighted MSE), after division by $D$, blocks with ${\log s \ge 2}$ supply 42--70\% of the squared logit-gradient norm under Weighted CE versus 6--16\% under Weighted MSE.
\end{itemize}

\paragraph{100-round log-odds changes.}
To test whether the low-noise gradient gap persists after training, we evaluate the base model and the round-100 adapters of Weighted CE, Weighted MSE, and Path-matched MSE (seed 18) on the same 80 KodCode responses and noise draws at $\log s \in \{-2, 0, 1, 2, 3, 4\}$. At the base model's undecided positions ($\pi_{\max} < 0.9$), Weighted MSE moves the top-2 log-odds $0.62\text{--}0.65\times$ as far as Weighted CE at ${\log s \ge 2}$, versus $0.73\text{--}0.79\times$ at ${\log s \le 0}$. When we instead group undecided positions by the squared embedding distance $\delta^2$ between the base model's top two candidates, the ratio is $0.64$ for $\delta^2 < 0.06$ and $0.77$ for $\delta^2 > 1$. Path-matched MSE recovers $0.97\text{--}1.02\times$ the log-odds change of Weighted CE at ${\log s \ge 2}$.

\FloatBarrier
\subsection{Denoising-Step Sweep and Unguided Sampling}
\label{app:sigma_steps}

We evaluate the round-200 adapters trained with 32-step DDIM rollouts (\Cref{app:sigma_train}) at 8, 16, 32, and 64 denoising steps per 32-token block without retraining. Following \citet{yang2026sigma}, we fix the guidance scale at $3$ and set the score temperature to $0.6, 0.4, 0.3,$ and $0.2$ at 8, 16, 32, and 64 steps, respectively (\Cref{tab:app_steps}). We also evaluate 8 unguided steps (\Cref{tab:app_noguide}).

\begin{table}[htbp]
\caption{\textbf{Test scores (\%) across 8, 16, 32, and 64 guided denoising steps per block.} For each training seed, we average four evaluations at 32 steps and three otherwise, reporting mean and sample standard deviation over three training seeds, while our base scores average ten evaluations per step count. Reported base scores are from \citet{yang2026sigma}, MBPP+ uses the full EvalPlus suite, and dashes indicate settings without a directly comparable reported score.}
\label{tab:app_steps}
\centering
\scriptsize
\setlength{\tabcolsep}{2.6pt}
\begin{tabular}{@{}lcccc@{\hspace{10pt}}cccc@{}}
\toprule
 & \multicolumn{4}{c}{GSM8K} & \multicolumn{4}{c}{KodCode} \\
\cmidrule(lr){2-5}\cmidrule(l){6-9}
Steps & 8 & 16 & 32 & 64 & 8 & 16 & 32 & 64 \\
\midrule
Base model     & 76.4 & 82.8 & 84.1 & 85.1 & 50.3 & 62.5 & 65.4 & 66.1 \\
Base, reported & 76.3 & 82.7 & 84.5 & 85.4 & -- & -- & -- & -- \\
Weighted CE              & $89.7 \pm 1.0$ & $91.3 \pm 0.8$ & $91.3 \pm 0.7$ & $91.4 \pm 0.6$ & $82.4 \pm 0.5$ & $89.2 \pm 0.6$ & $90.5 \pm 0.8$ & $90.7 \pm 0.7$ \\
Logit NFT                & $89.5 \pm 0.6$ & $90.7 \pm 0.3$ & $91.2 \pm 0.5$ & $91.2 \pm 0.5$ & $81.8 \pm 0.6$ & $88.3 \pm 0.3$ & $89.7 \pm 0.1$ & $90.1 \pm 0.2$ \\
Weighted MSE             & $88.6 \pm 1.5$ & $90.7 \pm 0.9$ & $91.4 \pm 0.5$ & $91.3 \pm 0.3$ & $80.4 \pm 3.7$ & $86.3 \pm 1.8$ & $88.3 \pm 0.9$ & $88.5 \pm 1.2$ \\
Embedding NFT            & $87.5 \pm 2.3$ & $89.6 \pm 2.0$ & $90.3 \pm 1.4$ & $90.9 \pm 1.7$ & $78.9 \pm 1.9$ & $86.4 \pm 0.5$ & $88.5 \pm 0.7$ & $88.8 \pm 0.3$ \\
Weighted MSE $\times s$  & $88.1 \pm 0.1$ & $90.0 \pm 0.6$ & $90.6 \pm 0.4$ & $91.0 \pm 0.4$ & $81.2 \pm 2.9$ & $86.7 \pm 0.9$ & $88.3 \pm 0.8$ & $88.7 \pm 0.8$ \\
Path-matched MSE         & $88.8 \pm 0.8$ & $90.9 \pm 1.1$ & $91.5 \pm 0.7$ & $91.6 \pm 0.7$ & $82.9 \pm 2.0$ & $88.0 \pm 1.0$ & $89.0 \pm 1.1$ & $89.2 \pm 0.9$ \\
Simplex MSE              & $88.3 \pm 0.9$ & $90.5 \pm 0.6$ & $90.8 \pm 0.7$ & $91.0 \pm 0.6$ & $82.0 \pm 1.5$ & $87.5 \pm 0.7$ & $88.9 \pm 0.1$ & $88.9 \pm 1.0$ \\
Self-normalized MSE      & $88.7 \pm 0.6$ & $90.2 \pm 0.5$ & $90.9 \pm 0.1$ & $91.1 \pm 0.2$ & $81.8 \pm 0.8$ & $88.2 \pm 0.4$ & $89.3 \pm 0.6$ & $89.6 \pm 0.4$ \\
\midrule
 & \multicolumn{4}{c}{HumanEval} & \multicolumn{4}{c}{HumanEval+} \\
\cmidrule(lr){2-5}\cmidrule(l){6-9}
Steps & 8 & 16 & 32 & 64 & 8 & 16 & 32 & 64 \\
\midrule
Base model               & 40.5 & 53.1 & 55.7 & 56.3 & 38.1 & 50.7 & 52.6 & 53.4 \\
Base, reported           & 44.0 & 52.2 & 55.4 & 57.2 & 40.6 & 49.6 & 51.7 & 53.7 \\
Weighted CE              & $66.3 \pm 3.9$ & $72.0 \pm 2.8$ & $73.0 \pm 3.6$ & $74.2 \pm 4.0$ & $61.7 \pm 3.8$ & $67.8 \pm 3.1$ & $68.4 \pm 4.4$ & $69.7 \pm 4.3$ \\
Logit NFT                & $66.7 \pm 3.0$ & $71.6 \pm 1.4$ & $73.7 \pm 1.4$ & $74.7 \pm 1.2$ & $62.3 \pm 3.5$ & $66.6 \pm 2.2$ & $68.2 \pm 1.6$ & $69.4 \pm 1.2$ \\
Weighted MSE             & $62.0 \pm 3.5$ & $67.5 \pm 1.7$ & $69.1 \pm 1.2$ & $69.3 \pm 2.2$ & $58.0 \pm 3.5$ & $63.6 \pm 2.0$ & $64.4 \pm 1.3$ & $64.6 \pm 2.5$ \\
Embedding NFT            & $61.7 \pm 1.9$ & $65.9 \pm 0.4$ & $70.1 \pm 0.3$ & $71.3 \pm 0.4$ & $57.9 \pm 1.7$ & $61.9 \pm 1.3$ & $65.2 \pm 1.0$ & $66.1 \pm 1.2$ \\
Weighted MSE $\times s$  & $60.9 \pm 1.2$ & $67.5 \pm 2.3$ & $70.0 \pm 2.5$ & $71.6 \pm 1.7$ & $57.4 \pm 1.6$ & $62.4 \pm 1.1$ & $64.8 \pm 2.1$ & $66.9 \pm 1.5$ \\
Path-matched MSE         & $65.5 \pm 2.2$ & $70.5 \pm 1.4$ & $72.2 \pm 1.5$ & $72.0 \pm 1.8$ & $61.3 \pm 2.3$ & $66.5 \pm 1.5$ & $68.0 \pm 1.3$ & $68.2 \pm 1.4$ \\
Simplex MSE              & $66.7 \pm 1.7$ & $71.6 \pm 2.2$ & $73.0 \pm 0.9$ & $74.5 \pm 0.7$ & $63.1 \pm 0.8$ & $67.8 \pm 1.6$ & $68.4 \pm 0.5$ & $69.9 \pm 0.7$ \\
Self-normalized MSE      & $66.3 \pm 1.5$ & $71.2 \pm 1.8$ & $72.5 \pm 2.1$ & $73.2 \pm 0.8$ & $61.9 \pm 1.4$ & $67.5 \pm 1.8$ & $68.6 \pm 2.4$ & $69.2 \pm 1.1$ \\
\midrule
 & \multicolumn{4}{c}{MBPP} & \multicolumn{4}{c}{MBPP+} \\
\cmidrule(lr){2-5}\cmidrule(l){6-9}
Steps & 8 & 16 & 32 & 64 & 8 & 16 & 32 & 64 \\
\midrule
Base model               & 35.0 & 49.1 & 54.4 & 56.8 & 42.9 & 55.7 & 60.1 & 61.2 \\
Base, reported           & 34.5 & 48.3 & 53.0 & 56.4 & -- & -- & -- & -- \\
Weighted CE              & $49.8 \pm 1.4$ & $57.2 \pm 1.6$ & $58.6 \pm 0.2$ & $60.2 \pm 0.2$ & $58.1 \pm 0.1$ & $63.8 \pm 1.1$ & $64.7 \pm 0.7$ & $65.1 \pm 0.3$ \\
Logit NFT                & $49.3 \pm 1.0$ & $56.6 \pm 0.4$ & $58.6 \pm 0.5$ & $60.0 \pm 0.7$ & $57.1 \pm 0.3$ & $62.8 \pm 0.4$ & $64.6 \pm 0.7$ & $65.5 \pm 0.5$ \\
Weighted MSE             & $46.6 \pm 2.0$ & $54.9 \pm 2.3$ & $57.4 \pm 0.7$ & $59.0 \pm 0.8$ & $53.1 \pm 3.5$ & $62.0 \pm 1.2$ & $63.8 \pm 0.2$ & $64.8 \pm 0.3$ \\
Embedding NFT            & $44.1 \pm 1.3$ & $53.6 \pm 1.1$ & $56.7 \pm 1.3$ & $57.9 \pm 1.1$ & $52.6 \pm 1.3$ & $61.3 \pm 1.2$ & $63.2 \pm 0.6$ & $63.3 \pm 1.6$ \\
Weighted MSE $\times s$  & $47.1 \pm 1.8$ & $54.9 \pm 2.2$ & $57.1 \pm 0.8$ & $57.9 \pm 0.5$ & $54.8 \pm 1.4$ & $61.5 \pm 1.1$ & $63.2 \pm 0.9$ & $63.6 \pm 0.6$ \\
Path-matched MSE         & $49.7 \pm 2.5$ & $56.3 \pm 1.9$ & $58.7 \pm 0.9$ & $59.9 \pm 1.1$ & $56.7 \pm 2.8$ & $62.5 \pm 0.9$ & $63.8 \pm 0.2$ & $64.1 \pm 0.4$ \\
Simplex MSE              & $48.6 \pm 0.5$ & $56.1 \pm 0.5$ & $58.3 \pm 0.5$ & $59.7 \pm 0.5$ & $56.1 \pm 1.4$ & $63.2 \pm 0.3$ & $65.2 \pm 0.6$ & $65.3 \pm 0.4$ \\
Self-normalized MSE      & $48.6 \pm 0.9$ & $55.2 \pm 0.6$ & $58.7 \pm 0.3$ & $59.4 \pm 0.2$ & $58.0 \pm 0.1$ & $61.9 \pm 1.2$ & $64.0 \pm 0.2$ & $64.1 \pm 1.0$ \\
\bottomrule
\end{tabular}
\end{table}

\begin{table}[htbp]
\caption{\textbf{Test scores (\%) at 8 unguided steps} on (a)~GSM8K and (b)~code. Guidance scale $1$, score temperature $0.6$. The base model averages three evaluations, while trained models average three evaluations per seed and report mean and sample standard deviation across three training seeds. Transfer averages the four pass@1 columns.}
\label{tab:app_noguide}
\centering
\scriptsize
\setlength{\tabcolsep}{4pt}
(a) GSM8K\par\smallskip
{\setlength{\tabcolsep}{2.4pt}\begin{tabular}{@{}ccccccccc@{}}
\toprule
 & Weighted & Logit & Weighted & Embedding & Weighted & Path-matched & Simplex & Self-normalized \\
Base & CE & NFT & MSE & NFT & MSE $\times s$ & MSE & MSE & MSE \\
\midrule
39.7 & $87.8 \pm 0.9$ & $87.9 \pm 2.1$ & $83.1 \pm 3.8$ & $78.6 \pm 4.1$ & $81.6 \pm 5.3$ & $83.7 \pm 2.0$ & $82.0 \pm 8.2$ & $85.3 \pm 4.4$ \\
\bottomrule
\end{tabular}}
\par\medskip
(b) Code\par\smallskip
\begin{tabular}{@{}lccccc@{\hspace{10pt}}c@{}}
\toprule
Objective & KodCode & HumanEval & HumanEval+ & MBPP & MBPP+ & Transfer \\
\midrule
Base model                & 36.6           & 28.0           & 26.8           & 23.3           & 31.2           & 27.4 \\
Weighted CE               & $83.1 \pm 1.7$ & $69.1 \pm 4.1$ & $63.8 \pm 4.1$ & $47.6 \pm 3.1$ & $57.7 \pm 1.2$ & $59.6 \pm 2.7$ \\
Logit NFT                 & $80.9 \pm 2.1$ & $67.2 \pm 1.0$ & $62.1 \pm 1.2$ & $45.6 \pm 3.9$ & $54.7 \pm 1.8$ & $57.4 \pm 1.8$ \\
Weighted MSE              & $76.5 \pm 7.6$ & $57.5 \pm 8.0$ & $54.3 \pm 7.0$ & $39.3 \pm 5.2$ & $48.2 \pm 5.9$ & $49.8 \pm 6.4$ \\
Embedding NFT             & $75.0 \pm 3.7$ & $55.1 \pm 2.8$ & $52.0 \pm 2.5$ & $35.2 \pm 5.8$ & $43.8 \pm 5.0$ & $46.5 \pm 3.8$ \\
Weighted MSE $\times s$   & $78.3 \pm 3.5$ & $58.3 \pm 4.1$ & $55.1 \pm 4.2$ & $40.9 \pm 2.8$ & $50.0 \pm 3.5$ & $51.1 \pm 3.5$ \\
Path-matched MSE          & $84.2 \pm 1.1$ & $67.8 \pm 1.8$ & $62.6 \pm 2.2$ & $47.6 \pm 3.9$ & $56.3 \pm 3.6$ & $58.6 \pm 2.7$ \\
Simplex MSE               & $80.6 \pm 2.2$ & $67.1 \pm 1.4$ & $63.3 \pm 0.8$ & $44.6 \pm 0.5$ & $54.3 \pm 1.8$ & $57.3 \pm 0.7$ \\
Self-normalized MSE       & $83.4 \pm 0.2$ & $67.1 \pm 2.9$ & $62.7 \pm 2.5$ & $46.6 \pm 1.0$ & $56.1 \pm 0.6$ & $58.1 \pm 1.5$ \\
Confidence-normalized MSE & $82.8 \pm 3.0$ & $66.5 \pm 1.0$ & $62.3 \pm 0.5$ & $45.7 \pm 2.0$ & $55.1 \pm 2.4$ & $57.4 \pm 0.8$ \\
Confidence-discounted CE  & $79.5 \pm 5.1$ & $64.7 \pm 2.0$ & $59.4 \pm 2.2$ & $39.1 \pm 2.4$ & $49.4 \pm 2.0$ & $53.2 \pm 2.2$ \\
\bottomrule
\end{tabular}
\end{table}

\paragraph{Sampling without guidance.}
At 8 steps we remove guidance (scale $1$) and keep the score temperature at $0.6$ (\Cref{tab:app_noguide}, \Cref{sec:noguide}, and \Cref{fig:noguide}a,\,b). Lowering the 8-step unguided score temperature to $0.5$ or $0.4$ slightly raises both objectives while leaving the gap intact. On GSM8K, Weighted CE leads Weighted MSE by 4.9 points at $0.5$ (88.4\% versus 83.5\%) and 4.0 points at $0.4$ (88.3\% versus 84.3\%). On code transfer, the lead is 9.4 points at both $0.5$ (60.3\% versus 50.9\%) and $0.4$ (61.1\% versus 51.7\%). On GSM8K, the large standard deviation of Simplex MSE reflects one weak seed among the three training seeds (72.5\%, 86.4\%, and 87.0\%).

At 32 unguided steps with the temperature still at $0.6$ (three evaluations per seed), Weighted CE and Weighted MSE score 91.2\% and 89.5\% on GSM8K, narrowing the gap from 4.7 points to under 2 points. With the default 32-step temperature of $0.3$ (three evaluations per seed), the GSM8K gap narrows further to 0.9 points (Weighted CE 91.2\%, Path-matched MSE 90.8\%, Weighted MSE 90.3\%, and Simplex MSE 89.7\%).

The diagnostics below (\Cref{fig:noguide}c--e and \Cref{sec:noguide}) use 8 unguided steps unless stated otherwise.

\paragraph{Unfinished responses (\Cref{fig:noguide}c).}
On 8-step unguided GSM8K, each of the eight RL objectives in \Cref{tab:app_noguide}(a) finishes with a wrong answer on 8.9--10.5\% of questions, while unfinished responses mostly repeat one token until the 256-token limit (for example, ``Jenny gives away \texttt{1/++++++...}''). Pairing Weighted CE and Weighted MSE by question and sampling seed across the three training seeds (11,871 pairs in total), both models finish on 92.4\% of pairs (91.0\% versus 89.4\% correct, accounting for 1.5 of the 4.7-point gap), while pairs finished by only one model account for the remaining 3.2 points. Simplex MSE's 9.0\% unfinished rate comes mainly from one seed (20.5\%, versus 3.9\% and 2.5\% on the other two).

On code, averaged over HumanEval, MBPP, and MBPP+, 5.5\% of the programs never finish for Weighted CE, 8.5\% for Logit NFT, 12.2\% for Confidence-discounted CE, 14.2\% for Weighted MSE $\times s$, 19.6\% for Weighted MSE, 26.5\% for Embedding NFT, and 3.2--8.3\% for Simplex, Self-normalized, Path-matched, and Confidence-normalized MSE. At 8 guided or 32 unguided steps, at most 2.4\% of GSM8K questions are lost to unfinished responses under any RL objective. At 8 unguided steps on GSM8K, the unfinished rate is 39.9\% for SFT (CE), 36.5\% for SFT (MSE), and 50.5\% for the base model, with the two SFT variants scoring 46.5\% and 46.6\%, respectively.

\paragraph{Early-step probe (\Cref{fig:noguide}d).}
We collect 120 correct GSM8K responses and 158 correct code responses across base, Weighted CE, and Weighted MSE generations, apply shared forward noise at each of the nine evaluations of an 8-step block (eight steps plus final readout), and record unguided leading-token probability, top-1 accuracy, and how often two neighboring positions share their leading token. At evaluation 1 on code, neighbors share their leading token more often under Weighted MSE than under Weighted CE (14.4\% versus 10.6\%) and confidence is lower (54\% versus 66\%). Path-matched MSE records 9.9\% neighbor repetition and 68\% confidence on code versus 22.8\% and 50\% on GSM8K. Self-normalized MSE likewise reaches 68.7\% evaluation-1 confidence on code (above Weighted CE's 65.7\%), whereas on GSM8K none of Path-matched MSE (49.8\%), Simplex MSE (56.8\%), or Self-normalized MSE (57.6\%) matches Weighted CE (67.6\%). By evaluation 7, every adapter averages at least 98\% confidence.

On the adapters' own samples (160 GSM8K test questions), evaluation-1 Weighted CE likewise shares fewer neighboring leading tokens than Weighted MSE (32\% versus 41\%) and is more confident (49\% versus 42\%). Restricting the GSM8K probe to any single response generator keeps the evaluation-1 confidence correlation in $[-0.93, -0.90]$. Across the 30 KodCode adapters in \Cref{tab:app_noguide}(b), correlations with the held-out KodCode and code-transfer drops are $0.9$ and $0.8$ for neighbor repetition and $-0.9$ and $-0.8$ for confidence.

\paragraph{Adapter switching (\Cref{fig:noguide}e).}
Two adapters share the nine evaluations per block with separate context caches across three seed-matched pairs per comparison (Weighted CE with Weighted MSE and with Path-matched MSE, three evaluations per pair). One adapter handles evaluations 1--6 and the other 7--9. We test both orders.

\paragraph{Confidence exchange.}
For the three seed-matched Weighted CE / Weighted MSE pairs (three evaluations each), we exchange confidence in evaluations 1--6 without altering token rankings by dividing one adapter's logits at each position by the temperature matching the other adapter's leading probability on the same input. Most of the accuracy shift again comes from unfinished responses. Giving Weighted MSE the confidence of Weighted CE cuts the unfinished rate from 6.7\% to 4.7\% (finished-wrong 10.7\%), while giving Weighted CE the confidence of Weighted MSE raises it from 2.0\% to 3.5\% (finished-wrong 10.8\%).

\paragraph{Logit scaling.}
Keeping the score temperature at $0.6$ on 8-step unguided GSM8K (three evaluations per seed), we divide logits by a constant at all nine evaluations per block. Dividing by $0.6$ helps squared error more and roughly halves Weighted CE's 4.7-point lead (all entries in the last three columns are percentages):
\par\smallskip
\noindent\begin{minipage}{\linewidth}
\centering\scriptsize
\setlength{\tabcolsep}{7pt}
\begin{tabular}{@{}lcccc@{}}
\toprule
Model & Logit divisor & Correct & Unfinished & Finished, wrong \\
\midrule
Weighted MSE & 1   & 83.1 &  6.7 & 10.2 \\
             & 0.6 & 86.8 &  2.5 & 10.7 \\
Weighted CE  & 1   & 87.8 &  2.0 & 10.2 \\
             & 0.6 & 89.0 &  1.2 &  9.8 \\
             & 1.6 & 78.0 & 13.0 &  9.0 \\
\bottomrule
\end{tabular}
\end{minipage}
\par\smallskip
\noindent On questions finished both before and after scaling, accuracy changes only mildly (89.5\% to 90.8\% for sharpened Weighted MSE, and 92.3\% to 89.9\% for softened Weighted CE). In a separate test with one evaluation per seed, dividing logits by $0.6$ raises Path-matched MSE from 84.0\% to 86.9\%.

\FloatBarrier
\section{Conditional Losses and Their Optimizers}
\label{app:cond_losses}

Fix the prompt, clean prefix, and position $i$, and abbreviate the noisy state as $S = (x, s)$. Use the support of $\pio(v) = q(Y_i = v \mid S)$ for logits and token probabilities, and the full hull $\hull$ for mean embeddings. Unless stated otherwise, $0 \le r(Y) \le 1$, and loss decreases and NFT branches are measured from an exact reference denoiser $(\pio, m)$.

\subsection{Loss Decreases at a Fixed State}
\label{app:loss_dec}

\begin{applemma}[Posterior gradient and Bregman risk decreases]
\label{lem:app_loss_dec}
Define $p$, $\rho(v)$, $a(v)$, and $C$ as in \eqref{eq:credits}, and write $\dl = \ell_\theta - \lold$, $\dm = f_\theta - m$, and $\Ktok(\dl) = \KL(\pio \| \softmax(\lold + \dl))$.
\begin{enumerate}[label=(\roman*),leftmargin=1.7em,itemsep=3pt,topsep=3pt]
  \item Under \eqref{eq:snr_noise}, the spatial gradient of the conditional weight satisfies $\nabla_{x_i} p = C$.
  \item For weight $r - b$ with constant baseline $b$, the conditional risk decreases obey \eqref{eq:dec_w}. For the NFT objectives with $\beta > 0$, they obey \eqref{eq:dec_nft}.
\end{enumerate}
\end{applemma}

\begin{proof}
(i) The conditional first moments satisfy
\begin{equation*}
  \E_q\big[r \mathbf{1}\{Y_i = v\} \mid S\big] = p\,\pio(v) + a(v),
  \qquad
  \E_q[r e_{Y_i} \mid S] = p\,m + C.
\end{equation*}
Under the Gaussian corruption in \eqref{eq:snr_noise}, the posterior over clean responses satisfies
\begin{equation*}
  q(y \mid x, s) \propto q(y)\exp\!\left(\langle x, e(y) \rangle - \frac{s}{2}\|e(y)\|^2\right),
  \qquad
  \nabla_{x_i} q(y \mid x, s) = q(y \mid x, s)\big(e_{y_i} - m\big).
\end{equation*}
We multiply the second identity by $r(y)$ and sum over $y$ to obtain $\nabla_{x_i} p = \Cov_q(r, e_{Y_i} \mid S) = C$.

(ii) Under a logit shift $\dl$, $\log\pi(v)$ changes by $\dl(v) - \log\langle \pio, e^{\dl} \rangle$, with $\Ktok(\dl) = \log\langle \pio, e^{\dl} \rangle - \langle \pio, \dl \rangle$. For a mean shift $\dm$,
\begin{equation*}
  \frac{1}{2}\|m - e_v\|^2 - \frac{1}{2}\|m + \dm - e_v\|^2 = \langle e_v - m, \dm \rangle - \frac{1}{2}\|\dm\|^2.
\end{equation*}
Conditional expectation against $r - b$ yields \eqref{eq:dec_w}. For NFT, the branches with weights $r$ and $1 - r$ carry opposite credits $(a, C)$ and $(-a, -C)$. Summing their decreases at displacements $\pm\beta\,\dl$ and $\pm\beta\,\dm$ gives \eqref{eq:dec_nft}.
\end{proof}

\subsection{Weighted Targets and Embedding NFT Projection}
\label{app:weighted_nft}

To distinguish the two training rules in \Cref{app:weighted_nft,app:lnft_exact}, we write $(\pi_{\mathrm{W}}^\star, f_{\mathrm{W}}^\star)$ for the weighted optima $(\pi^\star, f^\star)$ in \eqref{eq:opt_w}, and $(\pi_{\mathrm{N}}^\star, f_{\mathrm{N}}^\star)$ for the Logit and Embedding NFT optima.

\pagebreak[3]\begin{appprop}[Weighted optima and Embedding NFT projection]
\label{prop:app_weighted_nft}
Let $r \ge 0$ be bounded with $p > 0$.
\begin{enumerate}[label=(\roman*),leftmargin=1.7em,itemsep=3pt,topsep=3pt]
  \item Over the closed simplex and the embedding hull $\hull$, the unique minimizers of the conditional weighted cross-entropy and weighted squared-error risks are $\pi_{\mathrm{W}}^\star(v) = \pio(v)\rho(v)/p$ and $f_{\mathrm{W}}^\star = E^\top \pi_{\mathrm{W}}^\star = m + C/p$, with $C/p = \nabla_{x_i}\log p$ under \eqref{eq:snr_noise} (\Cref{prop:shared_target}). For $r = e^{\lambda R}$ ($\lambda > 0$), $q_r \propto r q$ uniquely maximizes $\E_\nu R - \KL(\nu \| q)/\lambda$.
  \item When $0 \le r \le 1$ and $0 < p < 1$, the Embedding NFT optimum in \eqref{eq:dec_nft} is $f_{\mathrm{N}}^\star = \Pi_{\hull}(m + \dm_{\mathrm{N}})$ with $\dm_{\mathrm{N}} = 2C/\beta = (2p/\beta)\,\dm_{\mathrm{W}}$ and $\dm_{\mathrm{W}} = C/p$. The unprojected target $m + \dm_{\mathrm{N}}$ lies in $\hull$ whenever $\beta \ge 2p$, hence at every state if $\beta \ge 2$.
\end{enumerate}
\end{appprop}

\begin{proof}
(i) Under $q_r \propto rq$, Bayes' rule gives $q_r(y \mid S) = r(y)q(y \mid S)/p$, so each conditional weighted risk equals $p$ times its unweighted counterpart under $q_r(\cdot \mid S)$. Gibbs' inequality and completing the square give \eqref{eq:opt_w} (with boundary solutions attained as limits of finite logits), and \Cref{lem:app_loss_dec}(i) yields $C/p = \nabla_{x_i}\log p$ under \eqref{eq:snr_noise}. For $r = e^{\lambda R}$,
\begin{equation*}
  \lambda \E_\nu R - \KL(\nu \| q) = \log \E_q e^{\lambda R} - \KL(\nu \| q_r),
\end{equation*}
which is uniquely maximized at $\nu = q_r$.

(ii) Completing the square in \eqref{eq:dec_nft} yields $f_{\mathrm{N}}^\star = \Pi_{\hull}(m + 2C/\beta)$. For $\beta \ge 2p$, the unprojected target is a convex combination of feasible means,
\begin{equation*}
  m + \frac{2C}{\beta} = \left(1 - \frac{2p}{\beta}\right)m + \frac{2p}{\beta}\,f_{\mathrm{W}}^\star \in \hull. \qedhere
\end{equation*}
\end{proof}

\subsection{The Exact Logit NFT Optimizer}
\label{app:lnft_exact}

In Logit NFT, the branch distributions $\pi^\pm = \softmax(\lold \pm \beta(\ell_\theta - \lold))$ form exponential-family geometric mixtures $\pi^+ \propto \pio^{1 - \beta}\pi_\theta^\beta$ and $\pi^- \propto \pio^{1 + \beta}\pi_\theta^{-\beta}$ on the simplex (at $\beta = 1$, $\pi^+ = \pi_\theta$ and $\pi^- \propto \pio^2 / \pi_\theta$), keeping both branch cross-entropies convex in $\ell_\theta$ and bounded below.

\begin{appprop}[Exact Logit NFT optimizer and boundary regime]
\label{prop:app_lnft_exact}
Assume $0 \le r \le 1$, $0 < p < 1$, and $\beta > 0$, and set $\chi(v) = 2\rho(v) - 1$. Let $\nu_0 \ge 0$ be the unique solution of
\begin{equation*}\postdisplaypenalty=10000
  \E_{\pio}\!\sqrt{\chi(v)^2 + 4\nu_0^2} = 1,
  \qquad\text{and set}\qquad
  \psi(t) = \sqrt{(2t - 1)^2 + 4\nu_0^2} + 2t - 1.
\end{equation*}
\begin{enumerate}[label=(\roman*),leftmargin=1.7em,itemsep=3pt,topsep=3pt]
  \item If $\nu_0 > 0$ (equivalently, $\rho(v) \in (0, 1)$ for some supported token $v$), the conditional Logit NFT risk has a unique minimizer in finite logits up to a constant shift, given by
  \begin{equation}
    \pi_{\mathrm{N}}^\star(v) = \frac{\pio(v)\, \psi(\rho(v))^{1/\beta}}{\E_{\pio}[\psi(\rho)^{1/\beta}]}.
    \label{eq:app_lnft_pi}
  \end{equation}
  Equivalently, $\pi_{\mathrm{N}}^\star(v) \propto \pio(v)\exp\!\big(\tfrac{1}{\beta}\arsinh(\chi(v)/(2\nu_0))\big)$.
  \item If $\nu_0 = 0$ (all supported rates $\rho(v) \in \{0, 1\}$ are binary), no finite-logit minimizer exists. Sending the failing logits to $-\infty$ relative to the successful ones with equal shifts within each set approaches the infimum of both branch losses, and \eqref{eq:app_lnft_pi} gives the unique limit on the boundary of the simplex.
  \item For any nonconstant $\rho$, $\E_{\pi_{\mathrm{N}}^\star}[\rho] > p$.
\end{enumerate}
\end{appprop}

\begin{proof}
Write $\pi^\pm = \softmax(\log \pio \pm \beta\,\dl)$. Stationarity of the Logit NFT risk requires
\begin{equation*}
  p\,\pi^+(v) - (1 - p)\,\pi^-(v) = \pio(v)\,\chi(v).
\end{equation*}
The Hessian is $\beta^2$ times the sum of the two categorical covariance matrices weighted by $p$ and $1 - p$, so the risk is strictly convex modulo constant logit shifts. Stationarity fixes the difference between $p\,\pi^+(v)$ and $(1 - p)\,\pi^-(v)$, while $\pi^+\pi^- \propto \pio^2$ fixes their product to be $\nu^2\pio(v)^2$ for some $\nu > 0$ independent of $v$. Their sum is therefore $\pio(v)H_\nu(v)$, where $H_\nu(v) = \sqrt{\chi(v)^2 + 4\nu^2}$, and summing over $v$ gives $\E_{\pio} H_\nu = 1$. Since $\nu \mapsto \E_{\pio} H_\nu$ increases strictly and continuously from $\E_{\pio}|\chi| \le 1$ to $+\infty$ on $[0, \infty)$, the equation $\E_{\pio} H_\nu = 1$ has a unique solution $\nu_0$, with $\nu_0 > 0$ exactly when some $|\chi(v)| < 1$.

For~(i), write $H = H_{\nu_0}$. Since $\E_{\pio}\chi = 2p - 1$ and $\E_{\pio} H = 1$, the two distributions
\begin{equation*}
  \pi^+(v) = \frac{\pio(v)\big(H(v) + \chi(v)\big)}{2p},
  \qquad
  \pi^-(v) = \frac{\pio(v)\big(H(v) - \chi(v)\big)}{2(1 - p)}
\end{equation*}
are normalized and positive. The identity $(H + \chi)(H - \chi) = 4\nu_0^2$ shows that the same shift $e^{\beta\,\dl} = H + \chi$ realizes both, and by construction they satisfy stationarity. Strict convexity then yields \eqref{eq:app_lnft_pi}.

For~(ii), when $\nu_0 = 0$ we have $\E_{\pio}|\chi| = 1$, so every supported token has $\rho(v) \in \{0, 1\}$. Let $A = \{v : \rho(v) = 1\}$, so $\pio(A) = p$. Up to a constant, the risk is then
\begin{equation*}
  p\,\KL\big(\pio(\cdot \mid A) \,\big\|\, \pi^+\big) + (1 - p)\,\KL\big(\pio(\cdot \mid A^c) \,\big\|\, \pi^-\big).
\end{equation*}
Both terms are positive at finite logits (where $\pi^\pm$ charge every supported token) and vanish in the limit described in~(ii). Along any minimizing sequence, $\pi^+ \to \pio(\cdot \mid A)$. Since $\pi_\theta \propto \pio(\pi^+/\pio)^{1/\beta}$, $\pi_\theta$ has the same limit, matching \eqref{eq:app_lnft_pi} at $\nu_0 = 0$.

For~(iii), when $\nu_0 > 0$ the function $\psi$ is strictly increasing, so
\begin{equation*}
  \E_{\pi_{\mathrm{N}}^\star}[\rho] - p
  = \frac{\Cov_{\pio}\!\big(\rho, \psi(\rho)^{1/\beta}\big)}{\E_{\pio}[\psi(\rho)^{1/\beta}]} > 0
\end{equation*}
for nonconstant $\rho$, and in the binary case, $\E_{\pi_{\mathrm{N}}^\star}[\rho] = 1 > p$.
\end{proof}

\paragraph{Mean-shift reversal.}
In \eqref{eq:app_lnft_pi}, the optimal logit shift $\tfrac{1}{\beta}\arsinh(\chi(v)/(2\nu_0))$ grows logarithmically in magnitude for large $|\chi(v)|/(2\nu_0)$. Unlike $f_{\mathrm{W}}^\star$ and $f_{\mathrm{N}}^\star$ in \Cref{lem:app_sde}(iii), this nonlinear reweighting can raise $\E_{\pi}[\rho]$ while moving the mean embedding opposite to $C$. For example, take three tokens with embeddings $(-1, 0, 1)$, posterior $\pio = (0.2, 0.1, 0.7)$, and rates $\rho = (0, 1, 0.2)$, giving \mbox{$p = 0.24$}, $m = 0.50$, and $C = +0.02$. At $\beta = 1$, Logit NFT shifts mass toward the middle token, raising $\E_\pi[\rho]$ from $0.24$ to about $0.551$ while moving the mean opposite to $C$:
\begin{align*}
  \pi_{\mathrm{W}}^\star &\approx (0,\, 0.417,\, 0.583) &&\Longrightarrow\quad E^\top \pi_{\mathrm{W}}^\star - m \approx +0.083, \\
  \pi_{\mathrm{N}}^\star &\approx (0.088,\, 0.461,\, 0.451) &&\Longrightarrow\quad E^\top \pi_{\mathrm{N}}^\star - m \approx -0.137.
\end{align*}

\subsection{Centering, Detached Normalization, and the Fisher--Rao Metric}
\label{app:detached}

Subtracting a constant baseline $b$ from $r$ in \eqref{eq:dec_w} preserves the first-order credits $(a, C)$ while shifting the curvature coefficient from $p$ to $p - b$. With matched detached denominators, the next lemma shows that the NFT gradient at $\theta = \thold$ is proportional to the centered weighted gradient.

\begin{applemma}[Collector gradients with detached denominators]
\label{lem:app_detached}
At $\theta = \thold$ (so $z^+ = z^- = z_{\mathrm{old}}$), let $g$ be the parameter gradient of one unweighted example loss. With positive detached branch denominators $\zeta_+$ and $\zeta_-$, the NFT gradient divided by $2\beta$ equals
\begin{equation*}
  \frac{1}{2}\!\left(\frac{r}{\zeta_+} - \frac{1 - r}{\zeta_-}\right)g,
\end{equation*}
which reduces under identical branch normalization ($\zeta_+ = \zeta_- = \zeta$) to the centered normalized gradient $(r - \tfrac{1}{2})\,g / \zeta$.
\end{applemma}

\begin{proof}
At $\theta = \thold$, the branches $z^\pm = z_{\mathrm{old}} \pm \beta(z_\theta - z_{\mathrm{old}})$ coincide while their Jacobians are $\pm \beta \nabla_\theta z_\theta$, so the two losses contribute
\begin{equation*}
  \frac{\beta r}{\zeta_+}\,g - \frac{\beta(1 - r)}{\zeta_-}\,g
  = \beta\!\left(\frac{r}{\zeta_+} - \frac{1 - r}{\zeta_-}\right)g.
\end{equation*}
Dividing by $2\beta$ gives the first claim, and setting $\zeta_+ = \zeta_- = \zeta$ gives the second. With \Cref{alg:rwd}'s factor $w_{\max}$ and $w = 2 w_{\max}(r - \tfrac{1}{2})$ from \eqref{eq:adv}, the NFT data gradient at $\theta = \thold$ therefore equals $\beta\,w g / \zeta$.
\end{proof}

\paragraph{Fisher--Rao metric and gradients.}
At a positive distribution $\nu$ on a finite set, the Fisher--Rao metric gives zero-sum perturbations the inner product
\begin{equation*}
  \langle \xi, \xi' \rangle_\nu = \sum_y \frac{\xi(y)\,\xi'(y)}{\nu(y)}.
\end{equation*}
For a fixed function $h$, every zero-sum $\xi$ satisfies $\sum_y h(y)\,\xi(y) = \langle \nu(h - \E_\nu h),\, \xi \rangle_\nu$, so the Fisher--Rao gradient of $\E_\nu[h]$ is $\nu(h - \E_\nu h)$.

On tokens, taking $\nu = \pio = \softmax(\lold) > 0$ and $h = \rho$ yields the credit $a$ in \eqref{eq:credits}. With $F$ taken at $\pio$, a logit change $\dl$ gives $\xi = \pi_\theta - \pio = \xi_1 + O(\|\dl\|^2)$, where $\xi_1 = F\dl$ has entries $\pio(v)(\dl(v) - \E_{\pio}\dl)$. Because $a$ sums to zero, $\langle a, \dl \rangle = \langle a, \xi_1 \rangle_{\pio}$ exactly, and the pulled-back Fisher--Rao and Euclidean metrics in logits are
\begin{equation*}
  \langle \xi_1, \xi_1 \rangle_{\pio} = \dl^\top F\,\dl,
  \qquad
  \|E^\top \xi_1\|^2 = \dl^\top F E E^\top F\,\dl,
\end{equation*}
with $\Ktok(\dl) = \frac{1}{2}\langle \xi, \xi \rangle_{\pio} + O(\|\xi\|^3)$.

To express the metric on mean embeddings, write $\Sigma = E^\top F E = \Cov_{\pio}(e)$ and consider any feasible mean shift $\dm \in \operatorname{range}(\Sigma)$. Every zero-sum perturbation $\xi(v) = \pio(v)\,h(v)$ ($\E_{\pio}[h] = 0$) satisfying $E^\top \xi = \dm$ decomposes $L^2(\pio)$-orthogonally as
\begin{equation*}
  h(v) = (e_v - m)^\top \Sigma^\dagger \dm + h_\perp(v),
  \qquad
  \min_{\mathbf{1}^\top \xi = 0,\; E^\top \xi = \dm} \langle \xi, \xi \rangle_{\pio}
  = \langle \dm, \Sigma^\dagger \dm \rangle,
\end{equation*}
where $\Sigma^\dagger$ is the Moore--Penrose inverse (since the first term realizes $\dm$ via $\Sigma\Sigma^\dagger\dm = \dm$, while $h_\perp$ adds $\E_{\pio}[h_\perp^2]$ without changing the mean), compared with $\|\dm\|^2$ under squared error. On a two-token support $\{u, v\}$ with $e_u \ne e_v$, $\Sigma$ has rank one with nonzero eigenvalue $\pio(u)\pio(v)\|e_u - e_v\|^2$, matching the relative factor in \eqref{eq:two_token}.

On responses with $h = R$, the Fisher--Rao gradient ascent flow started at $q$ is $\partial_\lambda q_\lambda = q_\lambda(R - \E_{q_\lambda} R)$, solved by $q_\lambda \propto q\,e^{\lambda R}$. On the uniform distribution over the $G$ indexed responses of a group, the gradient at index $j$ is $(R_j - \bar{R})/G$, matching the weight on $U_j$ in \eqref{eq:group_tilt}. These weights sum to zero, so a constant offset is not part of the gradient.

\subsection{Logit Gradients Through the Softmax}
\label{app:grad_softmax}

\begin{proof}[Proof of \Cref{prop:grad_softmax}]
Write $g = \nabla_\ell L_{\mathrm{tok}}(\ell, v) = \pi - \mathbf{1}_v$. Since $f = E^\top \pi$ and $\partial \pi / \partial \ell = F = \diag(\pi) - \pi \pi^\top$, the chain rule gives
\begin{equation*}
  \nabla_\ell L_{\mathrm{emb}}(f, v) = F E (f - e_v) = F E E^\top (\pi - \mathbf{1}_v) = F E E^\top g,
\end{equation*}
which proves \eqref{eq:grad_rel}.

For \eqref{eq:two_token}, suppose $\pi$ is supported on $\{u, v\}$. Then $f - e_v = \pi(u)(e_u - e_v)$ and $F = \pi(u)\pi(v)(\mathbf{1}_u - \mathbf{1}_v)(\mathbf{1}_u - \mathbf{1}_v)^\top$, giving
\begin{equation*}
  \nabla_\ell L_{\mathrm{emb}}(f, v)
  = F E (f - e_v)
  = \pi(u)\pi(v)\,\|e_u - e_v\|^2\,\pi(u)(\mathbf{1}_u - \mathbf{1}_v).
\end{equation*}
Since $\nabla_\ell L_{\mathrm{tok}}(\ell, v) = \pi - \mathbf{1}_v = \pi(u)(\mathbf{1}_u - \mathbf{1}_v)$, \eqref{eq:two_token} follows.

For $\pi(v) < 1$, entry $v$ of $Fx$ is $\pi(v)(x_v - \langle \pi, x \rangle)$, so entry $v$ of $FE(f - e_v)$ is
\begin{equation*}
  \pi(v)\langle e_v - f,\, f - e_v \rangle
  = -\pi(v)\|f - e_v\|^2
  = -\pi(v)\big(1 - \pi(v)\big)^2 \|e_v - \bar{e}_{-v}\|^2,
\end{equation*}
because $f = \pi(v)e_v + (1 - \pi(v))\bar{e}_{-v}$. Dividing by $\partial L_{\mathrm{tok}}/\partial \ell(v) = -(1 - \pi(v))$ gives the clean-token identity.

For \eqref{eq:grad_bound}, entry $i$ of $\nabla_\ell L_{\mathrm{emb}}(f, v)$ is $\pi(i)\langle e_i - f,\, f - e_v \rangle$ by \eqref{eq:grad_rel}, and $\|g\| \ge 1 - \pi(v)$. These entries sum to zero, so their Euclidean norm is at most $1/\sqrt{2}$ times their $\ell_1$ norm (the positive and negative parts each carry half the $\ell_1$ norm):
\begin{align*}
  \|\nabla_\ell L_{\mathrm{emb}}(f, v)\|
  &\le \frac{1}{\sqrt{2}}\,\E_{u \sim \pi}\|e_u - f\|\,\|f - e_v\| \\
  &\le \sqrt{2}\big(\E_{u \sim \pi}\|e_u - e_v\|\big)^2
  \le \sqrt{2}\big(1 - \pi(v)\big)\,\E_{u \sim \pi}\|e_u - e_v\|^2,
\end{align*}
using $\|f - e_v\| \le \E_{u \sim \pi}\|e_u - e_v\|$, the triangle inequality, and Cauchy--Schwarz over $u \ne v$. This yields the first bound. For the second, any two embeddings are at most $2 M_E$ apart, so $\|e_i - f\| \le 2 M_E (1 - \pi(i))$ and $\|f - e_v\| \le 2 M_E (1 - \pi(v))$, giving
\begin{equation*}
  \big|\big(\nabla_\ell L_{\mathrm{emb}}(f, v)\big)_i\big|
  \le 4 M_E^2\big(1 - \pi(v)\big)\,\pi(i)\big(1 - \pi(i)\big).
\end{equation*}
Let $\varepsilon = 1 - \pi_{\max}$. If $\pi(v) = \pi_{\max}$, then $1 - \pi(v) = \varepsilon$ and $\pi(i)(1 - \pi(i)) \le |g_i|$ for every $i$, giving the bound directly. Otherwise choose a leading token $j \ne v$. Since $\sum_{i \ne j}\pi(i)^2 \le \varepsilon^2$ and $\|g\|^2 \ge \pi_{\max}^2 + (1 - \pi(v))^2$,
\begin{equation*}
  \big(1 - \pi(v)\big)^2 \sum_i \pi(i)^2\big(1 - \pi(i)\big)^2
  \le \big(1 - \pi(v)\big)^2 (\pi_{\max}^2 + 1)\,\varepsilon^2
  \le \Big(\pi_{\max}^2 + \big(1 - \pi(v)\big)^2\Big)\varepsilon^2
  \le \varepsilon^2 \|g\|^2,
\end{equation*}
which proves the second bound. By \eqref{eq:two_token}, two tokens at distance $2 M_E$ have ratio $4 M_E^2 \pi_{\max}(1 - \pi_{\max})$, so the constant $4$ is sharp.
\end{proof}

\paragraph{Per-token entries and induced mean shifts.}
For any $x \in \R^V$, entry $i$ of $Fx$ is $\pi(i)(x_i - \langle \pi, x \rangle)$. Taking $x = E(e_v - f)$ gives the per-token squared-error update
\begin{equation*}
  \big(-\nabla_\ell L_{\mathrm{emb}}(f, v)\big)_i
  = \big(F E(e_v - f)\big)_i
  = \pi(i)\langle e_i - f,\, e_v - f \rangle.
\end{equation*}
For a small logit step of size $\eta$ along either negative gradient, the first-order mean shifts are
\begin{align*}
  -\eta E^\top F \nabla_\ell L_{\mathrm{tok}}(\ell, v)
  &= \eta\big(\pi(v)(e_v - f) - \|\pi\|^2(\bar{f}_2 - f)\big), \\
  -\eta E^\top F \nabla_\ell L_{\mathrm{emb}}(f, v)
  &= \eta S_2 (e_v - f),
\end{align*}
where $\bar{f}_2 = \sum_u \pi(u)^2 e_u / \|\pi\|^2$ and $S_2 = E^\top F^2 E = \sum_u \pi(u)^2 (e_u - f)(e_u - f)^\top \succeq 0$. Because $S_2$ is positive semidefinite, the first-order shift under squared error has nonnegative inner product with $e_v - f$, whereas the cross-entropy step subtracts mass in proportion to $\pi(u)^2$ and can move the mean in a different direction while still increasing $\pi(v)$.

\paragraph{Divided logit gradients with two competing tokens.}
Let $\pi$ put all its mass on the clean token $v$ and one competing token $u$, and write $\delta = \|e_u - e_v\| > 0$. Then $f - e_v = \pi(u)(e_u - e_v)$, so
\begin{equation*}
  \frac{1}{2}\|f - e_v\|^2 = \frac{1}{2}\pi(u)^2\delta^2,
  \qquad
  \frac{\partial}{\partial \ell(v)}\,\frac{1}{2}\|f - e_v\|^2 = -\pi(u)^2\pi(v)\,\delta^2,
\end{equation*}
using $\partial \pi(u) / \partial \ell(v) = -\pi(u)\pi(v)$. This equals the cross-entropy gradient $-\pi(u)$ multiplied by $\pi(u)\pi(v)\delta^2$, as in \eqref{eq:two_token} (while one-hot targets give $\tfrac{1}{2}\|\pi - \mathbf{1}_v\|^2 = \pi(u)^2$). When all positions of a response share the same $\pi(v)$ and $\delta$, the detached divisors and resulting logit-gradient magnitudes at $v$ (up to constants depending only on dimension and the unit direction of $e_u - e_v$) scale as
\begin{align*}
  \text{Weighted MSE:} &\quad D = L_1 \propto \pi(u)\delta &&\Longrightarrow\quad \big|\nabla_{\ell(v)} L\big| / D \propto \pi(u)\pi(v)\delta, \\
  \text{Simplex MSE:} &\quad D = \pi(u) &&\Longrightarrow\quad \big|\nabla_{\ell(v)} L\big| / D = 2\pi(u)\pi(v), \\
  \text{Self-normalized MSE:} &\quad D = \mathrm{MSE} = \tfrac{1}{2}\pi(u)^2\delta^2 &&\Longrightarrow\quad \big|\nabla_{\ell(v)} L\big| / D = 2\pi(v), \\
  \text{Weighted CE:} &\quad D = -\log \pi(v) &&\Longrightarrow\quad \big|\nabla_{\ell(v)} L\big| / D = \frac{\pi(u)}{-\log \pi(v)}.
\end{align*}
As $\pi(v) \to 1$, the divided per-position gradients of Self-normalized MSE and Weighted CE tend to nonzero constants ($2$ and $1$), whereas those of Weighted MSE and Simplex MSE vanish (\Cref{tab:grad_divisor}). Under unit negative weight ($w = -1$) and two competing tokens, the logits move oppositely at equal rates, so $z = \ell(u) - \ell(v)$ grows at twice these rates. As $z \to \infty$ ($\pi(v) \sim e^{-z}$), $\dot{z} \sim 2$ under raw cross-entropy, $\dot{z} \sim 2/z$ with $D = \mathrm{CE}$, and $\dot{z} \asymp e^{-z}$ for each of the three squared-error objectives above, giving $z(t) \sim 2t$, $2\sqrt{t}$, and $\log t$ in training time $t$, respectively.

\begin{table}[htbp]
\caption{\textbf{Effect of geometry and detached divisor on the logit gradient.} The last column gives the size of the logit gradient at the clean token $v$ after division, up to constants, for a response whose positions all weigh $v$ against one other token $u$ with the same $\pi(v)$ and $\delta = \|e_u - e_v\|$.}
\label{tab:grad_divisor}
\centering
\footnotesize
\setlength{\tabcolsep}{7pt}
\begin{tabular}{@{}lccc@{}}
\toprule
Objective & Prediction & Divisor $D$ & Logit gradient \\
\midrule
Weighted MSE        & $f$    & $L_1$          & $\pi(u)\,\pi(v)\,\|e_u - e_v\|$ \\
Simplex MSE         & $\pi$  & $L_1$          & $\pi(u)\,\pi(v)$ \\
Self-normalized MSE & $f$    & $\mathrm{MSE}$ & $\pi(v)$ \\
Weighted CE         & $\ell$ & $\mathrm{CE}$  & $\pi(u)/(-\log \pi(v))$ \\
\bottomrule
\end{tabular}
\end{table}

\clearpage
\section{Reward Improvement Guarantees for an Ideal Sampler}
\label{app:sampler}

We study how changing the drift of a continuous-time stochastic sampler affects expected reward at fixed initialization and terminal decoding. Fix a prompt, a finite response space $\mathcal{Y}$, and $0 < \smin < \smax < \infty$. Couple the corruptions in \eqref{eq:snr_noise} across $s \in [\smin, \smax]$ via $X_s = s\,e(Y) + B_s$ \citep{montanari2023sampling,wu2026dsl}, where $Y \sim q$ is independent of standard Brownian motion $B$. Write $P$ for the joint law of $(X, Y)$, $q_s$ for the law of $X_s$, and $\mathcal{F}_s = \sigma(X_{s'} : \smin \le s' \le s)$ for the observation filtration, with posterior mean $m_s(X_s) = \E_P[e(Y) \mid X_s]$. Starting from $X_{\smin} \sim q_{\smin}$, we integrate the stochastic differential equation (SDE)
\begin{equation}
  dX_s = f_s(X_s)\,ds + dW_s, \qquad \smin \le s \le \smax,
  \label{eq:ideal_sde}
\end{equation}
with standard Brownian motion $W$, and draw $Y \sim q(\cdot \mid X_{\smax})$. Taking $f = m$ recovers $P$, while replacing $m$ by a bounded measurable drift $f$ defines our \emph{ideal sampler}, with joint law $P_f$ and response marginal $Q_f$. For any bounded weight $r(Y)$, set $p_s = \E_P[r \mid X_s]$, $C_s = \Cov_P(r, e(Y) \mid X_s)$, and $\dm_s = f_s(X_s) - m_s(X_s)$. Under a drift change,
\begin{equation}
  \E_{Q_f} r - \E_q r = \int_{\smin}^{\smax} \E_{P_f} \langle \dm_s, C_s \rangle\, ds.
  \label{eq:pdl}
\end{equation}
Equation \eqref{eq:pdl} averages over paths under $P_f$, whereas forward-process training evaluates $f$ on reference responses under $P$. For any finite update and bounded weight $w(Y)$, define the integrated squared-error decrease
\begin{equation}
  \Delta_M[w] = \frac{1}{2} \int_{\smin}^{\smax} \E_P\!\left[w(Y)\Big(\|m_s - e(Y)\|^2 - \|f_s - e(Y)\|^2\Big)\right] ds,
  \label{eq:deltaM}
\end{equation}
which depends on the model only through its mean embeddings and therefore applies equally to models trained with any of the four objectives in \Cref{sec:method}, given exact reference means. We write a single block first, and \Cref{app:blockwise} extends every result to blockwise generation.

\subsection{Changing the Drift and Population Optima}
\label{app:sde}

\begin{applemma}[Reference SDE, Girsanov density, and performance difference]
\label{lem:app_sde}
Under $P$, the following hold for every bounded measurable drift $f_s$ with $\dm_s = f_s - m_s$.
\begin{enumerate}[label=(\roman*),leftmargin=1.7em,itemsep=3pt,topsep=3pt]
  \item $W_s = X_s - X_{\smin} - \int_{\smin}^s m_{s'}(X_{s'})\,ds'$ is a standard $(\mathcal{F}_s)$-Brownian motion on $[\smin, \smax]$, and $Y \mid \mathcal{F}_{\smax} \sim q(\cdot \mid X_{\smax})$. Thus \eqref{eq:ideal_sde} with $f = m$, start $q_{\smin}$, and readout $q(\cdot \mid X_{\smax})$ recovers $P$.
  \item The Girsanov density process is a true martingale, and $\Lambda = dP_f / dP$ satisfies
  \begin{equation}
    \log \Lambda = \int_{\smin}^{\smax} \langle \dm_s, dX_s \rangle - \frac{1}{2}\int_{\smin}^{\smax} \big(\|f_s\|^2 - \|m_s\|^2\big)\,ds,
    \label{eq:app_logL}
  \end{equation}
  with forward path KL divergence
  \begin{equation*}
    \Kpath = \KL(P \| P_f) = \frac{1}{2}\int_{\smin}^{\smax} \E_P\|\dm_s\|^2\,ds.
  \end{equation*}
  \item For any bounded $r(Y)$, expected weight changes by \eqref{eq:pdl}. At the weighted optimum $f^\star = m + C/p$ ($r \ge 0$, $\E_q r > 0$), after any step $f = m + \eta C$ ($\eta > 0$), and at the positionwise-projected Embedding NFT optimum $f_{\mathrm{N}}^\star = \Pi_{\hull}(m + 2C/\beta)$ ($r \in [0, 1]$, $\beta > 0$), $\E_{Q_f} r \ge \E_q r$, with strict inequality whenever $C \ne 0$ on a set of positive $ds\,dP$ measure.
\end{enumerate}
\end{applemma}

\begin{proof}
(i) For bounded $g(Y)$, define
\begin{equation*}
  H_g(x, s) = \sum_{y \in \mathcal{Y}} q(y)\,g(y)\exp\!\left(\langle x, e(y) \rangle - \frac{s}{2}\|e(y)\|^2\right),
  \qquad
  \phi_g = \frac{H_g}{H_1}.
\end{equation*}
Gaussian likelihood factorization gives $\phi_g(X_s, s) = \E_P[g \mid \mathcal{F}_s] = \E_P[g \mid X_s]$. Because $(\partial_s + \tfrac{1}{2}\Delta)$ annihilates both $H_1$ and $H_g$, differentiating $H_1 \phi_g = H_g$ with $\nabla \log H_1 = m$ yields
\begin{equation*}
  \left(\partial_s + \frac{1}{2}\Delta + m \cdot \nabla\right) \phi_g = 0.
\end{equation*}
Direct differentiation also gives $\nabla \phi_g(X_s, s) = \Cov_P(g, e(Y) \mid X_s)$. For $\smin \le t < s$, the Brownian increment $B_s - B_t$ is independent of $\mathcal{F}_t$, and $\E_P[e(Y) - m_{s'} \mid \mathcal{F}_t] = 0$ for $t \le s' \le s$ by iterated conditioning. Thus $W_s$ is a continuous martingale with quadratic variation $(s - \smin)I$, hence Brownian by L\'{e}vy's characterization.

(ii) Boundedness of $\dm_s$ on $[\smin, \smax]$ implies Novikov's condition \citep{karatzas1991brownian}. Shared initialization and readout cancel from $dP_f / dP$, leaving \eqref{eq:app_logL}, and taking expectations under $P$ gives $-\E_P \log \Lambda = \Kpath$.

(iii) Under $P_f$, $W_s^f = W_s - \int_{\smin}^s \dm_{s'}\,ds'$ is Brownian. Since $(\partial_s + \tfrac{1}{2}\Delta + m \cdot \nabla)\phi_r = 0$, It\^{o}'s formula gives
\begin{equation*}
  d\phi_r(X_s, s) = \langle \dm_s, C_s \rangle\,ds + \langle C_s, dW_s^f \rangle.
\end{equation*}
Because the start and readout match $P$, $\E_{P_f}\phi_r(X_{\smin}, \smin) = \E_q r$ and $\E_{P_f}\phi_r(X_{\smax}, \smax) = \E_{Q_f} r$. Integrating and taking expectations under $P_f$ ($C_s$ is bounded) gives \eqref{eq:pdl}.

At $f^\star = m + C/p$, we have $\langle \dm_s, C_s \rangle = p_s\|\dm_s\|^2 \ge 0$, and a step $\dm_s = \eta C_s$ ($\eta > 0$) gives $\langle \dm_s, C_s \rangle = \eta\|C_s\|^2 \ge 0$. At $f_{\mathrm{N}}^\star = \Pi_{\hull}(m + 2C/\beta)$, the positionwise projection inequality $\langle m + 2C/\beta - f_{\mathrm{N}}^\star,\, m - f_{\mathrm{N}}^\star \rangle \le 0$ gives
\begin{equation*}
  \langle \dm_s, C_s \rangle \ge \frac{\beta}{2}\|\dm_s\|^2 \ge 0.
\end{equation*}
If $\dm_{s, i} = 0$ at some position $i$, the projection inequality at each embedding $e_v$ gives $\langle C_{s, i}, e_v - m_{s, i} \rangle \le 0$. Because these terms average to zero under $\pi_{0, s, i}$, they vanish on its support, so
\begin{equation*}
  \|C_{s, i}\|^2 = \sum_v a_{s, i}(v)\langle C_{s, i}, e_v - m_{s, i} \rangle = 0.
\end{equation*}
Hence $\dm_s \ne 0$ wherever $C_s \ne 0$, and equivalence of $P_f$ and $P$ yields strict gain whenever $C_s \ne 0$ on a set of positive measure.
\end{proof}

\paragraph{Exact gain at finite endpoints.}
For $r = \kappa + R$ with $\kappa > 0$ and $0 \le R \le 1$, we have $p_s = \kappa + J_s \ge \kappa$ where $J_s = \E_P[R \mid X_s]$. Because $dp_s = \langle C_s, dW_s \rangle$ under $P$, It\^{o}'s formula gives
\begin{equation*}
  d\log p_s = \left\langle \frac{C_s}{p_s},\, dW_s \right\rangle - \frac{1}{2}\left\|\frac{C_s}{p_s}\right\|^2 ds.
\end{equation*}
Substituting $dX_s = m_s\,ds + dW_s$ and $\dm_s = C_s / p_s$ into \eqref{eq:app_logL} identifies $dP_{f^\star} / dP = p_{\smax} / p_{\smin}$, and using $\E_P[J_{\smax} \mid X_{\smin}] = J_{\smin}$ yields the exact finite-endpoint gain
\begin{equation*}
  \E_{Q_{f^\star}} R - \E_q R
  = \E_P\!\left[\frac{J_{\smax}(\kappa + J_{\smax})}{\kappa + J_{\smin}} - J_{\smin}\right]
  = \E_P\!\left[\frac{\Var_P(J_{\smax} \mid X_{\smin})}{\kappa + J_{\smin}}\right].
\end{equation*}

\subsection{Reward Improvement Guarantee and Exponential Bounds}
\label{app:cert}

\begin{appthm}[Reward improvement from reference responses]
\label{thm:guarantee}
For the ideal sampler \eqref{eq:ideal_sde}, let $0 \le R \le 1$, $T = \Delta_M[R]$ from \eqref{eq:deltaM}, and $\Kpath = \KL(P \| P_f)$. Then
\begin{equation}
  T \le \E_{Q_f} R - \E_q R \le T + \Kpath,
  \qquad
  \Kpath = \frac{1}{2}\int_{\smin}^{\smax} \E_P \|\dm_s\|^2\,ds.
  \label{eq:thm_lin}
\end{equation}
For a fixed prompt baseline $b$ and scale $\tau > 0$, the signed weight $w = (R - b)/\tau$ gives
\begin{equation}
  T = \tau \Delta_M[w] - b \Kpath.
  \label{eq:thm_signed}
\end{equation}
\end{appthm}

In particular, any update that reduces the integrated reward-weighted squared error ($T > 0$) strictly raises the expected reward of newly sampled responses. Substituting \eqref{eq:thm_signed} into \eqref{eq:thm_lin} gives
\begin{equation*}
  -b\Kpath \le \big(\E_{Q_f} R - \E_q R\big) - \tau \Delta_M[w] \le (1 - b)\Kpath.
\end{equation*}
Because $\Kpath$ in \eqref{eq:thm_lin} is quadratic in the drift shift $\dm$, $\tau\Delta_M[w]$ tracks the expected reward gain to first order, up to $O(\Kpath)$. For any bounded parameterization $f_\theta$ with $f_{\theta_0} = m$ that is continuously differentiable near $\theta_0$ with $L^2(ds \otimes dP)$-dominated Jacobian, $\nabla_\theta \Kpath\big|_{\theta_0} = 0$, so
\begin{equation*}
  \tau\nabla_\theta \Delta_M[w]\big|_{\theta_0} = \nabla_\theta \E_{Q_{f_\theta}}[R]\big|_{\theta_0}.
\end{equation*}
Scaled by $\tau$, the negative gradient of the signed forward-process squared error therefore equals the exact policy gradient of the ideal sampler. For a finite drift shift, subtracting $b$ credits the change by $b\Kpath$ regardless of rewards, and \eqref{eq:thm_signed} takes this credit back. \Cref{thm:guarantee} guarantees positive gain whenever $\tau\Delta_M[w] > b\Kpath$, whereas omitting $-b\Kpath$ can overestimate the true reward gain even on a single bit (\Cref{app:exp_signed}).

\begin{appprop}[Exponential reward interval]
\label{prop:app_exp_interval}
Under the assumptions of \Cref{thm:guarantee}, if $0 < J_0 := \E_q R < 1$, then
\begin{equation}
  J_0 \exp\!\left(\frac{T}{J_0}\right)
  \le \E_{Q_f} R
  \le 1 - (1 - J_0)\exp\!\left(-\frac{\Kpath + T}{1 - J_0}\right).
  \label{eq:exp_interval}
\end{equation}
\end{appprop}

\begin{proof}[Proof of \Cref{thm:guarantee} and \Cref{prop:app_exp_interval}]
Conditional on $Y$ under $P$, substitute $dX_s = e(Y)\,ds + dB_s$ into \eqref{eq:app_logL}. The $dB_s$ integral has zero mean, and completing the square gives
\begin{equation*}
  \langle \dm_s, e(Y) \rangle - \frac{1}{2}\big(\|f_s\|^2 - \|m_s\|^2\big)
  = \frac{1}{2}\Big(\|m_s - e(Y)\|^2 - \|f_s - e(Y)\|^2\Big).
\end{equation*}
Multiplying by bounded $w(Y)$, integrating over $[\smin, \smax]$, and taking expectations yields
\begin{equation*}
  \E_P[w \log \Lambda] = \Delta_M[w],
  \qquad
  \Delta_M[1] = \E_P[\log \Lambda] = -\Kpath,
  \qquad
  \Delta_M[1 - R] = -\Kpath - T.
\end{equation*}
Since $\E_P \Lambda = 1$ and $\Lambda - 1 - \log \Lambda \ge 0$, we obtain
\begin{equation*}
  0 \le \E_{Q_f} R - \E_q R - T
  = \E_P\big[R(\Lambda - 1 - \log \Lambda)\big]
  \le \E_P[\Lambda - 1 - \log \Lambda] = \Kpath,
\end{equation*}
which proves \eqref{eq:thm_lin}, and linearity gives $\tau\,\Delta_M[w] = \Delta_M[R] - b\,\Delta_M[1] = T + b\Kpath$, proving \eqref{eq:thm_signed}. For $0 < J_0 < 1$, Jensen's inequality applied to $\log$ under $(R / J_0)P$ and $((1 - R)/(1 - J_0))P$ gives
\begin{equation*}
  \log \frac{\E_{Q_f} R}{J_0} \ge \frac{T}{J_0},
  \qquad
  \log \frac{1 - \E_{Q_f} R}{1 - J_0} \ge -\frac{\Kpath + T}{1 - J_0},
\end{equation*}
and exponentiating both bounds yields \eqref{eq:exp_interval}.
\end{proof}

\subsection{Divergence Chain and Endpoint Errors}
\label{app:path_cost}

\begin{appprop}[Divergence chain and distributional recovery]
\label{prop:app_path_chain}
Let $M_E = \frac{1}{2}\max_{v, v'}\|e_v - e_{v'}\|$.
\begin{enumerate}[label=(\roman*),leftmargin=1.7em,itemsep=3pt,topsep=3pt]
  \item For any logit-parameterized denoiser $f = E^\top \pi$, define the integrated token KL
  \begin{equation*}
    \cKtok = \int_{\smin}^{\smax} \E_P\!\left[\sum_i \KL\big(\pi_{0, s, i} \,\|\, \pi_{s, i}\big)\right] ds.
  \end{equation*}
  Then the response, path, and token divergences satisfy
  \begin{equation}
    \KL(q \| Q_f) \le \Kpath \le M_E^2\,\cKtok.
    \label{eq:div_chain}
  \end{equation}
  \item For $r \ge 0$ with $Z_r = \E_q r > 0$, let $P_r = (r/Z_r)P$ be the tilted joint law, with target response law $q_r = rq/Z_r$, initial marginal $q_{r, \smin}$, and terminal posterior $q_r(\cdot \mid X_{\smax})$. A unit-diffusion sampler with initial law $Q_{\smin}$, bounded measurable drift $f$, readout kernel $Q_{\mathrm{dec}}(\cdot \mid X_{\smax})$, and response marginal $Q$ satisfies
  \begin{equation*}
    \KL(q_r \| Q)
    \le \KL(q_{r, \smin} \| Q_{\smin}) + \frac{\mathcal{E}_{\mathrm{MSE}}}{Z_r} + \E_{P_r}\!\Big[\KL\big(q_r(\cdot \mid X_{\smax}) \,\|\, Q_{\mathrm{dec}}(\cdot \mid X_{\smax})\big)\Big],
  \end{equation*}
  where $\mathcal{E}_{\mathrm{MSE}}$ is the integrated excess weighted squared error about $f_s^\star = \E_{P_r}[e(Y) \mid X_s]$. For a logit-parameterized denoiser $f = E^\top \pi$, the corresponding excess weighted cross-entropy uses $\pi_{s, i}^\star = q_r(Y_i = \cdot \mid X_s)$:
  \begin{align*}
    \mathcal{E}_{\mathrm{MSE}} &= \frac{1}{2}\int_{\smin}^{\smax} \E_P\big[p_s\|f_s - f_s^\star\|^2\big]\,ds, \\
    \mathcal{E}_{\mathrm{CE}} &= \int_{\smin}^{\smax} \E_P\!\left[p_s \sum_i \KL\big(\pi_{s, i}^\star \,\|\, \pi_{s, i}\big)\right] ds,
  \end{align*}
  and $\mathcal{E}_{\mathrm{MSE}} \le M_E^2 \mathcal{E}_{\mathrm{CE}}$ whenever $f = E^\top \pi$. At $f = f^\star$ with the reference start $q_{\smin}$ and readout $q(\cdot \mid X_{\smax})$, the bound on $\KL(q_r \| Q)$ vanishes as $\smin \to 0$ and $\smax \to \infty$ when all tokens have distinct embeddings, so the sampler recovers $q_r$.
  \item Taking $r = R \in [0, 1]$ with $\E_q R > 0$ and setting $T^\star = \tfrac{1}{2}\int_{\smin}^{\smax} \E_P[\|C_s\|^2 / p_s]\,ds$, the reference error decrease decomposes as $T = \Delta_M[R] = T^\star - \mathcal{E}_{\mathrm{MSE}}$. Combined with \Cref{thm:guarantee} and~(ii), any logit-parameterized denoiser $f = E^\top \pi$ satisfies
  \begin{equation*}
    \E_{Q_f} R - \E_q R \;\ge\; T^\star - \mathcal{E}_{\mathrm{MSE}} \;\ge\; T^\star - M_E^2\,\mathcal{E}_{\mathrm{CE}}.
  \end{equation*}
\end{enumerate}
\end{appprop}

\begin{proof}
(i) At a single position with reference mean $m = E^\top \pio$ and updated mean $m' = E^\top \pi$, the half-diameter bound $\|m' - m\| = \|E^\top(\pi - \pio)\| \le M_E\|\pi - \pio\|_1$ and Pinsker's inequality give
\begin{equation*}
  \frac{1}{2}\|m' - m\|^2 \le \frac{M_E^2}{2}\|\pi - \pio\|_1^2 \le M_E^2 \KL(\pio \| \pi).
\end{equation*}
Summing over positions, integrating over $[\smin, \smax]$, and invoking data processing $\KL(q \| Q_f) \le \Kpath$ establishes \eqref{eq:div_chain}.

(ii) Because $r(Y)/Z_r$ depends only on $Y$, $P_r = (r/Z_r)P$ shares the forward channel with $P$ and therefore has drift $f^\star$, initial law $q_{r, \smin}$, and readout $q_r(\cdot \mid X_{\smax})$. By the KL chain rule, the joint KL to the learned sampler splits into start, path, and readout terms, whose sum bounds $\KL(q_r \| Q)$ by data processing. By Girsanov's theorem and $Z_r q_{r, s} = p_s q_s$, the path term equals
\begin{equation*}
  \frac{1}{2}\int_{\smin}^{\smax} \E_{P_r}\|f_s - f_s^\star\|^2\,ds = \frac{\mathcal{E}_{\mathrm{MSE}}}{Z_r},
\end{equation*}
and when $f = E^\top \pi$, applying~(i) positionwise under $\pi_{s, i}^\star$, weighting by $p_s$, and integrating yields $\mathcal{E}_{\mathrm{MSE}} \le M_E^2 \mathcal{E}_{\mathrm{CE}}$. At $f = f^\star$ the path term is zero, and the start and readout terms vanish in the stated limit (proof of \Cref{prop:app_noise_measure}(i)).

(iii) Under $P$, Gaussian corruption at $s > 0$ gives $p_s > 0$ everywhere whenever $\E_q R > 0$. Conditioning on $X_s$ in \eqref{eq:deltaM} ($w = R$) with $\E_P[R e(Y) \mid X_s] = p_s f_s^\star$ cancels the cross term in
\begin{equation*}
  \|m_s - e(Y)\|^2 - \|f_s - e(Y)\|^2 = \|m_s - f_s^\star\|^2 - \|f_s - f_s^\star\|^2 + 2\langle m_s - f_s, f_s^\star - e(Y) \rangle,
\end{equation*}
yielding
\begin{equation*}
  T = \frac{1}{2}\int_{\smin}^{\smax}\E_P\big[p_s\|f_s^\star - m_s\|^2\big]\,ds - \mathcal{E}_{\mathrm{MSE}}
  = T^\star - \mathcal{E}_{\mathrm{MSE}},
\end{equation*}
since $f_s^\star - m_s = C_s / p_s$. The bound follows from \Cref{thm:guarantee} and $\mathcal{E}_{\mathrm{MSE}} \le M_E^2 \mathcal{E}_{\mathrm{CE}}$ in~(ii).
\end{proof}

\subsection{Blockwise Reward Tilting and Ideal-Sampler Extension}
\label{app:blockwise}

\begin{proof}[Proof of \Cref{prop:blockwise}]
Write $A_k = Y^{(<k)}$ and define the prefix continuation value $\bar{r}(A_k) = \E_q[r(Y) \mid A_k]$, so $\bar{r}(\varnothing) = Z_r := \E_q[r(Y)] > 0$ and $\bar{r}(Y) = r(Y)$. Marginalizing $q_r(Y) = r(Y)q(Y)/Z_r$ over future blocks gives
\begin{equation*}
  q_r(A_k) = \frac{\bar{r}(A_k)}{Z_r}\,q(A_k),
  \qquad
  q_r\big(A_k, Y^{(k)}\big) = \frac{\bar{r}(A_k, Y^{(k)})}{Z_r}\,q(A_k)\,q\big(Y^{(k)} \mid A_k\big),
\end{equation*}
so whenever $q_r(A_k) > 0$,
\begin{equation}
  q_r\big(Y^{(k)} \mid A_k\big) = \frac{\bar{r}(A_k, Y^{(k)})}{\bar{r}(A_k)}\,q\big(Y^{(k)} \mid A_k\big),
  \label{eq:block_tilt}
\end{equation}
whose product over $k = 1, \dots, N$ telescopes to $(\bar{r}(Y)/\bar{r}(\varnothing))\prod_{k=1}^N q(Y^{(k)} \mid A_k) = q_r(Y)$.

Because the fresh block corruptions $(s_k, \epsilon^{(k)})$ in \eqref{eq:snr_noise} are independent of $Y$ and $r(Y)$ depends only on $Y$, changing measure from $q$ to $q_r = r q / Z_r$ leaves the noise law unchanged and yields
\begin{align*}
  \E_q\!\left[r(Y)\sum_{k=1}^N L\big(z^{(k)}, Y^{(k)}\big)\right]
  &= Z_r\,\E_{q_r}\!\left[\sum_{k=1}^N L\big(z^{(k)}, Y^{(k)}\big)\right] \\
  &= Z_r\sum_{k=1}^N \E_{A_k \sim q_r}\!\Big[\E_{Y^{(k)} \sim q_r(\cdot \mid A_k),\, s_k, \epsilon^{(k)}}\!\big[L\big(z^{(k)}, Y^{(k)}\big)\big]\Big],
\end{align*}
where the second equality integrates out $Y^{(>k)}$ because the block-$k$ integrand depends on $Y$ only through $(A_k, Y^{(k)})$. For every block $k$ and fixed $(A_k, X_{s_k}^{(k)}, s_k)$ with $q_r(A_k) > 0$ and $s_k > 0$, minimizing the inner expectation positionwise over $\pi \in \Delta^{V-1}$ or $f \in \hull$ recovers the conditional token posterior and mean embedding of $q_r(Y^{(k)} \mid A_k)$ at each position by \Cref{prop:shared_target} (applied under $q_r$ with unit weight).
\end{proof}

By \eqref{eq:block_tilt}, each block $k$ is tilted by the continuation-value ratio $\bar{r}(A_k, Y^{(k)}) / \bar{r}(A_k)$ while prefixes are weighted under $q_r(A_k)$, without training a cross-block critic.

\paragraph{Extension to blockwise ideal samplers.}
For an $N$-block response with clean prefixes $A_k = Y^{(<k)}$, independent blockwise forward channels $X_s^{(k)} = s\,e(Y^{(k)}) + B_s^{(k)}$ on $[\smin, \smax]$, and shared conditional starts and readouts, the path likelihood ratio factorizes causally across blocks as ${\Lambda = \prod_{k=1}^N \Lambda^{(k)}}$. Consequently, $\Delta_M[w]$, $\Kpath$, and $\cKtok$ all decompose additively across blocks, so \Cref{thm:guarantee}, \Cref{prop:app_exp_interval}, and the divergence chain \eqref{eq:div_chain} extend verbatim to $N$ blocks. Likewise, switching blocks sequentially from $m$ to $f$ telescopes \eqref{eq:pdl} across blocks,
\begin{equation*}
  \E_{Q_f} r - \E_q r = \sum_{k=1}^N \int_{\smin}^{\smax} \E_{P_f}\langle \dm_s^{(k)}, C_s^{(k)} \rangle\,ds,
\end{equation*}
where $C_s^{(k)} = \Cov_P\big(\bar{r}(A_k, Y^{(k)}), e(Y^{(k)}) \mid A_k, X_s^{(k)}\big)$ uses the continuation value of future reference blocks. Applying \Cref{prop:app_path_chain}(ii) block by block under \eqref{eq:block_tilt} (where averaging over $A_k \sim q_r$ cancels $\bar{r}(A_k)$ via $q_r(A_k) = (\bar{r}(A_k)/Z_r)\,q(A_k)$) extends distributional recovery directly to $q_r(Y)$.

\subsection{Information Identities and Full-Range Limit}
\label{app:noise_measure}

\begin{appprop}[Full-range limit and pointwise log-posterior identity]
\label{prop:app_noise_measure}
Assume that all tokens have distinct embeddings.
\begin{enumerate}[label=(\roman*),leftmargin=1.7em,itemsep=3pt,topsep=3pt]
  \item For $r \ge 0$ with $Z_r = \E_q r > 0$, the largest integrated decrease $T^\star$ in \Cref{prop:app_path_chain}(iii) (generalized from $R$ to $r$) satisfies
  \begin{align*}
    T^\star
    &= \frac{1}{2}\int_{\smin}^{\smax} \E_P\big[p_s\|f_s^\star - m_s\|^2\big]\,ds \\
    &= Z_r\!\left[\KL(q_r \| q) - \KL(q_{r, \smin} \| q_{\smin}) - \E_{P_r}\!\Big[\KL\big(q_r(\cdot \mid X_{\smax}) \,\|\, q(\cdot \mid X_{\smax})\big)\Big]\right].
  \end{align*}
  Hence $T^\star \le Z_r\,\KL(q_r \| q)$, with equality in the limit $\smin \to 0$, $\smax \to \infty$.
  \item Let $Y$ be a single token and $m_s(x) = \E_q[e(Y) \mid X_s = x]$. For every $s > 0$, $x \in \R^d$, and token $v$ with $q(v) > 0$,
  \begin{equation*}
    -\log q(Y = v \mid X_s = x) = \E\!\left[\frac{1}{2}\int_s^\infty \|m_{s'}(X_{s'}) - e_v\|^2\,ds' \;\middle|\; X_s = x,\, Y = v\right].
  \end{equation*}
\end{enumerate}
\end{appprop}

\begin{proof}
(i) Applying the KL chain-rule decomposition from the proof of \Cref{prop:app_path_chain}(ii) to $P_r$ and the reference joint law $P$ shows that the start, path, and readout divergences sum to $\KL(P_r \| P) = \KL(q_r \| q)$ (since $dP_r / dP = r(Y)/Z_r$), while the path term for drift $m$ equals $T^\star / Z_r$. Subtracting the start and readout terms gives the identity.

For the endpoints, let $h_s = p_s / Z_r$ be the bounded marginal density ratio at $X_s$ and set $K(s) = \KL(q_{r, s} \| q_s)$. By the KL chain rule on $(Y, X_{\smax})$,
\begin{equation*}
  K(s) = \E_P[h_s \log h_s],
  \qquad
  \E_{P_r}\!\Big[\KL\big(q_r(\cdot \mid X_{\smax}) \,\|\, q(\cdot \mid X_{\smax})\big)\Big] = \KL(q_r \| q) - K(\smax),
\end{equation*}
with $0 \log 0 = 0$. As $s \downarrow 0$, $X_s \to 0$ and the posterior in \Cref{lem:app_sde} gives $h_s \to 1$. As $s \to \infty$, $X_s / s \to e(Y)$ almost surely, so distinct embeddings give $q(Y \mid X_s) \to 1$ and $h_s \to r(Y)/Z_r$. Bounded convergence therefore yields $K(\smin) \to 0$ and $K(\smax) \to \KL(q_r \| q)$, so both endpoint terms vanish.

(ii) Let $P_v$ be the conditional path law after $s$ given $(X_s = x, Y = v)$, and write $a_t = q(Y = v \mid X_t)$. By Bayes' rule, its Radon--Nikodym density on $[s, \bar{s}]$ with respect to the path law given $X_s = x$ alone equals $a_{\bar{s}} / a_s$. By Girsanov's theorem, its log-density under $P_v$ satisfies
\begin{equation*}
  \log \frac{dP_v}{dP(\cdot \mid X_s = x)}\bigg|_{[s, \bar{s}]}
  = \int_s^{\bar{s}} \langle e_v - m_{s'},\, dB_{s'} \rangle + \frac{1}{2}\int_s^{\bar{s}} \|e_v - m_{s'}\|^2\,ds'.
\end{equation*}
Boundedness of the embeddings zeroes the expectation of the stochastic integral on every finite interval. Since $a_s = q(Y = v \mid X_s = x) > 0$, the same density ratio gives
\begin{equation*}
  \E_{P_v}[\log a_{\bar{s}}] = \frac{\E_P[a_{\bar{s}} \log a_{\bar{s}} \mid X_s = x]}{a_s} \longrightarrow 0
\end{equation*}
as $\bar{s} \to \infty$, since $a_{\bar{s}} \to \mathbf{1}\{Y = v\}$ almost surely and $a \log a$ is bounded on $[0, 1]$. Taking expectations under $P_v$ and applying monotone convergence to the energy integral proves~(ii).
\end{proof}

Parts~(i) and~(ii) apply established relations between information and Gaussian estimation to our setting \citep{verdu2010mismatched,venkat2012pointwise}. For a multi-token block, (ii) holds for the joint conditional log-posterior, while the sum of expected marginal token cross-entropies equals the joint conditional entropy plus the conditional total correlation given $X_s$. At any fixed $s > 0$, the full posterior mean field $x \mapsto m_s(x)$ uniquely identifies $q$ when token embeddings are distinct. Differentiating the Gaussian mixture density $q_s$ of $X_s$ in \eqref{eq:snr_noise} gives Tweedie's identity $\nabla_x \log q_s(x) = m_s(x) - x/s$, which determines $q_s$ on $\R^{nd}$ up to a normalizing constant. Dividing the moment generating function $\E_P[e^{\langle t, X_s \rangle}]$ of $X_s$ by $\exp(s\|t\|^2 / 2)$ then recovers that of $s\,e(Y)$ and hence $q$.

\FloatBarrier
\section{Controlled Experiments}
\label{app:controlled}

\subsection{Two Bits with One Shared Coupling}
\label{app:exp_twobit}

\paragraph{Model and finite fits.}
Under $q$, two bits are independent and fair, while under $P_\theta$ equal pairs have mass $(1 + \theta)/4$ and unequal pairs $(1 - \theta)/4$. Let $R = \mathbf{1}\{Y_1 = Y_2\}$. Reweighting $q$ by $r = 1/4 + R/2$ gives $q_r = P_{1/2}$ (75\% agreement). Given $X_{s, i} = s(Y_i - 1/2) + B_{s, i}$, the posterior log-odds for bit $i$ given both coordinates ($j \ne i$) are
\begin{equation*}
  X_{s, i} + 2\artanh\!\big(\theta\tanh(X_{s, j} / 2)\big).
\end{equation*}
Both bits remain marginally fair under $P_\theta$, so their agreement probability $(1 + \theta)/2$ directly measures the coupling between them. The term involving $X_{s, j}$ in the posterior log-odds of bit $i$ allows the denoiser to learn this coupling with either tokenwise loss. Each of 128 finite fits draws 16,384 pairs with log-uniform $s \in [0.1, 10]$ (evaluating the $ds$ integral in \eqref{eq:deltaM} with importance weight $s\log(\smax/\smin)$), achieving $74.99 \pm 0.63\%$ (CE) and $74.97 \pm 0.68\%$ (MSE) clean agreement. The shared response weight $r$ can also give the two positions different conditional credits. Writing $u_i = q(Y_i = 1 \mid X_s)$, conditional independence under $q$ gives $a_i(1) = u_i(1 - u_i)(u_j - 1/2)$ ($j \ne i$) in \eqref{eq:credits}, so $(u_1, u_2) = (0.5, 0.9)$ yields $(a_1(1), a_2(1)) = (0.10, 0)$.

\begin{figure}[!htb]
  \centering
  \includegraphics[width=0.66\textwidth]{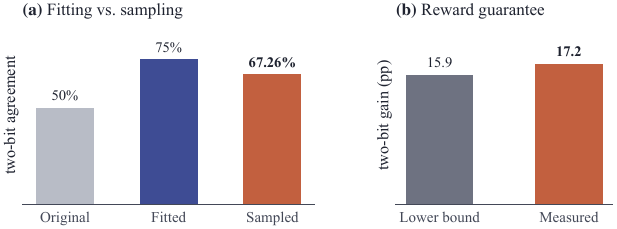}
  \caption{\textbf{Fitting versus sampling and reward guarantee on two bits.} (a)~Two-bit agreement on $s \in [0.1, 10]$ with the exact weighted drift and the original start and readout. (b)~Estimated exponential lower bound and measured gain above the 50\% baseline, in percentage points (pp), averaged over 128 finite-sample fits.}
  \label{fig:twobit}
\end{figure}

\paragraph{Agreement after sampling.}
Simulating the updated drift from the original endpoints via
\begin{equation*}
  X_{\smax} = X_{\smin} + (\smax - \smin)e(Y') + \sqrt{\smax - \smin}\,\epsilon,
  \quad
  X_{\smin} \sim q_{\smin},
  \quad
  Y' \sim P_\theta(\cdot \mid X_{\smin}),
\end{equation*}
with $\epsilon \sim \mathcal{N}(0, I)$ independent of $(X_{\smin}, Y')$ and readout $q(\cdot \mid X_{\smax})$, yields 67.26\% sampled agreement at $\theta = 1/2$. The original readout accounts for nearly all of the gap to 75\%. Tilting it as well gives 74.99\%. On the finite fits, the exponential lower bound $(\exp(2\widehat{T}) - 1)/2$ averages $15.88$ (CE) and $15.89$ (MSE) points versus realized gains of $17.22$ and $17.23$ points on 65,536 fresh draws (\Cref{fig:twobit}b).

\FloatBarrier
\subsection{Reward Bounds with Signed Weights}
\label{app:exp_signed}

\begin{figure}[!htb]
  \centering
  \includegraphics[width=0.80\textwidth]{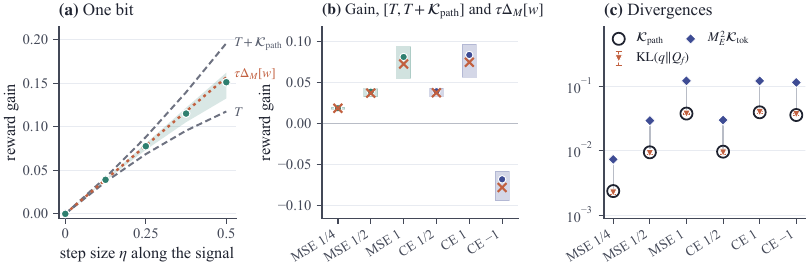}
  \caption{\textbf{Signed-weight reward bounds and divergence chain.} (a)~One-bit gains (dots), exponential bounds (band), $T$ and $T + \Kpath$ (dashed), and the scaled signed decrease $\tau\Delta_M[w]$ (dotted). (b)~For 16 responses, dots show simulated gains ($\pm 2$ standard errors), bars show $[T, T + \Kpath]$, and crosses show $\tau\Delta_M[w]$. (c)~Estimates of $\KL(q \| Q_f)$ ($\pm 2$ standard errors), $\Kpath$, and $M_E^2 \cKtok$.}
  \label{fig:signed_bds}
\end{figure}

\Cref{fig:signed_bds} tests the baseline correction in \eqref{eq:thm_signed} and the divergence chain \eqref{eq:div_chain} under fixed $b$ and $\tau$.

\paragraph{One bit.}
For a fair bit on $s \in [1, 10]$ with $e(Y) = R(Y) = Y$, $b = \tau = 1/2$, $w = 2R - 1$, and drift ${f_\eta = m + 2\eta m(1 - m)}$ at $\eta = 1/2$, quadrature gives $\tau\Delta_M[w] = 0.1568$, exceeding the true reward gain of $0.1512$. Subtracting $\Kpath/2$ (with $\Kpath = 0.0784$) restores a valid lower bound $T = 0.1176$ and exponential interval $[0.1326, 0.1621]$.

\paragraph{Sixteen responses.}
Each of two positions has four unit embeddings in $\R^2$. A flat Dirichlet prior over pairs and uniform $[0, 1]$ rewards give $b = \E_q R = 0.4528$ and $\tau = \sqrt{\Var_q(R)} = 0.2760$. For MSE we reweight the joint posterior by $1 + \gamma(R - p)$ ($\gamma \in \{1/4, 1/2, 1\}$), and for CE we apply exponential token tilts ($\gamma \in \{1/2, 1, -1\}$),
\begin{equation*}
  \pi_i^{\mathrm{MSE}}(v) = \pi_{0, i}(v)\big[1 + \gamma(\rho_i(v) - p)\big],
  \qquad
  \pi_i^{\mathrm{CE}}(v) \propto \pi_{0, i}(v)\exp\!\big(\gamma(\rho_i(v) - p)\big).
\end{equation*}
We integrate $T$, $\Delta_M[w]$, $\Kpath$, and $\cKtok$ over $\log s \in [-4.855, 5.415]$ with 64 Gauss--Legendre nodes and 40,000 Monte Carlo samples per node, and simulate each ideal sampler with 100,000 Heun paths on 800 log-spaced steps using common random numbers with the reference sampler ${f = m}$. Estimating the shifted response law by the control-variate correction $\hat{Q}_f - \hat{Q}_m + q$ cancels the sampling noise and discretization error that the two samplers share, with standard errors computed by the delta method. Across all six fields (including the negative-gain update at $\gamma = -1$), simulated gains lie inside $[T, T + \Kpath]$, $\Kpath \le M_E^2 \cKtok$ holds strictly, and every $\KL(q \| Q_f)$ estimate is consistent with $\KL(q \| Q_f) \le \Kpath$ within $1.5$ standard errors.

\clearpage
\section{Qualitative Examples}
\label{app:qual}

We compare the base Sigma-3B model with the round-200 Weighted MSE and Weighted CE adapters on GSM8K, HumanEval, and held-out KodCode (\Cref{sec:sigma_gains}). For each objective we use the first training run (seed~18). We start each block from the same Gaussian noise across all three models, run 32-step deterministic guided DDIM, and select the highest-logit token at each position (\Cref{app:sigma_train}). For GSM8K and HumanEval, we use the first of the four sampling seeds for the adapters in \Cref{tab:sigma_main}.

\subsection{GSM8K}

We omit the eight worked examples from each prompt and show the responses up to the stop string. Bold type marks the last number extracted by the verifier, with green indicating a match with the reference answer and red indicating a mismatch.

\medskip
\noindent\textbf{Sample 1. Billing a partial hour} \hfill {\small\textcolor{linkblue}{GSM8K}}\\[-2pt]
\rule{\textwidth}{0.6pt}\par
\vspace{4pt}

\noindent\begin{minipage}[t]{1.02in}\vspace{0pt}
\small\textbf{Question}\\
\emph{Reference}\\
\texttt{205}
\end{minipage}\hfill
\begin{minipage}[t]{4.36in}\vspace{0pt}
\begin{promptbox}
\footnotesize Patty's Plumbing charges \$40 to visit a house to make a repair, plus \$35 per hour, or part thereof, for labor, plus parts. One job took 2.25 hours and used \$60 in parts. How much did Patty charge?
\end{promptbox}
\end{minipage}

\vspace{4pt}
\noindent\begin{minipage}[t]{1.02in}\vspace{0pt}
\small\textbf{Base model}\\
\textcolor{failred}{Failed}\\
\texttt{178.75}
\end{minipage}\hfill
\begin{minipage}[t]{4.36in}\vspace{0pt}
\begin{failbox}
\footnotesize Patty charged \$40 to visit the house. For 2.25 hours, that will be 2.25 x 35 = 78.75. Plus parts cost \$60. So the total is 40 + 78.75 + 60 = 178.75. The answer is \textbf{\textcolor{failred}{178.75}}.
\end{failbox}
\end{minipage}

\vspace{4pt}
\noindent\begin{minipage}[t]{1.02in}\vspace{0pt}
\small\textbf{Weighted MSE}\\
\textcolor{passgreen}{Passed}\\
\texttt{205}
\end{minipage}\hfill
\begin{minipage}[t]{4.36in}\vspace{0pt}
\begin{passbox}
\footnotesize The visit fee is 40 dollars. Labor is 2.25 hours at 35 dollars per hour. Since ``part thereof'' means rounding up to the next whole hour, 2.25 hours becomes 3 hours. So 3 x 35 = 105 dollars for labor. Parts cost 60 dollars. Total charge is 40 + 105 + 60 = 205 dollars. The answer is \textbf{\textcolor{passgreen}{205}}.
\end{passbox}
\end{minipage}

\vspace{4pt}
\noindent\begin{minipage}[t]{1.02in}\vspace{0pt}
\small\textbf{Weighted CE}\\
\textcolor{passgreen}{Passed}\\
\texttt{205}
\end{minipage}\hfill
\begin{minipage}[t]{4.36in}\vspace{0pt}
\begin{passbox}
\footnotesize The visit charge is \$40. The labor charge is \$35 per hour. For 2.25 hours, this is 35 * 3 = \$105 (since ``part thereof'' means rounding up to the next hour). The parts charge is \$60. Total charge is 40 + 105 + 60 = \$205. The answer is \textbf{\textcolor{passgreen}{205}}.
\end{passbox}
\end{minipage}

\vspace{2pt}
\noindent\rule{\textwidth}{0.4pt}\par

\clearpage
\noindent\textbf{Sample 2. Speed over the remaining distance} \hfill {\small\textcolor{linkblue}{GSM8K}}\\[-2pt]
\rule{\textwidth}{0.6pt}\par
\vspace{2pt}

\noindent\begin{minipage}[t]{1.02in}\vspace{0pt}
\small\textbf{Question}\\
\emph{Reference}\\
\texttt{6}
\end{minipage}\hfill
\begin{minipage}[t]{4.36in}\vspace{0pt}
\begin{promptbox}
\footnotesize Marissa is hiking a 12-mile trail. She took 1 hour to walk the first 4 miles, then another hour to walk the next two miles. If she wants her average speed to be 4 miles per hour, what speed (in miles per hour) does she need to walk the remaining distance?
\end{promptbox}
\end{minipage}

\vspace{2pt}
\noindent\begin{minipage}[t]{1.02in}\vspace{0pt}
\small\textbf{Base model}\\
\textcolor{failred}{Failed}\\
\texttt{15}
\end{minipage}\hfill
\begin{minipage}[t]{4.36in}\vspace{0pt}
\begin{failbox}
\footnotesize Marissa is hiking a 12-mile trail. She took 1 hour to walk the first 4 miles, then another hour to walk the next two miles. So she has walked 4 + 2 = 6 miles in 2 hours. She has 12 - 6 = 6 miles left to walk. To have her average speed to be 4 miles per hour, she needs to walk the last 6 / 4 = 1 hour and 15 minutes. The answer is 1 hour and \textbf{\textcolor{failred}{15}} minutes.
\end{failbox}
\end{minipage}

\vspace{2pt}
\noindent\begin{minipage}[t]{1.02in}\vspace{0pt}
\small\textbf{Weighted MSE}\\
\textcolor{passgreen}{Passed}\\
\texttt{6}
\end{minipage}\hfill
\begin{minipage}[t]{4.36in}\vspace{0pt}
\begin{passbox}
\footnotesize Total trail distance is 12 miles. She hiked 4 miles in 1 hour, then 2 miles in 1 hour. So far, she's hiked 4 + 2 = 6 miles in 2 hours. Remaining distance is 12 - 6 = 6 miles. To have an average speed of 4 mph over total 12 miles, total time allowed is 12 / 4 = 3 hours. She's already used 2 hours, so she has 3 - 2 = 1 hour left for the remaining 6 miles. Required speed is 6 miles / 1 hour = 6 mph. The answer is \textbf{\textcolor{passgreen}{6}}.
\end{passbox}
\end{minipage}

\vspace{2pt}
\noindent\begin{minipage}[t]{1.02in}\vspace{0pt}
\small\textbf{Weighted CE}\\
\textcolor{passgreen}{Passed}\\
\texttt{6}
\end{minipage}\hfill
\begin{minipage}[t]{4.36in}\vspace{0pt}
\begin{passbox}
\footnotesize Marissa is hiking a 12-mile trail. She has already walked 4 + 2 = 6 miles. The remaining distance is 12 - 6 = 6 miles. She has already taken 1 + 1 = 2 hours. To have an average speed of 4 miles per hour, the total time should be 12 / 4 = 3 hours. Therefore, she has 3 - 2 = 1 hour left. To cover 6 miles in 1 hour, she needs a speed of 6 / 1 = 6 miles per hour. The answer is \textbf{\textcolor{passgreen}{6}}.
\end{passbox}
\end{minipage}

\vspace{1pt}
\noindent\rule{\textwidth}{0.4pt}\par

\medskip
\noindent\textbf{Sample 3. Solving for Colin's age} \hfill {\small\textcolor{linkblue}{GSM8K}}\\[-2pt]
\rule{\textwidth}{0.6pt}\par
\vspace{2pt}

\noindent\begin{minipage}[t]{1.02in}\vspace{0pt}
\small\textbf{Question}\\
\emph{Reference}\\
\texttt{20}
\end{minipage}\hfill
\begin{minipage}[t]{4.36in}\vspace{0pt}
\begin{promptbox}
\footnotesize Wendy is five times as old as Colin will be seven years from now. In 25 years, Colin will be a third as old as Wendy is now. How old is Colin now?
\end{promptbox}
\end{minipage}

\vspace{2pt}
\noindent\begin{minipage}[t]{1.02in}\vspace{0pt}
\small\textbf{Base model}\\
\textcolor{failred}{Failed}\\
\texttt{10}
\end{minipage}\hfill
\begin{minipage}[t]{4.36in}\vspace{0pt}
\begin{failbox}
\footnotesize Let C be Colin's current age. In seven years from now, he will be C + 7. Wendy is five times as old, so she is 5(C + 7) years old. In 25 years, Colin will be C + 25. He will be a third as old as Wendy is now, so C + 25 = (1/3)(5(C + 7)). Solving for C, we get C = 10. Colin is currently \textbf{\textcolor{failred}{10}} years old.
\end{failbox}
\end{minipage}

\vspace{2pt}
\noindent\begin{minipage}[t]{1.02in}\vspace{0pt}
\small\textbf{Weighted MSE}\\
\textcolor{passgreen}{Passed}\\
\texttt{20}
\end{minipage}\hfill
\begin{minipage}[t]{4.36in}\vspace{0pt}
\begin{passbox}
\footnotesize Let Colin's current age be C. In 7 years, he will be C + 7. Wendy's current age is 5 times that, so Wendy = 5*(C + 7). In 25 years, Colin will be C + 25. This will be a third of Wendy's current age: C + 25 = (1/3) * 5*(C + 7). Solving: C + 25 = (5C + 35)/3. Multiply both sides by 3: 3C + 75 = 5C + 35. Rearrange: 75 - 35 = 5C - 3C $\to$ 40 = 2C $\to$ C = 20. The answer is \textbf{\textcolor{passgreen}{20}}.
\end{passbox}
\end{minipage}

\vspace{2pt}
\noindent\begin{minipage}[t]{1.02in}\vspace{0pt}
\small\textbf{Weighted CE}\\
\textcolor{passgreen}{Passed}\\
\texttt{20}
\end{minipage}\hfill
\begin{minipage}[t]{4.36in}\vspace{0pt}
\begin{passbox}
\footnotesize Let Colin's current age be C. In seven years, Colin will be C + 7. Wendy's current age is 5 times (C + 7). In 25 years, Colin will be C + 25. Wendy's current age is 5(C + 7). According to the problem, C + 25 = (1/3) * 5(C + 7). Solving this, C + 25 = (5/3)(C + 7). Multiplying both sides by 3, 3C + 75 = 5C + 35. Rearranging, 75 - 35 = 5C - 3C. 40 = 2C. C = 20. The answer is \textbf{\textcolor{passgreen}{20}}.
\end{passbox}
\end{minipage}

\vspace{1pt}
\noindent\rule{\textwidth}{0.4pt}\par

\clearpage
\subsection{Code Generation}

Sample 4 tests transfer from KodCode to HumanEval, and Samples 5 and 6 come from the 500 held-out KodCode problems. We show each prompt once, followed by the three completions, truncated at benchmark stop strings to the longest prefix that parses.

\smallskip
\noindent\textbf{Sample 4. Removing all repeated values} \hfill {\small\textcolor{linkblue}{HumanEval}}\\[-2pt]
\rule{\textwidth}{0.6pt}\par
\vspace{2pt}

\noindent\begin{minipage}[t]{1.02in}\vspace{0pt}
\small\textbf{Prompt}\\
\emph{Expected}\\
\texttt{[1, 3, 4]}
\end{minipage}\hfill
\begin{minipage}[t]{4.36in}\vspace{0pt}
\begin{promptbox}
\begin{lstlisting}
from typing import List

def remove_duplicates(numbers: List[int]) -> List[int]:
    """ From a list of integers, remove all elements that occur
    more than once.
    Keep order of elements left the same as in the input.
    >>> remove_duplicates([1, 2, 3, 2, 4])
    [1, 3, 4]
    """
\end{lstlisting}
\end{promptbox}
\end{minipage}

\vspace{2pt}
\noindent\begin{minipage}[t]{1.02in}\vspace{0pt}
\small\textbf{Base model}\\
\textcolor{failred}{Failed}\\
\texttt{[1, 2, 3, 4]}
\end{minipage}\hfill
\begin{minipage}[t]{4.36in}\vspace{0pt}
\begin{failbox}
\begin{lstlisting}
    seen = set()
    result = []
    for num in numbers:
        if num not in seen:
            seen.add(num)
            result.append(num)
    return result
\end{lstlisting}
\end{failbox}
\end{minipage}

\vspace{2pt}
\noindent\begin{minipage}[t]{1.02in}\vspace{0pt}
\small\textbf{Weighted MSE}\\
\textcolor{passgreen}{Passed}\\
\texttt{[1, 3, 4]}
\end{minipage}\hfill
\begin{minipage}[t]{4.36in}\vspace{0pt}
\begin{passbox}
\begin{lstlisting}
    counts = {}
    result = []

    for num in numbers:
        if num in counts:
            counts[num] += 1
        else:
            counts[num] = 1

    for num in numbers:
        if counts[num] == 1:
            result.append(num)

    return result
\end{lstlisting}
\end{passbox}
\end{minipage}

\vspace{2pt}
\noindent\begin{minipage}[t]{1.02in}\vspace{0pt}
\small\textbf{Weighted CE}\\
\textcolor{passgreen}{Passed}\\
\texttt{[1, 3, 4]}
\end{minipage}\hfill
\begin{minipage}[t]{4.36in}\vspace{0pt}
\begin{passbox}
\begin{lstlisting}
    count = {}
    result = []
    for num in numbers:
        if num in count:
            count[num] += 1
        else:
            count[num] = 1
    for num in numbers:
        if count[num] == 1:
            result.append(num)
    return result
\end{lstlisting}
\end{passbox}
\end{minipage}

\vspace{1pt}
\noindent\rule{\textwidth}{0.4pt}\par

\clearpage
\noindent\textbf{Sample 5. Counting strings with distinct letters} \hfill {\small\textcolor{linkblue}{KodCode}}\\[-2pt]
\rule{\textwidth}{0.6pt}\par
\vspace{2pt}

\noindent\begin{minipage}[t]{1.02in}\vspace{0pt}
\small\textbf{Prompt}\\
\emph{Example}\\
\texttt{n=2 -> 650}
\end{minipage}\hfill
\begin{minipage}[t]{4.36in}\vspace{0pt}
\begin{promptbox}
\begin{lstlisting}
import math

def count_good_strings(n):
    """ A string `s` is called **good** if there are no repeated
    characters. Given an integer `n`, return the number of good
    strings of length `n` that can be formed using only lowercase
    English letters. A good string must have all unique characters.
    """
\end{lstlisting}
\end{promptbox}
\end{minipage}

\vspace{2pt}
\noindent\begin{minipage}[t]{1.02in}\vspace{0pt}
\small\textbf{Base model}\\
\textcolor{failred}{Failed}\\
\texttt{2/5 tests}
\end{minipage}\hfill
\begin{minipage}[t]{4.36in}\vspace{0pt}
\begin{failbox}
\begin{lstlisting}
    return math.comb(26, n)
\end{lstlisting}
\end{failbox}
\end{minipage}

\vspace{2pt}
\noindent\begin{minipage}[t]{1.02in}\vspace{0pt}
\small\textbf{Weighted MSE}\\
\textcolor{passgreen}{Passed}\\
\texttt{5/5 tests}
\end{minipage}\hfill
\begin{minipage}[t]{4.36in}\vspace{0pt}
\begin{passbox}
\begin{lstlisting}
    if n > 26:
        return 0
    return math.perm(26, n)
\end{lstlisting}
\end{passbox}
\end{minipage}

\vspace{2pt}
\noindent\begin{minipage}[t]{1.02in}\vspace{0pt}
\small\textbf{Weighted CE}\\
\textcolor{passgreen}{Passed}\\
\texttt{5/5 tests}
\end{minipage}\hfill
\begin{minipage}[t]{4.36in}\vspace{0pt}
\begin{passbox}
\begin{lstlisting}
    if n > 26:
        return 0
    return math.perm(26, n)
\end{lstlisting}
\end{passbox}
\end{minipage}

\vspace{1pt}
\noindent\rule{\textwidth}{0.4pt}\par

\clearpage
{\lstset{basicstyle=\ttfamily\scriptsize\linespread{0.81}\selectfont}
\noindent\textbf{Sample 6. Shortest unsorted subarray} \hfill {\small\textcolor{linkblue}{KodCode}}\\[-2pt]
\rule{\textwidth}{0.6pt}\par
\vspace{2pt}

\noindent\begin{minipage}[t]{1.02in}\vspace{0pt}
\small\textbf{Prompt}\\
\emph{Expected}\\
\texttt{5, 0, 4}
\end{minipage}\hfill
\begin{minipage}[t]{4.36in}\vspace{0pt}
\begin{promptbox}
\begin{lstlisting}
def findUnsortedSubarray(nums):
    """ Given an array of integers `nums`, you are tasked to find the
    length of the shortest subarray, that if sorted, would result in
    the entire array being sorted in non-decreasing order. Analyze the
    problem and design an algorithm that provides the correct output.

    Example 1: Input nums = [2, 6, 4, 8, 10, 9, 15] -> Output 5
    Example 2: Input nums = [1, 2, 3, 4] -> Output 0
    Example 3: Input nums = [1, 3, 2, 2, 2] -> Output 4
    Constraints: 1 <= nums.length <= 10^4, -10^5 <= nums[i] <= 10^5
    """
\end{lstlisting}
\end{promptbox}
\end{minipage}

\vspace{2pt}
\noindent\begin{minipage}[t]{1.02in}\vspace{0pt}
\small\textbf{Base model}\\
\textcolor{failred}{Failed}\\
\texttt{0, 0, 0}
\end{minipage}\hfill
\begin{minipage}[t]{4.36in}\vspace{0pt}
\begin{failbox}
\begin{lstlisting}
    n = len(nums)
    if n <= 1:
        return 0

    # Find the first index where the array is not in sorted order
    start = 0
    while start < n - 1 and nums[start] <= nums[start + 1]:
        start += 1

    # Find the last index where the array is not in sorted order
    end = n - 1
    while end > 0 and nums[end] >= nums[end - 1]:
        end -= 1

    if start >= end:
        return 0

    min_val = min(nums[start:end + 1])
    max_val = max(nums[start:end + 1])

    while start <= end and nums[start] >= min_val:
        start += 1

    while end >= start and nums[end] <= max_val:
        end -= 1

    return end - start + 1
\end{lstlisting}
\end{failbox}
\end{minipage}

\vspace{2pt}
\noindent\begin{minipage}[t]{1.02in}\vspace{0pt}
\small\textbf{Weighted MSE}\\
\textcolor{passgreen}{Passed}\\
\texttt{5, 0, 4}
\end{minipage}\hfill
\begin{minipage}[t]{4.36in}\vspace{0pt}
\begin{passbox}
\begin{lstlisting}
    if not nums:
        return 0
    n = len(nums)
    sorted_nums = sorted(nums)
    left = 0
    while left < n and nums[left] == sorted_nums[left]:
        left += 1
    right = n - 1
    while right >= 0 and nums[right] == sorted_nums[right]:
        right -= 1
    if left >= right:
        return 0
    return right - left + 1
\end{lstlisting}
\end{passbox}
\end{minipage}

\vspace{2pt}
\noindent\begin{minipage}[t]{1.02in}\vspace{0pt}
\small\textbf{Weighted CE}\\
\textcolor{passgreen}{Passed}\\
\texttt{5, 0, 4}
\end{minipage}\hfill
\begin{minipage}[t]{4.36in}\vspace{0pt}
\begin{passbox}
\begin{lstlisting}
    if not nums:
        return 0
    n = len(nums)
    left = 0
    right = n - 1
    while left < n - 1 and nums[left] <= nums[left + 1]:
        left += 1
    if left == n - 1:
        return 0
    while right > 0 and nums[right] >= nums[right - 1]:
        right -= 1
    min_val = min(nums[left:right + 1])
    max_val = max(nums[left:right + 1])
    while left > 0 and nums[left - 1] > min_val:
        left -= 1
    while right < n - 1 and nums[right + 1] < max_val:
        right += 1
    return right - left + 1
\end{lstlisting}
\end{passbox}
\end{minipage}

\vspace{1pt}
\noindent\rule{\textwidth}{0.4pt}\par
}

\end{document}